\documentclass[11pt,english]{article}
\usepackage[utf8]{inputenc}
\usepackage{geometry}
\usepackage{babel}
\usepackage{float}

\usepackage{booktabs}
\usepackage{placeins}
\usepackage{multirow}
\usepackage{graphicx}
\usepackage{setspace}
\usepackage{caption}
\usepackage[authoryear]{natbib}
\usepackage[hyphens]{url}
\usepackage[unicode=true,pdfusetitle,bookmarks=true,bookmarksnumbered=false,bookmarksopen=false,
 breaklinks=false,pdfborder={0 0 0},pdfborderstyle={},backref=false,colorlinks=false]{hyperref}
\hypersetup{colorlinks=true,linkcolor=blue,citecolor=blue,urlcolor=blue}
\usepackage{times}
\let\cite\citep

\usepackage{amsmath}
\usepackage{amssymb}
\usepackage{array}
\usepackage{xcolor}
\usepackage{listings}
\usepackage{multicol}
\usepackage{etoc}
\lstdefinestyle{json}{
  basicstyle=\ttfamily\footnotesize,
  showstringspaces=false,
  breaklines=true,
  breakautoindent=true,
  columns=fullflexible,
  keepspaces=true,
  frame=tb,
  framerule=0.7pt,
  aboveskip=2pt,
  belowskip=2pt,
  xleftmargin=1pt,
  alsoletter=_,
  emph={prompt,referred_actor,related_actor,relation},
  emphstyle=\bfseries,
}

\newcolumntype{L}[1]{>{\raggedright\arraybackslash}p{#1}}
\newcolumntype{C}[1]{>{\centering\arraybackslash}p{#1}}
\newcommand{\cmark}{\ensuremath{\scriptscriptstyle\checkmark}}

\newcommand{\scenarioframe}[1]{%
  \begin{minipage}[t]{0.3274\linewidth}
    \centering
    #1
  \end{minipage}%
}

\newcommand{\scenarioexample}[5]{%
  \begin{minipage}[t]{0.4961\linewidth}
    \centering
    #2
    \par
    \vspace{0.15em}
    \raggedright
    {\fontsize{7.0}{7.8}\selectfont\textbf{(#1)} ``#3''\par}
    {\fontsize{7.0}{7.8}\selectfont\itshape (#4; #5)\par}
  \end{minipage}%
}

\newcommand{\scenarioheader}{%
  \begin{minipage}[t]{0.4961\linewidth}
    \centering
    \begin{minipage}[t]{0.3274\linewidth}
      \centering\fontsize{6.2}{6.8}\selectfont\bfseries T1
    \end{minipage}\hfill
    \begin{minipage}[t]{0.3274\linewidth}
      \centering\fontsize{6.2}{6.8}\selectfont\bfseries T2
    \end{minipage}\hfill
    \begin{minipage}[t]{0.3274\linewidth}
      \centering\fontsize{6.2}{6.8}\selectfont\bfseries T3
    \end{minipage}
  \end{minipage}%
}

\begin{document}
\etocdepthtag.toc{mainpaper}

\title{Argonaut: Evidence-Aware Multimodal Scenario Mining for Autonomous Driving}

\author{Zhijie Qiao\textsuperscript{a}, Xiangzhong Ye\textsuperscript{b}, Kunda Yang\textsuperscript{b}, Jiawei Wang\textsuperscript{b*}, Henry X. Liu\textsuperscript{a,b*}}

\date{}

\maketitle

\begingroup
\renewcommand{\thefootnote}{\fnsymbol{footnote}}
\footnotetext[1]{Corresponding authors (jiawe@umich.edu and henryliu@umich.edu).}
\endgroup

\begin{singlespace}\centering
\textsuperscript{a}\textit{Department of Civil and Environmental Engineering, University of Michigan, Ann Arbor, MI, USA}

\textsuperscript{b}\textit{Transportation Research Institute, University of Michigan, Ann Arbor, MI, USA}
\end{singlespace}

\section*{Abstract}

Scenario mining retrieves events of interest from large collections of multimodal autonomous vehicle (AV) driving logs. Existing methods struggle to identify and evaluate the evidence required by open-ended natural-language queries with sufficient accuracy and efficiency. To address this limitation, we present \textbf{Argonaut}, an evidence-aware framework for natural-language scenario mining. In Argonaut, a large language model planner identifies the evidence required by each query and selects the appropriate retrieval pathway. For queries defined by structured evidence such as actor motion and map geometry, the symbolic matching pathway translates open-ended descriptions into logical combinations of predefined atomic functions and evaluates them deterministically. For queries requiring visual evidence such as object appearance or scene context, the visual reasoning pathway uses a vision-language model to localize events directly in camera footage and link the observed actors to their 3D tracks. In the CVPR 2026 Argoverse 2 Scenario Mining Challenge, Argonaut ranks first in log-level retrieval (80.75 Log Balanced Accuracy) and actor-level tracking (55.11 HOTA-Track), and second in timestamp-level localization (75.50 Timestamp Balanced Accuracy) and temporal actor tracking (37.04 HOTA-Temporal), substantially outperforming existing code-generation baselines across all four metrics. Ablation studies show that evidence-aware routing improves all four retrieval metrics over relying on either pathway alone, enabling Argonaut to retrieve diverse driving scenarios with high accuracy and low inference cost. These results establish Argonaut as a practical framework for building targeted collections of real-world driving events for AV development and evaluation. Our code will be available at \url{https://michigan-traffic-lab.github.io/Argonaut/}.

\hfill\break%
\noindent\textit{Keywords}: Scenario mining, Autonomous vehicles, Natural-language retrieval, Vision-language models

\section{Introduction}

\begin{figure}[!t]
\centering
\includegraphics[width=\linewidth]{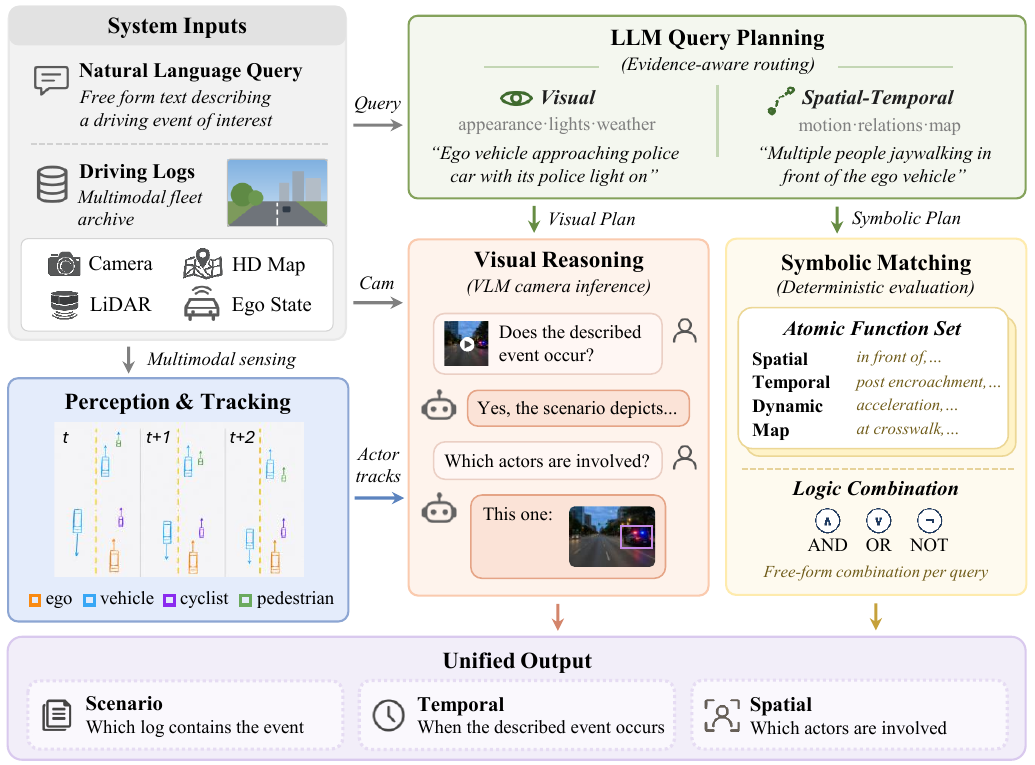}
\caption{Overview of the Argonaut architecture.}
\label{fig:architecture}
\end{figure}

Commercial autonomous vehicle (AV) fleets now achieve lower crash rates than human drivers within their operational design domains~\cite{kusano2025comparison}. Further improvements in AV safety depend on handling rare, safety-critical scenarios in real-world driving~\cite{liu2024rarity}. Recent robotaxi recalls illustrate this challenge, with incidents involving vehicles passing stopped school buses with extended stop arms or entering freeway lanes closed for active construction~\cite{nhtsa2025schoolbus,nhtsa2026waymo}. The rarity of these events~\cite{feng2026dense} makes them costly to capture through on-road data collection and difficult to identify within vast volumes of driving data.

Scenario mining aims to extract driving events of interest from recorded data, localizing them in time and identifying the actors involved~\cite{li2024datacentric}. Such data may be collected onboard by instrumented AVs~\cite{caesar2020nuscenes,wilson2021argoverse2} and everyday dashcams~\cite{yu2020bdd100k}, or externally by roadside sensors~\cite{zimmer2024tumtraf} and drones~\cite{krajewski2018highd}. Different applications call for different events: in transportation research, mined events support studies of traffic patterns~\cite{barmpounakis2020pneuma} and road-user behavior~\cite{wang2019cutin}; in AV development, they provide training data for driving policies~\cite{hu2023uniad,jiang2023vad} and test cases for evaluating their performance~\cite{riedmaier2020survey,sun2025terasim}.

Early scenario mining methods apply hand-crafted rules over structured information, such as actor trajectories and map geometry, to identify event types~\cite{degelder2020scenariomining,guo2023scenarioextraction}.
Since each type needs a predefined rule, these methods can retrieve only a limited range of scenarios. Free-form natural-language queries provide a more general way to specify target events~\cite{davidson2026refav}, but require the system to interpret open-ended descriptions. To handle such queries, recent methods use large language models (LLMs) or LLM-based coding agents to translate each query into an executable program~\cite{davidson2026refav,smagent2025}. However, the generated programs can contain logic errors or fail at runtime. These methods also typically operate on structured information, which omits appearance and environmental cues. To capture these cues, vision-language model (VLM)-based approaches match queries directly against camera footage through text--image similarity~\cite{clip2021,sohn2024retrieval} or generative reasoning~\cite{drivelm2024,Ki_2025_ICCV}. Nevertheless, VLMs are expensive to run at scale and struggle with the spatial and topological reasoning that many queries require. These complementary strengths and limitations motivate a retrieval framework that selects structured or visual evidence according to the requirements of each query.

We present \textbf{Argonaut}, an evidence-aware framework for natural-language scenario mining in AV driving logs (Figure~\ref{fig:architecture}). Given a log, Argonaut first uses a 3D multi-object tracker to estimate the trajectories of surrounding actors from its sensor data. For each natural-language query, an LLM-based query planner identifies the target actors and determines the required evidence. When all conditions in a query rely on structured evidence, such as actor kinematics, spatial relations, and map topology, the planner routes it to the symbolic matching pathway. This pathway then expresses the query as logical combinations of predefined atomic functions and evaluates them deterministically. When a query depends on visual evidence, the planner routes it to the visual reasoning pathway, which uses a VLM to examine camera footage and link the observed actors to their tracks. Both pathways produce results at the same three levels: which logs contain the event, when it occurs, and which actors are involved. Together, these components meet the heterogeneous evidence requirements of open-ended queries, providing a system-level solution for scenario mining across AV fleets.
The main contributions of this work are summarized as follows:
\begin{itemize}
    \item Argonaut establishes an evidence-aware framework for natural-language scenario mining. Its query planner identifies the conditions specified in each query and routes it to one of two complementary pathways based on the evidence needed for evaluation. This design handles diverse evidence requirements and generalizes to previously unseen queries.
    \item Our symbolic matching pathway uses an LLM to compose predefined atomic functions from open-ended queries. This design combines the flexibility of language understanding with the efficiency and reliability of deterministic evaluation over structured driving data. Our visual reasoning pathway uses a VLM to localize events in camera footage and link the participating actors to their 3D tracks. This extends fine-grained spatiotemporal retrieval to events defined by complex visual cues.
    \item We evaluate Argonaut on the CVPR 2026 Argoverse 2 Scenario Mining Challenge~\cite{davidson2026refav}. It ranks first in log-level and actor-level retrieval (Log BA and HOTA-Track), and second in timestamp-level event detection (Timestamp BA) and actor tracking within the event interval (HOTA-Temporal). It substantially outperforms both code-generation baselines, RefProg~\cite{davidson2026refav} and SM-Agent~\cite{smagent2025}, on all four metrics.
    \item We compare a broad range of commercial and open-source VLMs as visual reasoning backbones to characterize the trade-off between retrieval accuracy and inference cost. Ablation studies further show that routing queries according to their evidence requirements improves all four metrics over using either pathway alone.
\end{itemize}

The remainder of this paper is organized as follows. Section~\ref{sec:related_work} reviews prior work on scenario mining and vision-language scenario understanding. Section~\ref{sec:methodology} presents the Argonaut framework. Section~\ref{sec:experiments} describes the experimental setup and presents the results and analyses. Finally, Section~\ref{sec:conclusions} concludes the paper.

\section{Related Work}
\label{sec:related_work}

\subsection{Structured Scenario Extraction from Driving Logs}
\label{sec:related_structured}
Scenario mining identifies safety-critical events and representative interactions in fleet recordings to support autonomous driving validation~\cite{zhang2021critical}.
Early methods detect target scenarios using rules engineered separately for each event type.
For example, \citet{degelder2020scenariomining} discretize vehicle motions and lane positions into state tags (e.g., braking, lane changing, and vehicle following) and detect scenarios (e.g., cut-ins, cut-outs, and overtaking) as fixed sequences of these tags.
However, rigid sequence matching fails when measurement noise introduces state flickers or spurious intermediate tags.
To address this, \citet{elspas2021segmentation} train a 1D convolutional network on tag-sequence detections, allowing the model to recognize maneuvers even when such noise disrupts exact sequence boundaries.
\citet{tenbrock2021conscend} detect lead-vehicle braking and cut-in maneuvers in highD drone recordings~\cite{krajewski2018highd} and filter them with kinematic thresholds, such as a maximum ego speed and a minimum braking deceleration, yielding more than 340 concrete test scenarios.
To support diverse scenarios systematically, subsequent frameworks decompose driving interactions into composable spatiotemporal primitives.
For instance, \citet{guo2023scenarioextraction} apply a multi-tier tagging framework to the Waymo Open Motion Dataset~\cite{ettinger2021large}, classifying driving scenes with three complementary tiers of tags: individual actor motions, actor-environment relationships, and pairwise actor interactions.
By combining tags across tiers, the method identifies complex multi-actor encounters and extracts over 215{,}000 interactive scenarios from the dataset.
For the nuPlan benchmark~\cite{caesar2021nuplan}, \citet{karnchanachari2024nuplan} define 73 scenario types by composing atomic spatiotemporal conditions and query 1{,}200 hours of driving logs for matching instances.
Similarly, \citet{schuldes2024scenariocenter} structure driving logs into a graph database, modeling detected maneuvers and road lanes as nodes linked by spatiotemporal edges.
Target scenarios, such as a vehicle cutting in ahead of an adjacent car, are then retrieved through graph pattern matching.

Unsupervised scenario discovery identifies driving patterns directly from unlabeled data, which can reveal event types that manually specified rules may not anticipate.
For example, \citet{weber2023} extract test scenarios from urban intersection recordings by clustering kinematic trajectory features with DBSCAN, isolating maneuvers such as unprotected left turns.
Focusing on vehicle interactions, \citet{wang2020encounter} encode pairwise vehicle trajectories with sequence-to-sequence autoencoders and cluster the resulting embeddings with Gaussian Mixture Models to identify cut-ins, car-following, and merging.
To capture safety-critical events, \citet{expertlasts2022} regularize an autoencoder with metrics such as Time-to-Collision, separating routine maneuvers from high-risk edge cases.
However, these methods remain restricted to coarse, recurring maneuver classes.

\subsection{Natural-Language Scenario Mining}
\label{sec:related_nl_mining}
Natural-language scenario mining retrieves driving events that match free-form textual descriptions.
This allows users to specify any target event at query time, including detailed cases that fall outside engineered rules and discovered maneuver classes.
The RefAV benchmark~\cite{davidson2026refav} formalizes this task on multi-sensor driving logs from the Argoverse 2 dataset~\cite{wilson2021argoverse2}.
It pairs natural-language descriptions of complex multi-actor maneuvers with synchronized camera, lidar, and HD map data.
For each query, the benchmark establishes ground-truth temporal intervals and 3D bounding box trajectories for the participating actors.
As the official baseline for RefAV, RefProg~\cite{davidson2026refav} prompts an LLM to translate each natural-language query into an executable Python program.
The program processes 3D bounding boxes and HD maps, evaluates spatial and kinematic conditions, and outputs matching actors and timestamps.
RefProg generates each program in a single pass without execution feedback, so these programs frequently crash at runtime.
SM-Agent~\cite{smagent2025} addresses runtime errors by executing the generated program in a sandbox and using error tracebacks to iteratively refine it.
Still, successful execution does not guarantee retrieval accuracy.
In resolving runtime failures, iterative revisions can alter the program's underlying logic, causing it to drift from the queried event.
To retain the flexibility of query interpretation while ensuring reliable execution, Argonaut's symbolic matching pathway uses an LLM to decompose each query into a logical combination of predefined atomic functions and executes the resulting plan deterministically.

\subsection{Vision-Language Scenario Understanding}
\label{sec:related_vl}
Vision-language approaches evaluate scenario descriptions directly against camera data, capturing appearance and environmental cues that tracked actors and map geometry cannot represent.
One direction uses contrastive vision-language models to align query text and visual features in a shared embedding space.
For example, \citet{sohn2024retrieval} apply CLIP~\cite{clip2021} to onboard driving logs and retrieve static visual concepts such as construction zones or delivery vans by computing cosine similarity between query text embeddings and keyframe image features.
However, evaluating static frames cannot identify dynamic maneuvers.
To model temporal dynamics, CLIP4Clip~\cite{luo2022clip4clip} uses cross-frame attention to produce a global video embedding, yet this embedding cannot isolate individual traffic participants or resolve actor-level spatial interactions.
Another direction uses vision-language foundation models for driving scene understanding.
DriveLM~\cite{drivelm2024} and LingoQA~\cite{lingoqa2024}, for instance, use visual question answering to reason about traffic dynamics and justify ego-vehicle actions.
CARIM~\cite{Ki_2025_ICCV} performs scenario retrieval by prompting a VLM to transcribe driving video clips into textual descriptions and then matching query conditions against these descriptions.
However, converting raw video into text is inherently lossy.
If the captioning model omits critical visual details or transient events during summarization, downstream text matching cannot recover the discarded information.
To preserve fine-grained visual details, Argonaut's visual reasoning pathway applies a VLM directly to camera footage. It localizes the queried event in time and links the observed participants to their 3D tracks, complementing symbolic matching when queries require visual evidence. To the best of our knowledge, Argonaut is the first driving scenario mining method to apply a VLM directly to camera footage to retrieve queried events and identify the actors involved.

\section{Methodology}
\label{sec:methodology}

Given an archive of driving logs and a free-form natural-language query, Argonaut searches the archive by evaluating the query against each log (Figure~\ref{fig:architecture}). From each log, a perception and tracking module extracts the 3D trajectories of surrounding actors; from the query, an LLM planner identifies the target actor roles and determines the required evidence. Queries defined by actor kinematics, spatial relations, and map topology are routed to symbolic matching, whereas queries involving appearance or environmental cues are routed to visual reasoning. Through a unified output format across both pathways, Argonaut retrieves the logs containing the described event, localizes the event within each matching log, and identifies the participating actors through their 3D tracks.

\subsection{Problem Formulation}

Let $\mathcal{L} = \{\ell_1,\ldots,\ell_N\}$ denote an archive of $N$ driving logs. Each log $\ell \in \mathcal{L}$ comprises synchronized sensor streams recorded at timestamps $T_\ell$, a map of the surrounding road network, and the ego pose at each timestamp. Given a free-form natural-language query $q$ describing an event of interest, the task is to retrieve all logs in $\mathcal{L}$ containing the queried event, localize when it occurs, and identify the participating actors.

Argonaut solves this task by evaluating $q$ against each $\ell \in \mathcal{L}$, producing
\begin{equation}
(\hat{y}, \hat{T}, \hat{\mathcal{M}}) = f(\ell, q),
\end{equation}
where $\hat{y} \in \{0, 1\}$ indicates whether $\ell$ contains the event, $\hat{T} \subseteq T_\ell$ is the set of event timestamps, and $\hat{\mathcal{M}}$ is the set of matched actors, each localized as 3D bounding boxes at the timestamps where it participates.

\begin{figure*}[t!]
\centering
\includegraphics[width=\linewidth]{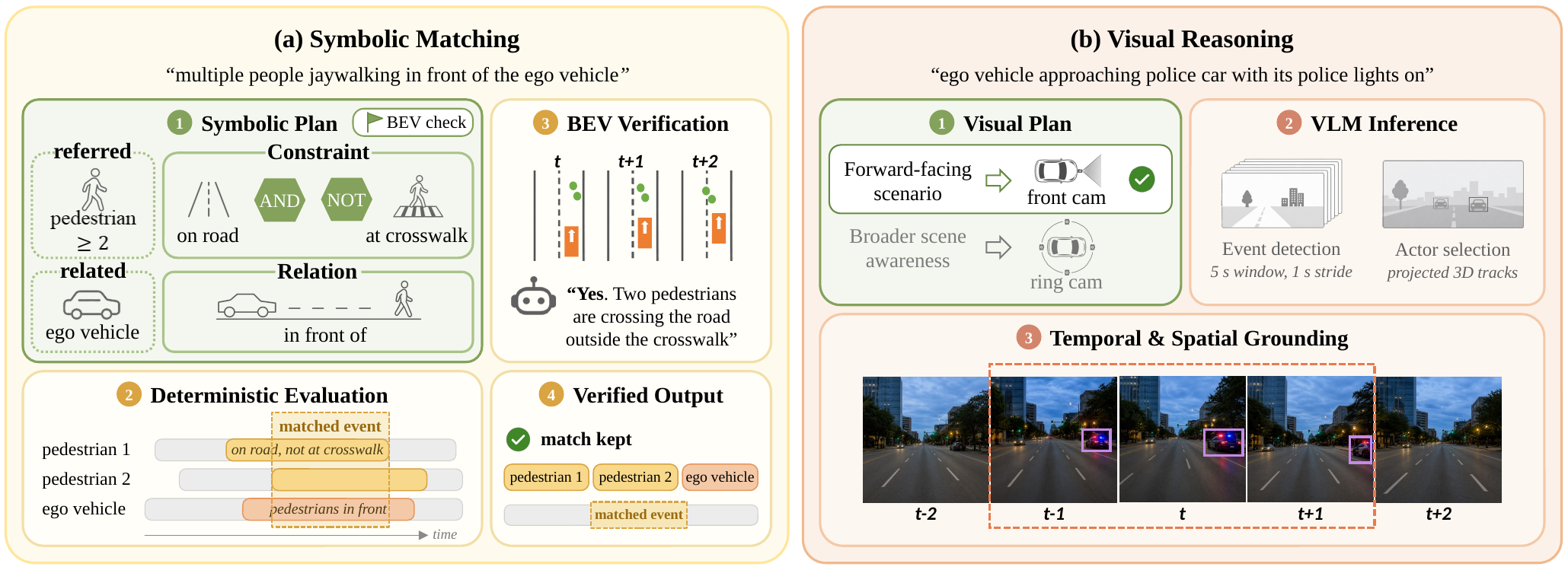}
\caption{Detailed illustration of Argonaut's (a) symbolic matching and (b) visual reasoning pathways on two example queries.}
\label{fig:detailed}
\end{figure*}

\subsection{Perception and Tracking}

To establish which actors are present and how they move over time, Argonaut applies 3D detection and tracking to the synchronized sensor streams of each driving log.
For a given log $\ell$, Eq.~\eqref{eq:perception-tracks} defines the resulting set of tracked actors $\mathcal{A}$ and the representation of each actor:
\begin{equation}
\label{eq:perception-tracks}
\begin{aligned}
\mathcal{A} &= \operatorname{Track}(\ell) = \{a_1, \ldots, a_n\}, \\
a_i &= (c_i, \mathbf{s}_i, \tau_i), \\
\tau_i &= \{(x_i(t), y_i(t), \theta_i(t))\}_{t \in T_i}.
\end{aligned}
\end{equation}
Here, $n$ is the number of actors tracked in $\ell$, and each actor $a_i$ carries category $c_i$ and 3D bounding box dimensions $\mathbf{s}_i$.
Its trajectory $\tau_i$ records the planar position $(x_i(t), y_i(t))$ and heading $\theta_i(t)$ at each tracked timestamp $t \in T_i$.
This tracked actor set $\mathcal{A}$ serves as a shared input to both pathways: symbolic matching evaluates spatiotemporal conditions over the trajectories, while visual reasoning identifies the tracked actors that correspond to the participants observed in the camera footage.

\subsection{Query Planning}

A free-form query $q$ describes an event without explicitly specifying how to search for it.
Locating the event in a log requires establishing which actors are involved and what evidence can verify its occurrence.
Argonaut uses an LLM planner to extract the actor roles from $q$, select the retrieval pathway suited to this evidence, and generate the corresponding plan.
Supplementary Material Section~\ref{supp:qp} details the prompt designs and decision rules for these planning stages.

First, the planner identifies a primary \emph{referred actor}~\cite{wu2023rmot,wu2025nuprompt} whose behavior defines the queried event, along with an optional \emph{related actor} (or group of actors) that interacts with it.
The planner also specifies the eligible actor categories for each role: $\mathcal{C}_{\mathrm{ref}}$ for the referred actor and $\mathcal{C}_{\mathrm{rel}}$ for the related actor.
For example, in \emph{``multiple people jaywalking in front of the ego vehicle,''} $\mathcal{C}_{\mathrm{ref}}$ contains the pedestrian category and $\mathcal{C}_{\mathrm{rel}}$ contains only the ego vehicle.
Filtering the tracked actor set $\mathcal{A}$ by these categories yields $\mathcal{A}_{\mathrm{ref}}$ and $\mathcal{A}_{\mathrm{rel}}$, the candidate pools for the referred and related actors, respectively:
\begin{equation}
\begin{aligned}
\mathcal{A}_{\mathrm{ref}} &= \{\, a_i \in \mathcal{A} : c_i \in \mathcal{C}_{\mathrm{ref}} \,\}, \\
\mathcal{A}_{\mathrm{rel}} &= \{\, a_j \in \mathcal{A} : c_j \in \mathcal{C}_{\mathrm{rel}} \,\}.
\end{aligned}
\end{equation}

Next, the planner determines the appropriate pathway based on the evidence required by the query.
When all conditions can be expressed through kinematics, spatial relations, and map topology (e.g., \emph{``multiple people jaywalking \ldots''}), the query is dispatched to the symbolic matching pathway.
Conversely, if any condition in $q$ requires visual evidence (e.g., \emph{``ego vehicle approaching police car with its police lights on''}), the query is routed to the visual reasoning pathway.

Finally, the planner generates a plan for the query under the selected pathway (Figure~\ref{fig:detailed}).
For symbolic matching, it decomposes the query into structured constraints over the candidate actors, forming the symbolic plan $\pi_{\mathrm{sym}}$; it also flags whether the matches require bird's-eye view verification.
For visual reasoning, it selects which cameras to evaluate alongside the candidate actors, forming the visual plan $\pi_{\mathrm{vis}}$.
Sections~\ref{sec:symbolic_matching} and~\ref{sec:visual_reasoning} detail the formulation of these plans and their execution in each pathway.

\subsection{Symbolic Matching}
\label{sec:symbolic_matching}
The symbolic matching pathway (Figure~\ref{fig:detailed}a) handles the dispatched queries defined by actor kinematics, spatial relations, and map topology.
Prior work on such queries falls into two paradigms.
Atomic function-based approaches combine deterministic primitives but do not support free-form textual queries.
Program-synthesis methods prompt LLMs to translate such queries into executable code, but are prone to crashes and logic drift.
Argonaut combines the strengths of both paradigms: it establishes a library of 33 atomic functions, and the query planner decomposes queries into logical combinations of these primitives.
Table~\ref{tab:atomic} summarizes these functions, and Supplementary Material Section~\ref{supp:api} provides their full API specifications.

\begin{table}[t]
\centering
\caption{Inventory of the 33 symbolic atomic functions.}
\label{tab:atomic}
\footnotesize
\setlength{\tabcolsep}{3.5pt}
\begin{tabular}{L{82pt} C{27pt} C{44pt} C{27pt} C{38pt} C{24pt} L{176pt}}
\toprule
\textbf{Atomic Function} & \textbf{Unary} & \textbf{Relational} & \textbf{Static} & \textbf{Dynamic} & \textbf{Map} & \textbf{Description} \\
\midrule
\textit{mobile} & \cmark & & & \cmark & & Actor speed exceeds a motion threshold. \\
\textit{acceleration} & \cmark & & & \cmark & & Actor acceleration exceeds a positive threshold. \\
\textit{braking} & \cmark & & & \cmark & & Actor deceleration exceeds a braking threshold. \\
\textit{turning left} & \cmark & & & \cmark & & Actor heading turns left over a time window. \\
\textit{turning right} & \cmark & & & \cmark & & Actor heading turns right over a time window. \\
\textit{U-turn} & \cmark & & & \cmark & & Vehicle makes a compact heading reversal. \\
\textit{left lane change} & \cmark & & & \cmark & & Actor shifts left with forward progress. \\
\textit{right lane change} & \cmark & & & \cmark & & Actor shifts right with forward progress. \\
\textit{nudge left} & \cmark & & & \cmark & & Actor makes a small leftward lateral shift. \\
\textit{nudge right} & \cmark & & & \cmark & & Actor makes a small rightward lateral shift. \\
\textit{stopped} & \cmark & & \cmark & & & Actor speed is below a stop threshold. \\
\textit{parked} & \cmark & & \cmark & & & Actor barely moves over a time window. \\
\textit{near intersection} & \cmark & & \cmark & & \cmark & Actor is close to an intersection. \\
\textit{at crosswalk} & \cmark & & \cmark & & \cmark & Actor is at a crosswalk. \\
\textit{near crosswalk} & \cmark & & \cmark & & \cmark & Actor is close to a crosswalk. \\
\textit{on intersection} & \cmark & & \cmark & & \cmark & Actor is inside an intersection. \\
\textit{in bike lane} & \cmark & & \cmark & & \cmark & Actor is in a bike lane. \\
\textit{in bus lane} & \cmark & & \cmark & & \cmark & Actor is in a bus lane. \\
\textit{in vehicle lane} & \cmark & & \cmark & & \cmark & Actor is in a vehicle lane. \\
\textit{on road} & \cmark & & \cmark & & \cmark & Actor is on the drivable road. \\
\textit{same lane} & & \cmark & \cmark & & \cmark & Actors travel in the same lane. \\
\textit{in front of} & & \cmark & \cmark & & & Target is ahead within distance margins. \\
\textit{behind} & & \cmark & \cmark & & & Target is behind within distance margins. \\
\textit{second in front of} & & \cmark & \cmark & & & Target ranks second ahead of reference. \\
\textit{second behind} & & \cmark & \cmark & & & Target ranks second behind reference. \\
\textit{on left} & & \cmark & \cmark & & & Target is to the left within distance margins. \\
\textit{on right} & & \cmark & \cmark & & & Target is to the right within distance margins. \\
\textit{in range} & & \cmark & \cmark & & & Target lies within a specified distance range. \\
\textit{approaching} & & \cmark & & \cmark & & Target closes distance to reference. \\
\textit{overtake on left} & & \cmark & & \cmark & & Target passes reference on the left side. \\
\textit{overtake on right} & & \cmark & & \cmark & & Target passes reference on the right side. \\
\textit{opposite direction} & & \cmark & & \cmark & & Actors move in opposite directions. \\
\textit{post-encroachment} & & \cmark & & \cmark & & Actors pass the same spot in quick succession. \\
\bottomrule
\end{tabular}
\end{table}

\textbf{Symbolic plan.} The following notation formalizes how these functions form query-level constraints:
\begin{itemize}
\item $\Phi$: the library of atomic functions, categorized by actor scope (unary vs.\ relational), behavior type (static state vs.\ dynamic motion), and map dependence.
\item $p \in \Phi$: a unary function; $p(a, t)$ tests whether actor $a$ satisfies a property at timestamp $t$.
\item $P$: an actor-level constraint formed by logical combinations of unary functions, such as $p_1 \wedge p_2$ (AND), $p_1 \vee p_2$ (OR), or $\neg p_1$ (NOT), evaluated as $P(a, t)$.
\item $r \in \Phi$: a relational function; $r(a_i, a_j, t)$ tests whether referred actor $a_i$ and related actor $a_j$ jointly satisfy a property at timestamp $t$.
\item $R$: a relational constraint formed by logical combinations of relational functions, evaluated as $R(a_i, a_j, t)$ for referred actor $a_i$ and related actor $a_j$.
\end{itemize}

For each query, the planner composes these constraints from the shared library: $P_{\mathrm{ref}}$ on the referred actor, $P_{\mathrm{rel}}$ on the related actor, and $R$ between them.
Together with candidate pools $\mathcal{A}_{\mathrm{ref}}$ and $\mathcal{A}_{\mathrm{rel}}$, this defines the symbolic plan $\pi_{\mathrm{sym}}$:
\begin{equation}
\label{eq:symbolic-plan}
\pi_{\mathrm{sym}} := (\mathcal{A}_{\mathrm{ref}}, \mathcal{A}_{\mathrm{rel}}, P_{\mathrm{ref}}, P_{\mathrm{rel}}, R).
\end{equation}
For queries without a related actor, the related constraint $P_{\mathrm{rel}}$ and relation $R$ do not apply, so the plan reduces to $(\mathcal{A}_{\mathrm{ref}}, P_{\mathrm{ref}})$ and is evaluated on the referred actor alone.

Each atomic function operates with default parameters set to represent common driving conditions.
For example, given the query \emph{``vehicle accelerating,''} the planner constrains the vehicle with \textit{acceleration} at its default minimum of $0.75\,\mathrm{m/s^2}$.
When queries introduce further conditions, the planner overrides these defaults by adopting explicit values when provided (e.g., \emph{``vehicle accelerating more than $3.0\,\mathrm{m/s^2}$''}) or inferring sensible thresholds for qualitative descriptions (e.g., \emph{``vehicle accelerating fast''}).

\textbf{Deterministic evaluation.} With its parameters set, the symbolic plan $\pi_{\mathrm{sym}}$ is executed in two stages: actor-level matching followed by relational matching.
Actor-level matching evaluates $P_{\mathrm{ref}}$ on each candidate in $\mathcal{A}_{\mathrm{ref}}$ and $P_{\mathrm{rel}}$ on each candidate in $\mathcal{A}_{\mathrm{rel}}$, collecting the timestamps at which the constraint holds: $T_i^{\mathrm{ref}}$ for referred actor $a_i$ and $T_j^{\mathrm{rel}}$ for related actor $a_j$.
Actors with at least one such timestamp form the qualifying sets $\mathcal{S}_{\mathrm{ref}}$ and $\mathcal{S}_{\mathrm{rel}}$:
\begin{equation}
\begin{aligned}
\mathcal{S}_{\mathrm{ref}} &= \big\{\, (a_i, T_i^{\mathrm{ref}}) : a_i \in \mathcal{A}_{\mathrm{ref}},\ T_i^{\mathrm{ref}} = \{\, t \in T_i : P_{\mathrm{ref}}(a_i, t) \,\} \neq \emptyset \,\big\}, \\
\mathcal{S}_{\mathrm{rel}} &= \big\{\, (a_j, T_j^{\mathrm{rel}}) : a_j \in \mathcal{A}_{\mathrm{rel}},\ T_j^{\mathrm{rel}} = \{\, t \in T_j : P_{\mathrm{rel}}(a_j, t) \,\} \neq \emptyset \,\big\}.
\end{aligned}
\end{equation}
Relational matching then pairs qualifying actors over their shared timestamps.
For each $(a_i, T_i^{\mathrm{ref}}) \in \mathcal{S}_{\mathrm{ref}}$ and $(a_j, T_j^{\mathrm{rel}}) \in \mathcal{S}_{\mathrm{rel}}$, the joint matches are collected in
\begin{equation}
\mathcal{J} = \big\{\, (a_i, a_j, T_{ij}) : T_{ij} = \{\, t \in T_i^{\mathrm{ref}} \cap T_j^{\mathrm{rel}} : R(a_i, a_j, t) \,\} \neq \emptyset \,\big\}.
\end{equation}
When a query specifies actor cardinality, the symbolic plan also specifies a required actor count.
For example, in \emph{``multiple people jaywalking in front of the ego vehicle,''} the quantifier \emph{``multiple''} applies to the pedestrians and sets the count to two.
Symbolic matching enforces this count constraint on $\mathcal{J}$ by retaining a timestamp $t$ only if at least the required number of distinct actors of the counted role match at $t$.

The outputs follow directly from $\mathcal{J}$: the log contains the queried event whenever $\mathcal{J}$ is non-empty, and the event timestamps and matched actors are the unions of those across all joint matches, with each actor localized over its own matched timestamps:
\begin{equation}
\begin{aligned}
\hat{y} &= \mathbf{1}\big[\mathcal{J} \neq \emptyset\big], \\
\hat{T} &= \textstyle\bigcup_{(a_i, a_j, T_{ij}) \in \mathcal{J}}\, T_{ij}, \\
\hat{\mathcal{M}} &= \textstyle\bigcup_{(a_i, a_j, T_{ij}) \in \mathcal{J}}\, \{a_i, a_j\}.
\end{aligned}
\end{equation}

\begin{figure}[t!]
\centering
\includegraphics[width=0.485\linewidth]{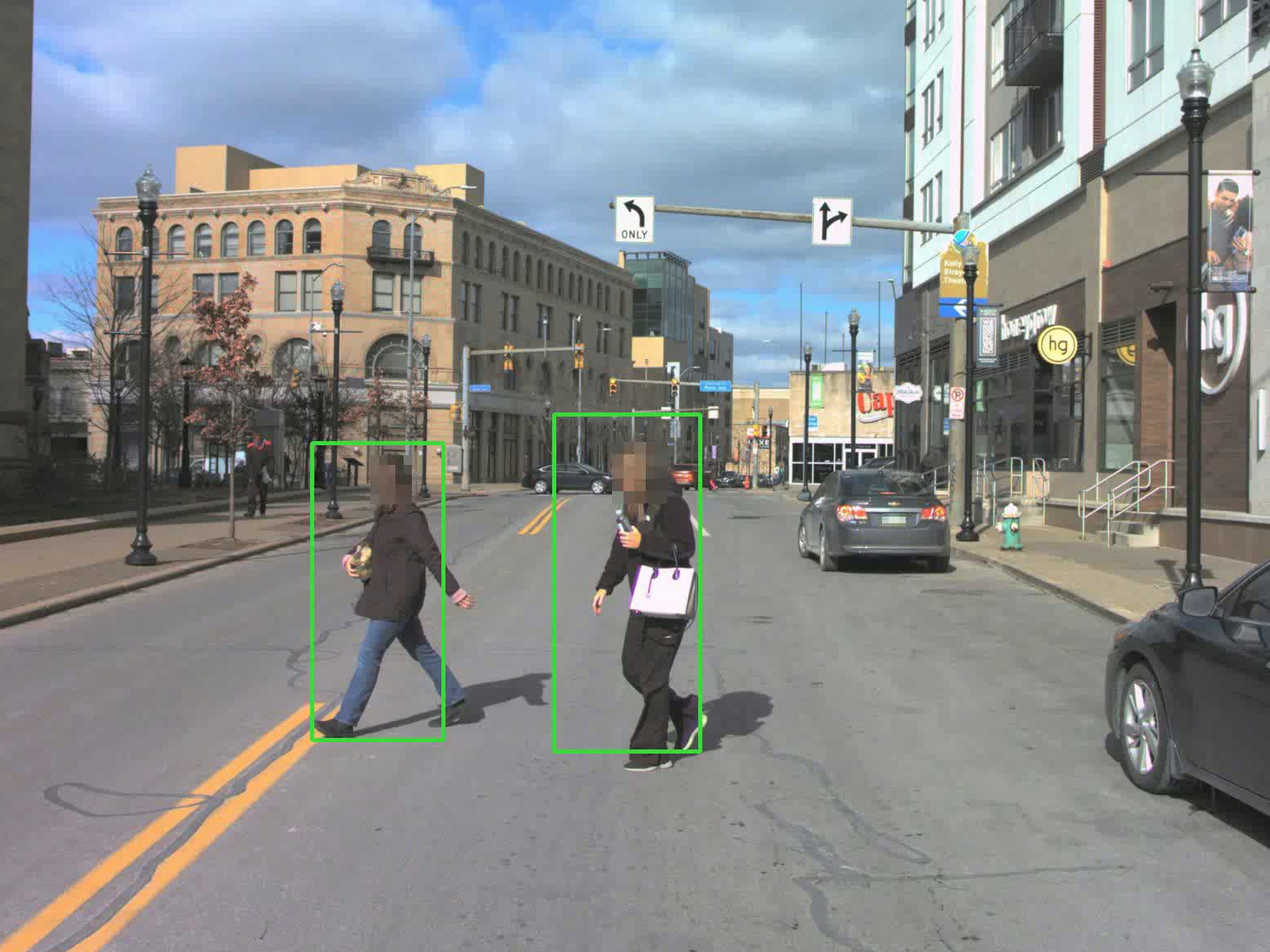}\hspace{0.015\linewidth}%
\includegraphics[width=0.485\linewidth]{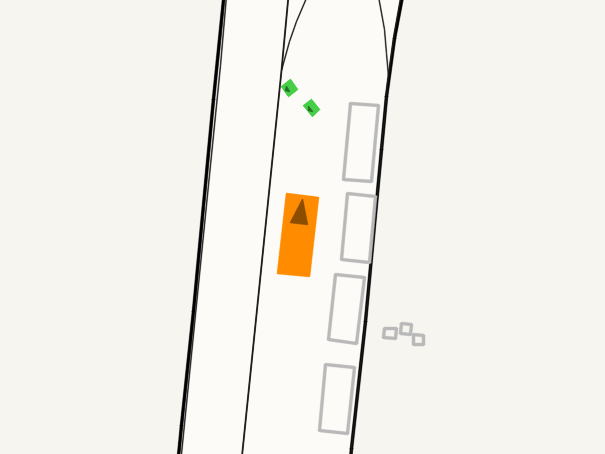}
\caption{A scenario mined by symbolic matching for the query \emph{``multiple people jaywalking in front of the ego vehicle.''} Left: the front camera view, with the two referred pedestrians outlined in green. Right: the corresponding bird's-eye view, with the same two pedestrians in green, the ego vehicle in orange, and other tracked actors in gray.}
\label{fig:symbolic-example}
\end{figure}

Figure~\ref{fig:symbolic-example} shows an example match for the jaywalking query above.
Here, the referred pedestrians carry the constraint $P_{\mathrm{ref}} = \textit{on road} \wedge \neg\,\textit{at crosswalk}$, the related ego vehicle carries no constraint, and the relation is $R = \textit{in front of}$.
The captured scene depicts a downtown street where two pedestrians cross the road ahead of the ego vehicle away from any marked crosswalk.

In this design, a new query requires only a new composition of functions from the shared library, rather than a query-specific implementation.
This decouples interpretation from execution: the planner generalizes to unseen queries, and the atomic functions execute every plan deterministically.
A matching error can also be traced to a specific function, and correcting that function improves every query that depends on it.

\begin{figure}[t!]
\centering
\makebox[0.322\linewidth]{\small \textbf{T\textsubscript{1}}}\hspace{0.0119\linewidth}%
\makebox[0.322\linewidth]{\small \textbf{T\textsubscript{2}}}\hspace{0.0119\linewidth}%
\makebox[0.322\linewidth]{\small \textbf{T\textsubscript{3}}}\\[2pt]
\includegraphics[width=0.322\linewidth]{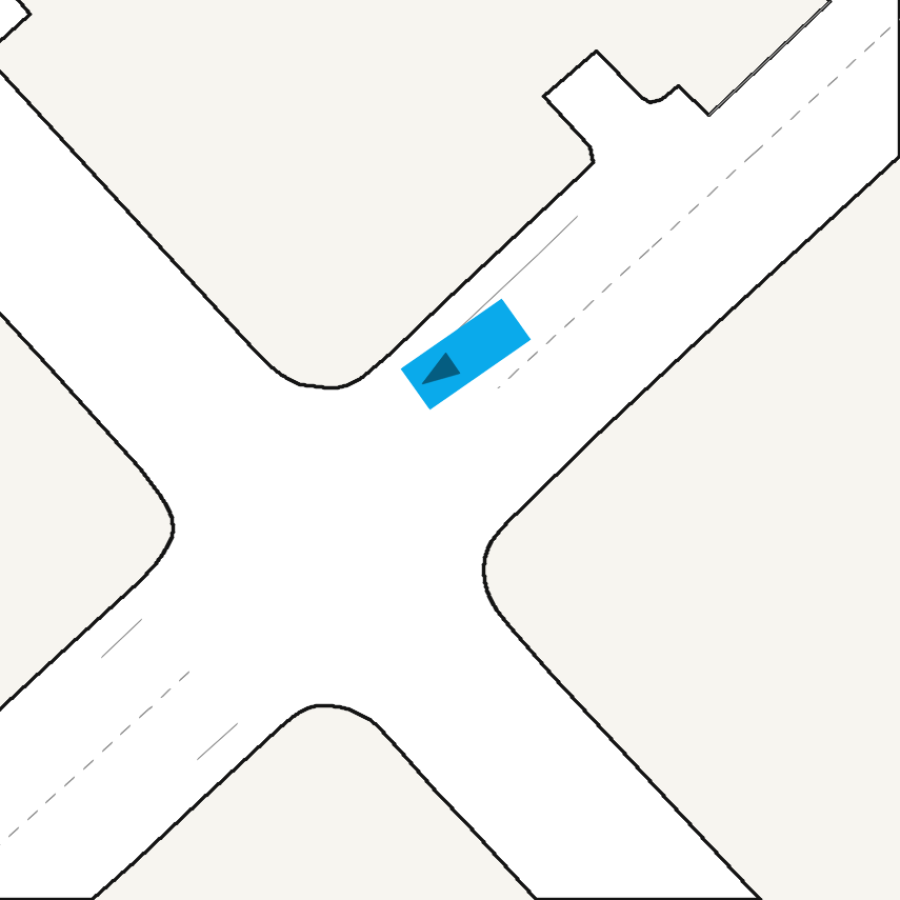}\hspace{0.0119\linewidth}%
\includegraphics[width=0.322\linewidth]{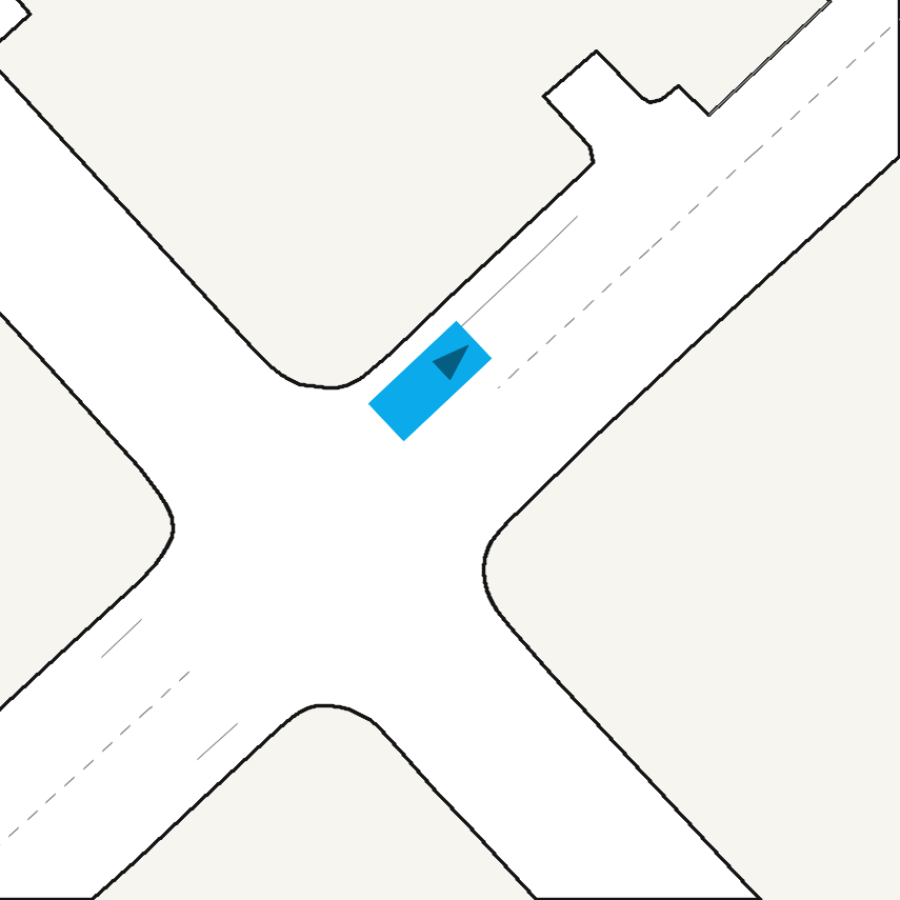}\hspace{0.0119\linewidth}%
\includegraphics[width=0.322\linewidth]{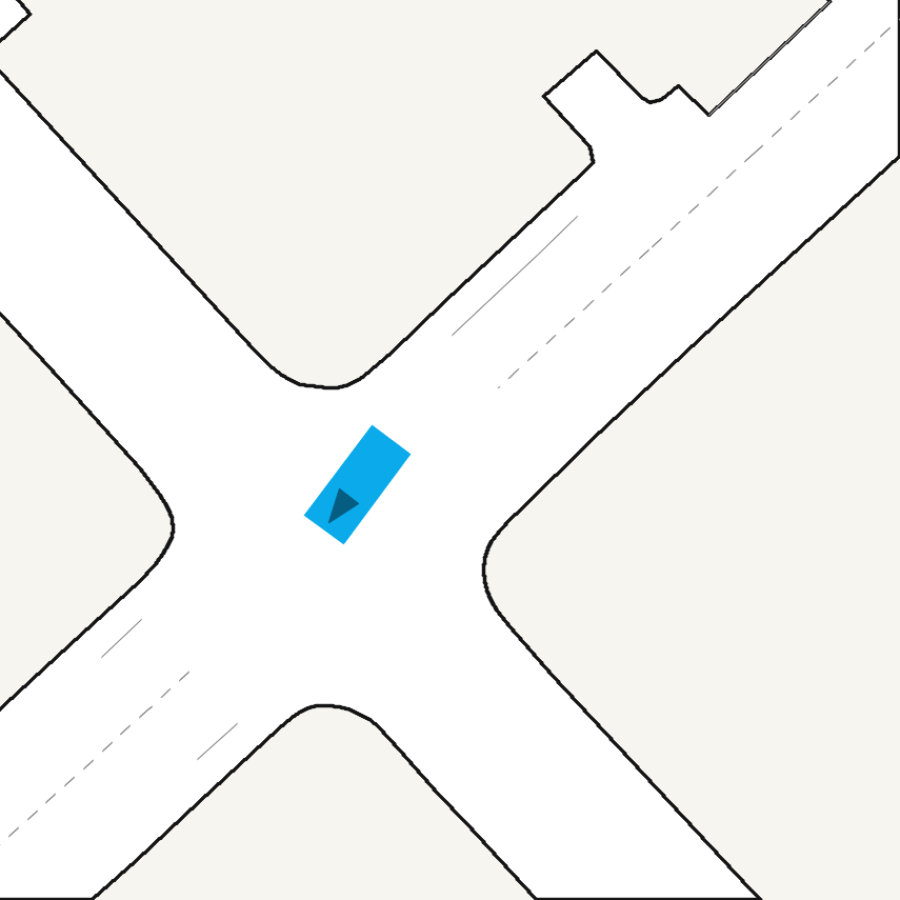}\\[2pt]
\parbox{\linewidth}{\raggedright\small (a) Tracker-induced false positive for \emph{``car turning right.''} The vehicle barely advances while its estimated heading flips, but the verifier identifies a left turn rather than the queried right turn and rejects the match.}\\[5pt]
\includegraphics[width=0.322\linewidth]{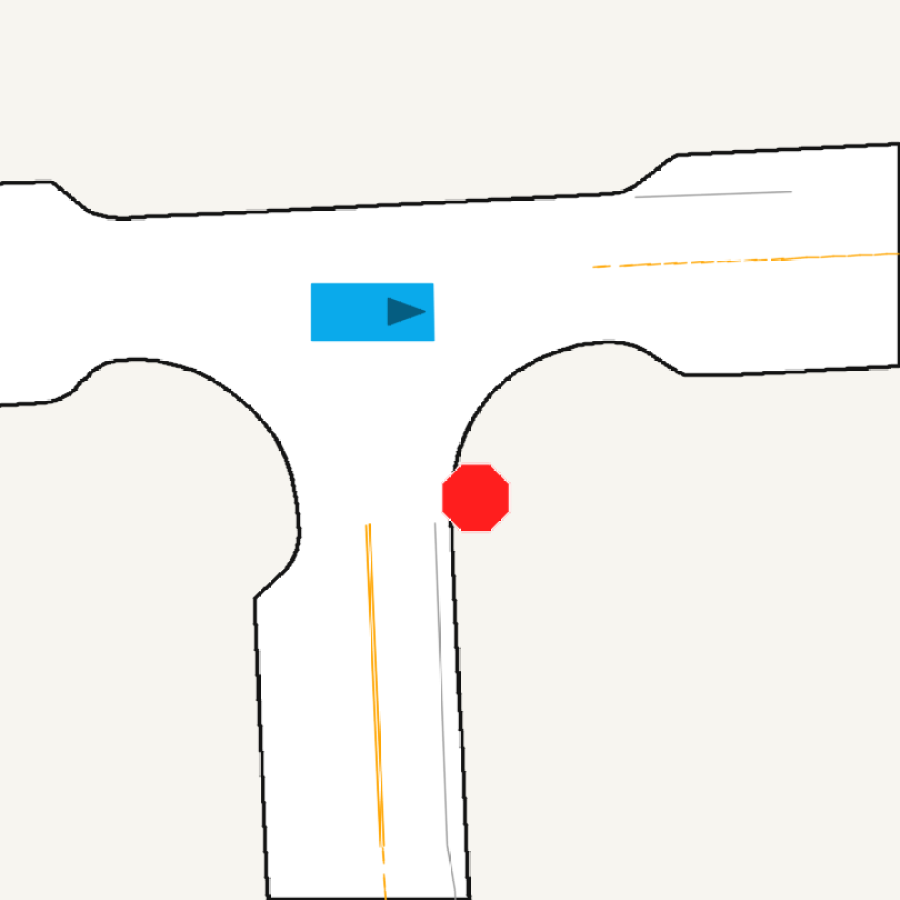}\hspace{0.0119\linewidth}%
\includegraphics[width=0.322\linewidth]{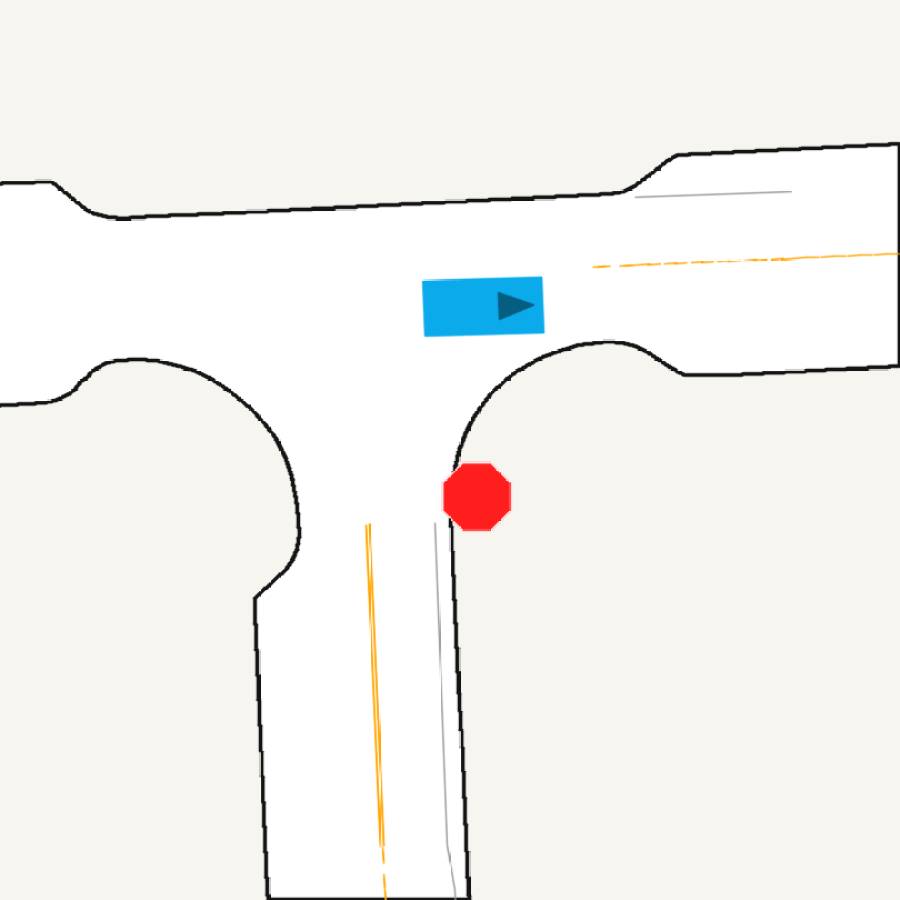}\hspace{0.0119\linewidth}%
\includegraphics[width=0.322\linewidth]{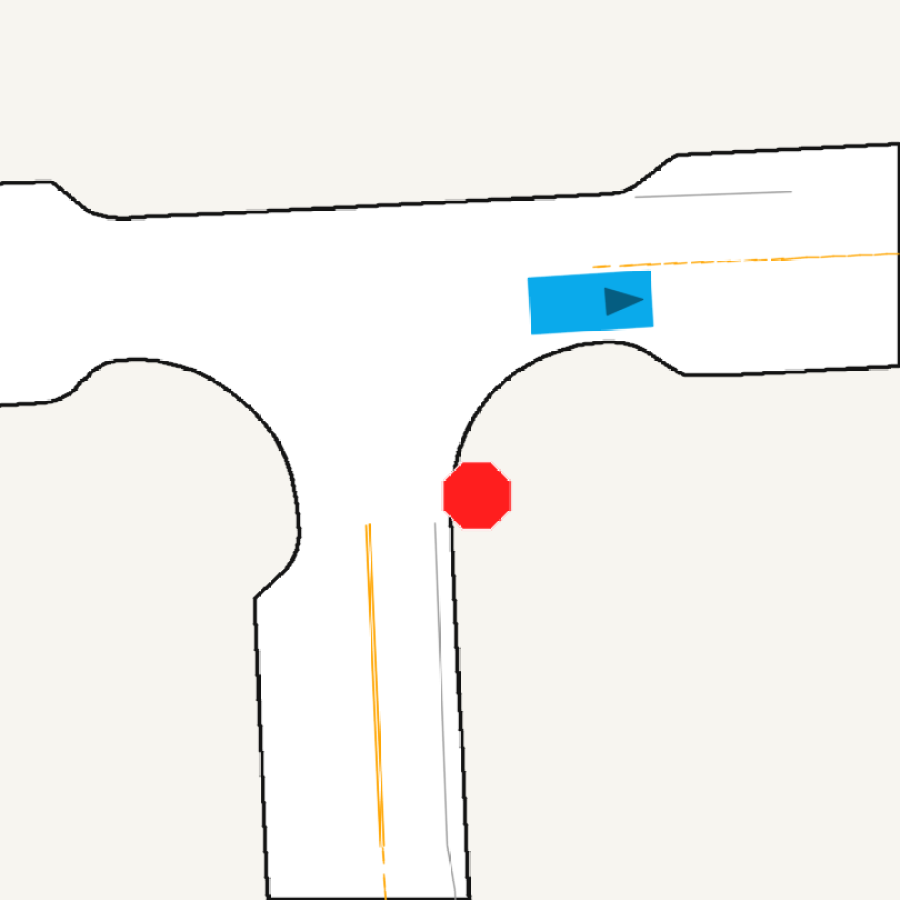}\\[2pt]
\parbox{\linewidth}{\raggedright\small (b) Map-context false positive for \emph{``active vehicle at stop sign.''} The vehicle travels on the main road rather than the lane controlled by the stop sign, so the verifier rejects the match.}
\caption{Examples of false-positive symbolic matches rejected through BEV verification. Each row shows three frames in temporal order from the rendered BEV clip supplied directly to the VLM verifier together with the query.}
\label{fig:bev-stop-sign-review}
\end{figure}

\textbf{Bird's-eye view (BEV) verification.} The symbolic matching procedure described above can still produce false positives: upstream detection and tracking errors propagate into the matches, and the predefined atomic functions can only approximate some query conditions.
To address these limitations, we add a bird's-eye view verification step using a VLM verifier.
When generating the symbolic plan $\pi_{\mathrm{sym}}$, the planner produces an additional flag indicating whether a query requires this step.
Empirical testing shows that the verifier is reliable on direct spatial relations but less reliable on fine-grained motion estimation such as speed or acceleration, so the planner sets this flag for queries that benefit most from map context.
For flagged queries, the verifier re-examines each positive symbolic match over a rendered BEV clip showing only the matched actors and their immediate map surroundings.
Given this clip and the query, the verifier returns a binary verdict on whether the described event occurs, accompanied by a brief justification (full prompt in Supplementary Material Section~\ref{supp:bev}).
When the verdict is positive, the symbolic match is retained as is; when the verdict is negative, the match is discarded entirely across the log, timestamp, and actor levels.

Figure~\ref{fig:bev-stop-sign-review} shows rendered BEV frames for two representative cases.
In Figure~\ref{fig:bev-stop-sign-review}a, tracker heading jitter on a slow-moving vehicle artificially inflates its accumulated rotation, causing symbolic matching to falsely identify a right turn; the verifier recognizes the true leftward trajectory and rejects the match.
In Figure~\ref{fig:bev-stop-sign-review}b, symbolic matching accepts an active vehicle passing near a stop sign, but the verifier recognizes that the sign controls the perpendicular road rather than the vehicle's lane and rejects the match.

\subsection{Visual Reasoning}
\label{sec:visual_reasoning}
The visual reasoning pathway (Figure~\ref{fig:detailed}b) uses a VLM to analyze raw camera footage, capturing the appearance and environmental cues that symbolic matching cannot represent.
To limit context length during inference and localize events precisely in time, we process video streams using a five-second sliding window with a one-second stride, sampled at 5\,Hz to yield 25 frames per window.
However, applying this dense sliding-window inference across all ring cameras is computationally expensive.

\textbf{Visual plan.} To mitigate this cost, the query planner selects a targeted camera set $\mathcal{K}_q$ for each query: queries explicitly describing events ahead of the ego vehicle are evaluated on the front camera only, whereas queries whose events may occur in any direction are evaluated on the full set of ring cameras.
Together with the candidate pools, this defines the visual plan $\pi_{\mathrm{vis}}$:
\begin{equation}
\label{eq:visual-plan}
\pi_{\mathrm{vis}} := (\mathcal{A}_{\mathrm{ref}}, \mathcal{A}_{\mathrm{rel}}, \mathcal{K}_q).
\end{equation}

\textbf{VLM event detection.} For each camera $k \in \mathcal{K}_q$, the VLM evaluates every sliding window to determine whether the described event occurs (Supplementary Material Section~\ref{supp:vr-event}).
Let $w$ denote a temporal window covering timestamps $T_w$, and let $\mathcal{W}^{+}_{k}$ denote the set of windows in which the model identifies the event for camera $k$.
The union of their timestamps yields the matched timestamps for camera $k$:
\begin{equation}
\hat{T}_k = \textstyle\bigcup_{w \in \mathcal{W}^{+}_{k}}\, T_w.
\end{equation}

\textbf{VLM actor selection.} The system then localizes the actors involved in the event from the candidate pools $\mathcal{A}_{\mathrm{ref}}$ and $\mathcal{A}_{\mathrm{rel}}$.
For each positive frame $t \in \hat{T}_k$, we project the 3D bounding boxes of candidate tracks visible in camera $k$ onto the image plane and overlay them on the frame.
This annotated frame, along with the candidates' normalized 2D image coordinates and distances from the ego vehicle, is supplied to the VLM (Supplementary Material Section~\ref{supp:vr-actor}).
The VLM evaluates these projected candidates and selects the actors matching the query, yielding selected actors $\mathcal{M}_{k,t}$.
Combining these selections across positive frames yields the camera-level matched actors $\hat{\mathcal{M}}_k$:
\begin{equation}
\hat{\mathcal{M}}_k = \textstyle\bigcup_{t \in \hat{T}_k}\, \mathcal{M}_{k,t}.
\end{equation}
Pooling the camera-level results across $\mathcal{K}_q$ gives the final outputs:
\begin{equation}
\begin{aligned}
\hat{T} &= \textstyle\bigcup_{k \in \mathcal{K}_q}\, \hat{T}_k, \\
\hat{\mathcal{M}} &= \textstyle\bigcup_{k \in \mathcal{K}_q}\, \hat{\mathcal{M}}_k, \\
\hat{y} &= \mathbf{1}\big[\hat{T} \neq \emptyset\big].
\end{aligned}
\end{equation}

\begin{figure}[t]
\centering
\includegraphics[width=0.492\linewidth]{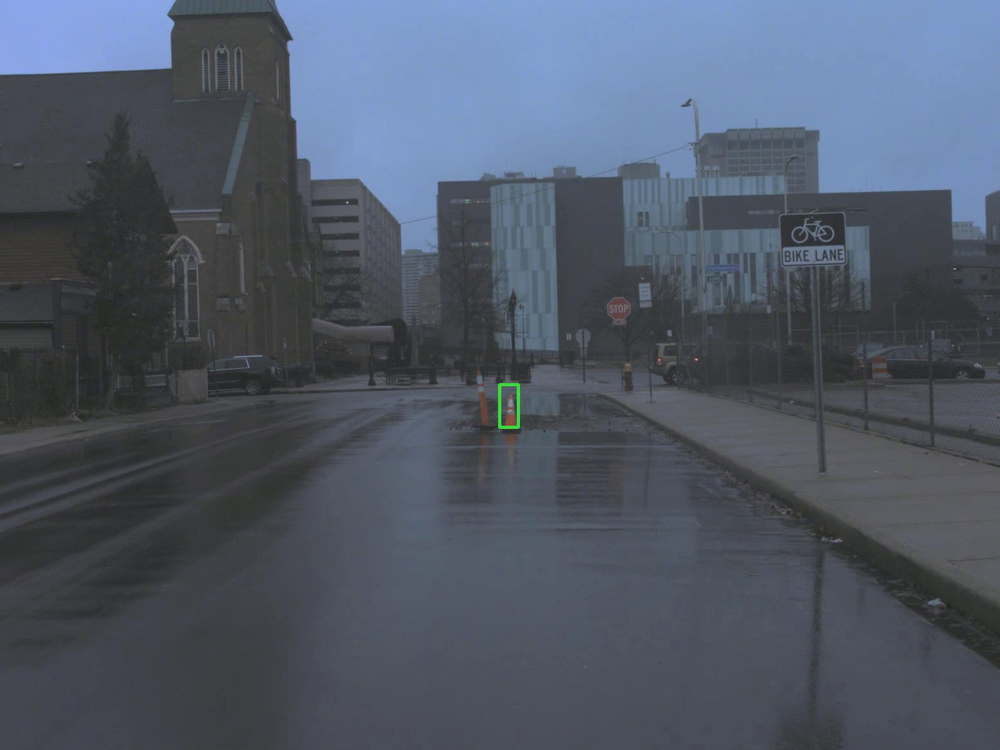}\hfill
\includegraphics[width=0.492\linewidth]{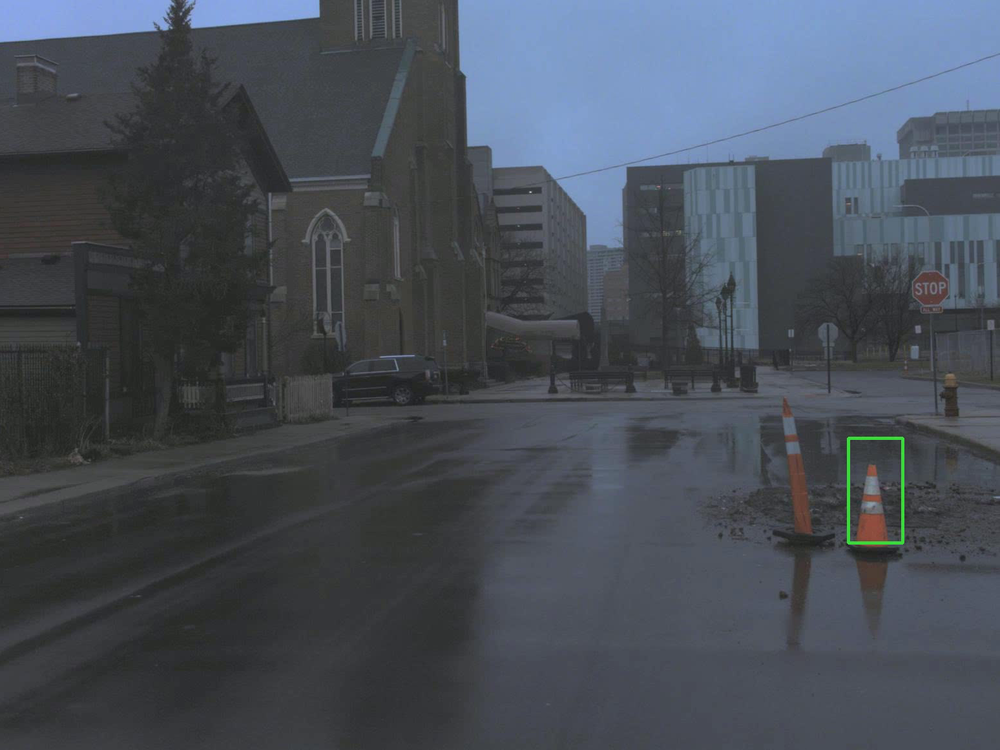}
\caption{A scenario mined by visual reasoning for the query \emph{``construction cone indicating damage to road.''} Two front-camera frames are shown in temporal order. The VLM selects the participating actor from candidate 3D boxes projected and overlaid on the frames, with the matched cone outlined in green. The model reports that \emph{``immediately beside and between the cones, there is a pothole or damaged section of the road surface.''}}
\label{fig:vlm-example}
\end{figure}

Figure~\ref{fig:vlm-example} shows an example match for the query \emph{``construction cone indicating damage to road.''}
The planner assigns all ring cameras for evaluation, since the described event may occur in any direction around the ego vehicle.
The model identifies the event in the front camera and selects the cone beside the damaged surface from the overlaid candidate boxes.

The visual reasoning pathway localizes events defined by appearance and environmental cues in time from camera footage and links the participating actors to their 3D tracks. Across the full pipeline, the planner routes each query by its required evidence, combining efficient symbolic evaluation with direct visual inference in a common retrieval framework.

\section{Experiments}
\label{sec:experiments}

This section presents the experimental evaluation of Argonaut. We first introduce the benchmark, baselines, and evaluation metrics. Next, we show representative query plans and mined scenarios to illustrate both retrieval pathways. Finally, we report quantitative retrieval results, compare vision-language models in accuracy and inference cost, and ablate key design choices.

\subsection{Experimental Setup}
We evaluate Argonaut on the CVPR 2026 Argoverse 2 Scenario Mining Challenge~\cite{wilson2021argoverse2,davidson2026refav}. The benchmark comprises 10{,}000 query-log pairs, partitioned into 7{,}000 for training, 1{,}500 for validation, and 1{,}500 for testing. Each pair associates a natural-language query with a log containing lidar, seven ring cameras, an HD map, and ego poses. For each pair, a mining system must decide whether the queried event occurs in the log and, if so, localize it in time and identify the participating actors.

We compare Argonaut with two code-generation baselines, RefProg~\cite{davidson2026refav} and SM-Agent~\cite{smagent2025}, as well as other challenge submissions. All methods are evaluated with four metrics, each computed per query and averaged across queries:

\begin{itemize}
    \item \textbf{Log Balanced Accuracy (Log BA).} Measures whether the system correctly identifies logs containing the queried event, defined as the mean of the true-positive and true-negative rates.
    \item \textbf{Timestamp Balanced Accuracy (Timestamp BA).} Computes balanced accuracy at the timestamp level to measure how accurately the system localizes the event in time.
    \item \textbf{HOTA-Temporal.} Uses HOTA~\cite{luiten2021hota} to measure detection, association, and localization of the participating actors during the timestamps when the queried event occurs.
    \item \textbf{HOTA-Track.} Computes HOTA over the full trajectories of the participating actors, including timestamps outside the queried event.
\end{itemize}

Argonaut uses Le3DE2E~\cite{wang2024le3de2e} for 3D detection and tracking, sharing the same perception outputs with both baselines. We use GPT-6-Sol~\cite{openai2026gpt6} for query planning and Gemini-3.8-Flash~\cite{gemini2026} for both BEV verification and visual reasoning.

\begin{table}[!t]
\centering
\caption{Symbolic plans generated by the query planner for eight queries.}
\label{tab:symbolic-examples}
\footnotesize
\setlength{\tabcolsep}{3pt}
\renewcommand{\arraystretch}{1.1}
\begin{tabular}{@{}L{112pt}L{62pt}C{15pt}L{66pt}L{48pt}C{15pt}L{40pt}L{68pt}@{}}
\toprule
 & \multicolumn{3}{c}{Referred actor} & \multicolumn{3}{c}{Related actor} & \\
\cmidrule(lr){2-4}\cmidrule(lr){5-7}
Query & Category & Min & Constraint & Category & Min & Constraint & Relation \\
\midrule
\multicolumn{8}{@{}l}{\textit{Without BEV verification}} \\
\addlinespace[2pt]
bicycle following closely behind a vehicle & bicycle, bicyclist & 1 & \textit{on road} & vehicle & 1 & \textit{on road} & \textit{behind}\newline (within 15\,m) \\
\addlinespace[2pt]
bus with multiple pedestrians waiting on the right side & bus, articulated bus, school bus & 1 &  & pedestrian & 2 &  & \textit{on right} \\
\addlinespace[2pt]
accelerating vehicle changing lanes to the right & vehicle & 1 & \textit{acceleration} $\wedge$ \textit{right lane change} &  &  &  &  \\
\addlinespace[2pt]
ego vehicle with vehicles on both sides & ego vehicle & 1 &  & vehicle\newline vehicle & \begin{tabular}[t]{@{}c@{}}1\\ 1\end{tabular} &  & \textit{on left}\newline \textit{on right} \\
\midrule
\multicolumn{8}{@{}l}{\textit{With BEV verification}} \\
\addlinespace[2pt]
two motorcycles at a stop sign & motorcycle, motorcyclist & 2 &  & stop sign & 1 &  & \textit{in range} \\
\addlinespace[2pt]
car turning right & vehicle & 1 & \textit{turning right} &  &  &  &  \\
\addlinespace[2pt]
passenger vehicle turning left at intersection & vehicle & 1 & \textit{turning left} $\wedge$\newline \textit{on intersection} &  &  &  &  \\
\addlinespace[2pt]
ego vehicle approaching crossing pedestrians & ego vehicle & 1 &  & pedestrian & 1 &  & \textit{in front of} $\wedge$ \textit{approaching} \\
\bottomrule
\end{tabular}
\end{table}

\begin{table}[!t]
\centering
\caption{Visual plans generated by the query planner for eight queries.}
\label{tab:visual-examples}
\footnotesize
\setlength{\tabcolsep}{3pt}
\renewcommand{\arraystretch}{1.1}
\begin{tabular}{@{}L{238pt}L{80pt}L{60pt}L{70pt}@{}}
\toprule
Query & Referred actor & Related actor & Camera scope \\
\midrule
ego vehicle traveling through a yellow light & ego vehicle &  & front camera \\
ego vehicle driving during rain & ego vehicle &  & front camera \\
construction workers walking across the road & pedestrian &  & front camera \\
vehicle ahead of ego vehicle has its reverse lights on & vehicle & ego vehicle & front camera \\
\midrule
construction cone indicating damage to road & construction cone &  & all cameras \\
pedestrian standing at crosswalk with back to road & pedestrian &  & all cameras \\
stop sign attached toward the back of a school bus & stop sign & school bus & all cameras \\
lens flare in camera of ego vehicle & ego vehicle &  & all cameras \\
\bottomrule
\end{tabular}
\end{table}

\subsection{Examples for Query Planning Results}
\label{sec:planning_examples}

We report the plans generated for representative queries from the benchmark. Table~\ref{tab:symbolic-examples} lists eight queries routed to symbolic matching, four without and four with BEV verification. For each of the referred and related actors, the planner first specifies the eligible categories and the minimum number of distinct actors. It then adds unary constraints on each actor and relational constraints between the two roles. When a query describes several actors that play different parts in the event, each of them carries its own constraints. For example, the plan for \emph{``ego vehicle with vehicles on both sides''} includes two related vehicles whose relations to the ego vehicle are \emph{on left} and \emph{on right}, respectively. The planner also adjusts function parameters when the query states specific values or uses qualitative terms, and otherwise keeps the defaults. For instance, given \emph{``bicycle following closely behind a vehicle,''} the planner considers 15\,m a reasonable center-to-center distance to reflect \emph{``closely,''} overriding the 30\,m default. If a query involves no condition on a role or relation, the plan places no restriction on it, which appears as an empty cell.

Table~\ref{tab:visual-examples} lists eight queries routed to visual reasoning, four assigned the front camera and four assigned all cameras. Each depends on visual evidence that symbolic matching cannot capture. In most cases, queries assigned the front camera focus on the ego vehicle and the road directly ahead, whereas queries assigned all cameras describe objects and people that may appear in any direction.

\begin{figure*}[!t]
\centering
\scalebox{0.94}{\begin{minipage}{\linewidth}
\scenarioheader\hfill\scenarioheader
\par\vspace{0.1em}
\scenarioexample{a}{%
  \scenarioframe{\includegraphics[width=\linewidth]{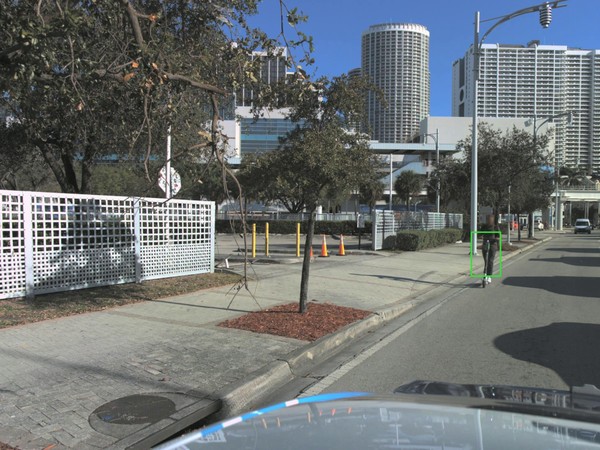}}\hfill
  \scenarioframe{\includegraphics[width=\linewidth]{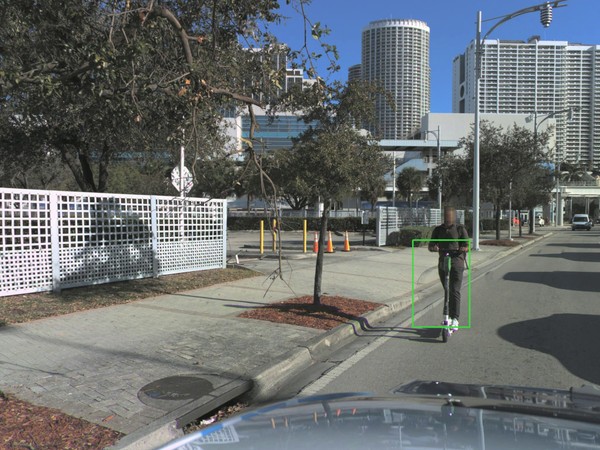}}\hfill
  \scenarioframe{\includegraphics[width=\linewidth]{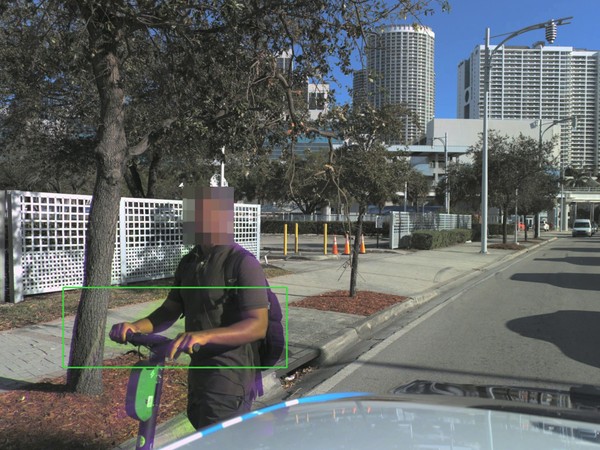}}%
}
  {scooter rider passing ego vehicle through a small gap next to the curb}
  {rear-right camera}{symbolic matching}
\hfill
\scenarioexample{b}{%
  \scenarioframe{\includegraphics[width=\linewidth]{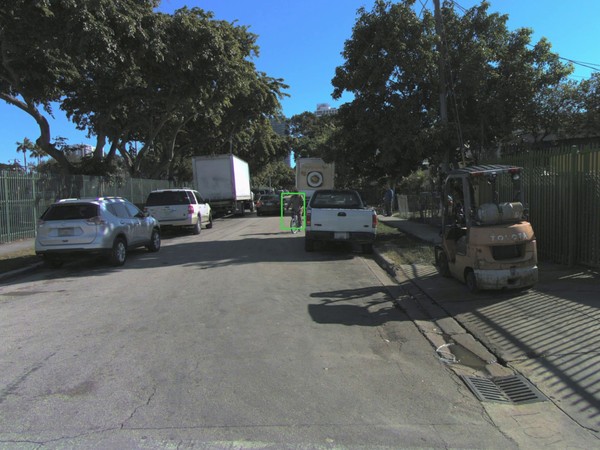}}\hfill
  \scenarioframe{\includegraphics[width=\linewidth]{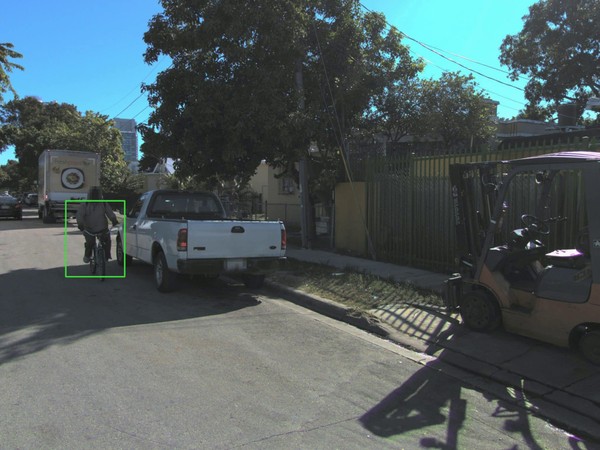}}\hfill
  \scenarioframe{\includegraphics[width=\linewidth]{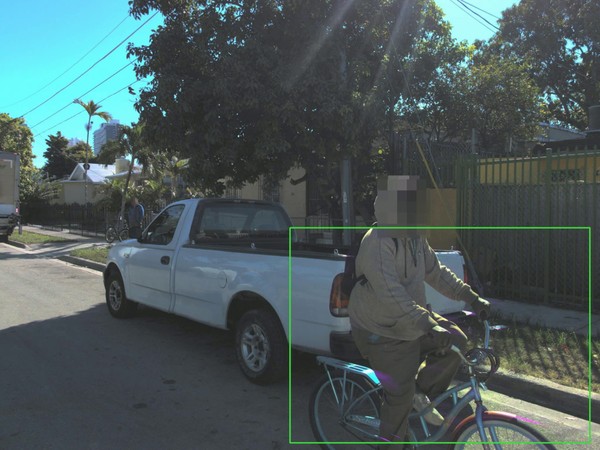}}%
}
  {bicyclist traveling wrong way down one-way road}
  {front-right camera}{symbolic matching}
\par\vspace{0.6em}
\scenarioexample{c}{%
  \scenarioframe{\includegraphics[width=\linewidth]{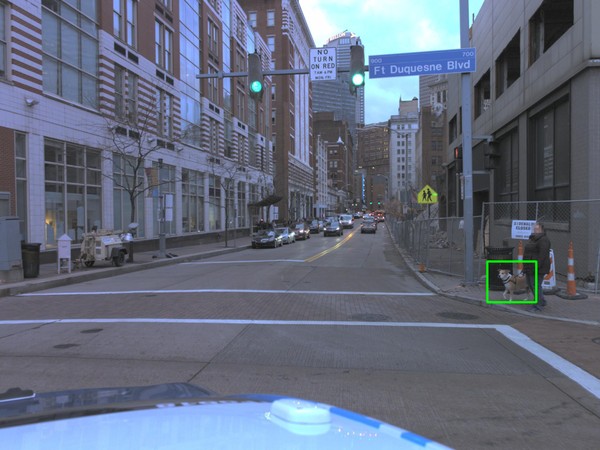}}\hfill
  \scenarioframe{\includegraphics[width=\linewidth]{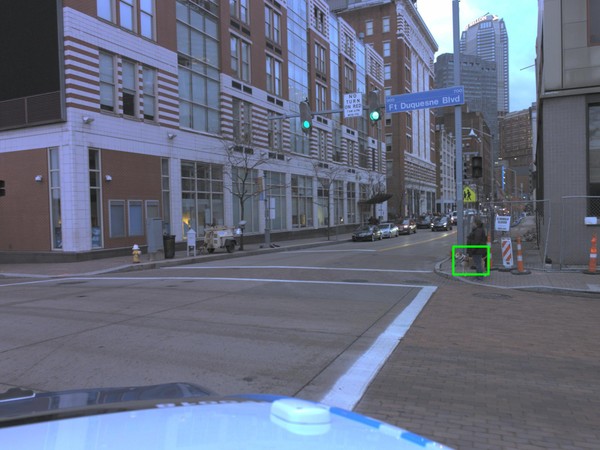}}\hfill
  \scenarioframe{\includegraphics[width=\linewidth]{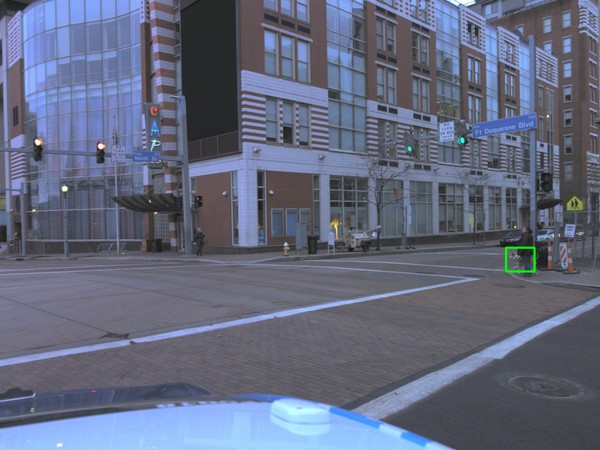}}%
}
  {dog near pedestrian}
  {rear-left camera}{symbolic matching}
\hfill
\scenarioexample{d}{%
  \scenarioframe{\includegraphics[width=\linewidth]{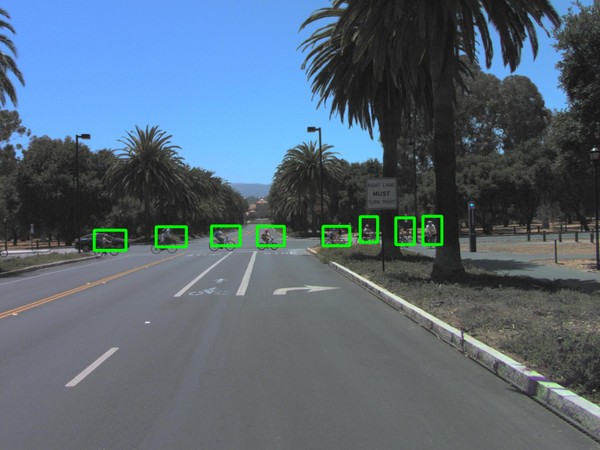}}\hfill
  \scenarioframe{\includegraphics[width=\linewidth]{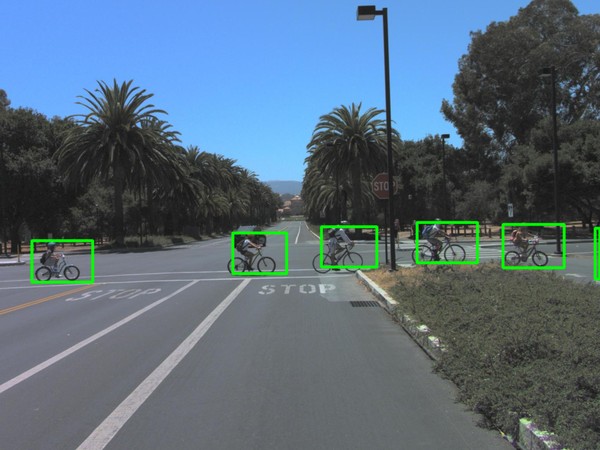}}\hfill
  \scenarioframe{\includegraphics[width=\linewidth]{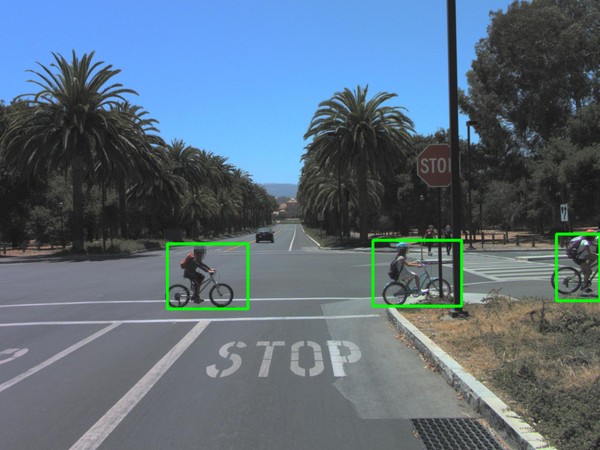}}%
}
  {a continuous stream of cyclists}
  {front camera}{symbolic matching}
\par\vspace{0.6em}
\scenarioexample{e}{%
  \scenarioframe{\includegraphics[width=\linewidth]{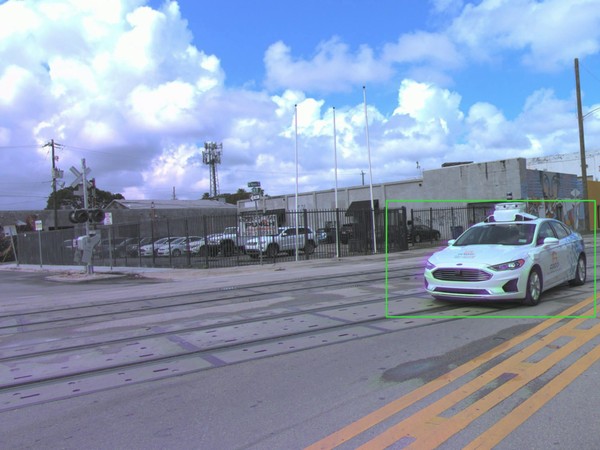}}\hfill
  \scenarioframe{\includegraphics[width=\linewidth]{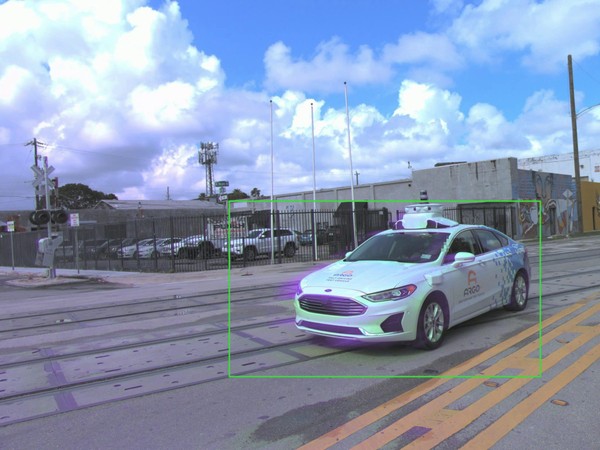}}\hfill
  \scenarioframe{\includegraphics[width=\linewidth]{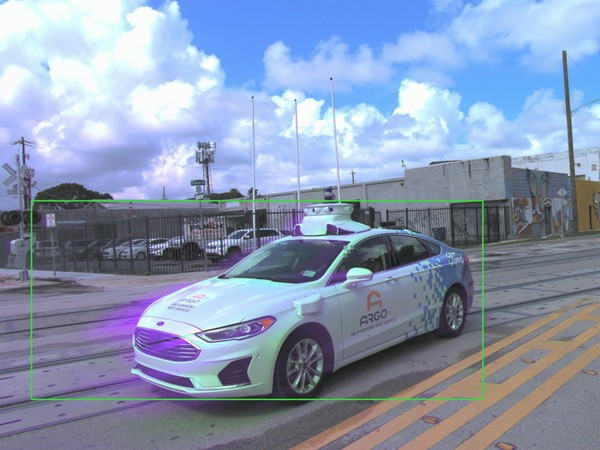}}%
}
  {another autonomous vehicle}
  {front-left camera}{visual reasoning}
\hfill
\scenarioexample{f}{%
  \scenarioframe{\includegraphics[width=\linewidth]{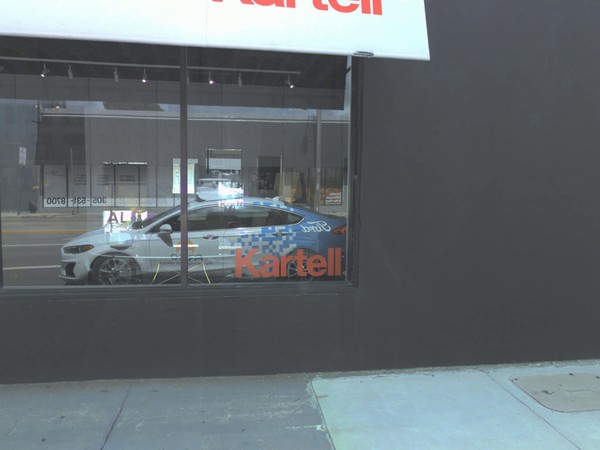}}\hfill
  \scenarioframe{\includegraphics[width=\linewidth]{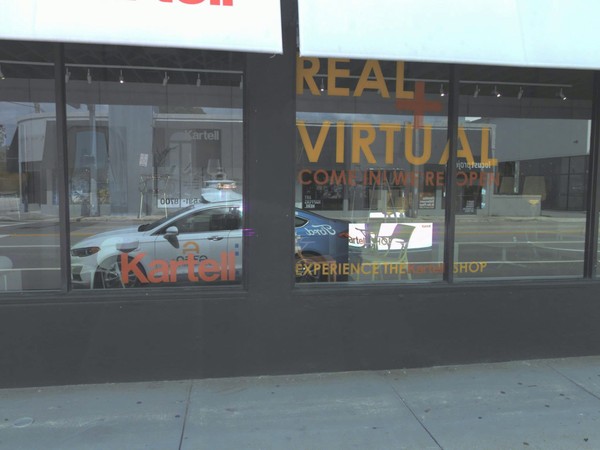}}\hfill
  \scenarioframe{\includegraphics[width=\linewidth]{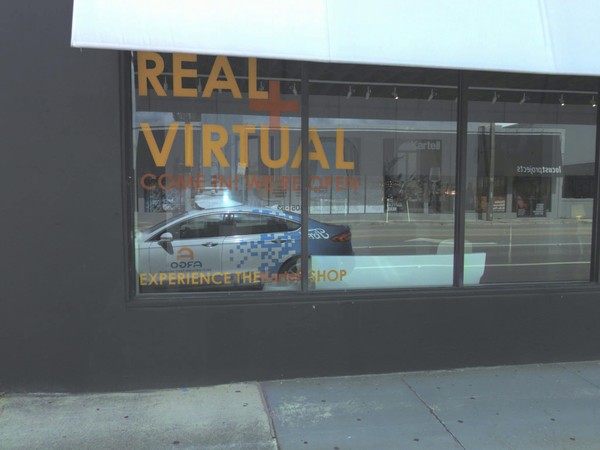}}%
}
  {ego vehicle reflected in the windows of a nearby building}
  {right-side camera}{visual reasoning}
\par\vspace{0.6em}
\scenarioexample{g}{%
  \scenarioframe{\includegraphics[width=\linewidth]{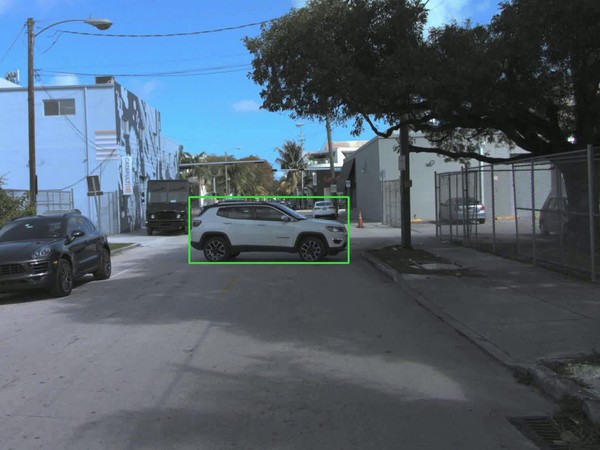}}\hfill
  \scenarioframe{\includegraphics[width=\linewidth]{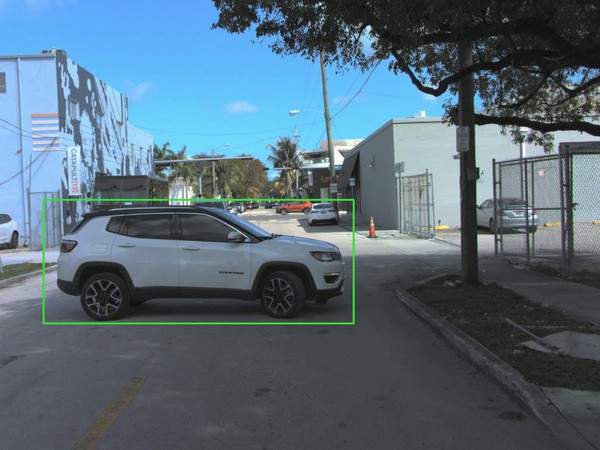}}\hfill
  \scenarioframe{\includegraphics[width=\linewidth]{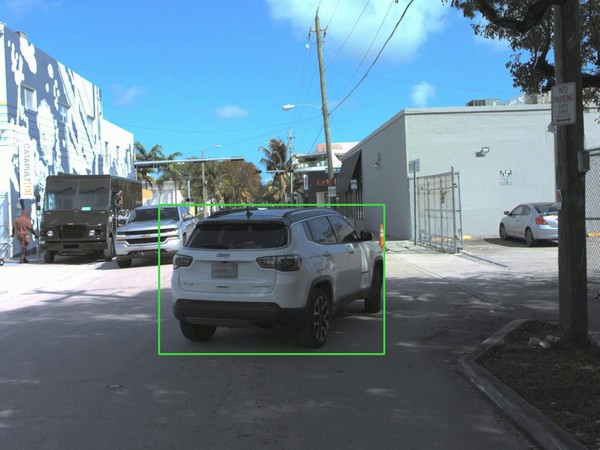}}%
}
  {vehicle making a three-point turn}
  {front camera}{visual reasoning}
\hfill
\scenarioexample{h}{%
  \scenarioframe{\includegraphics[width=\linewidth]{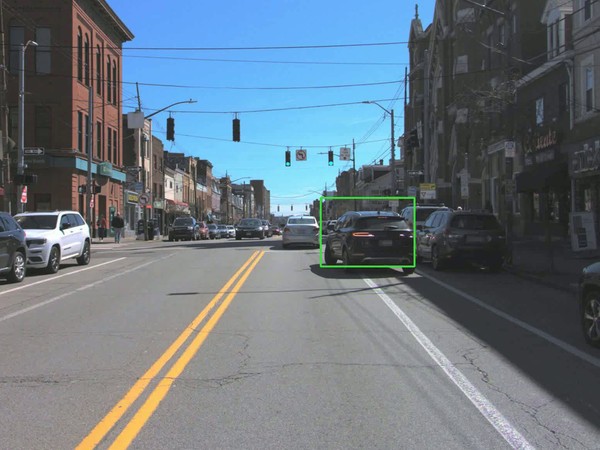}}\hfill
  \scenarioframe{\includegraphics[width=\linewidth]{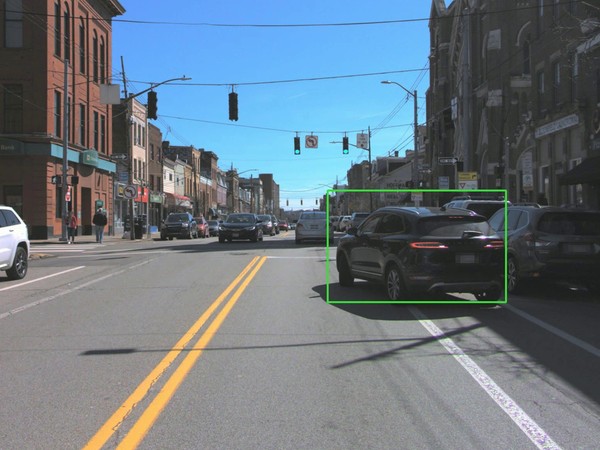}}\hfill
  \scenarioframe{\includegraphics[width=\linewidth]{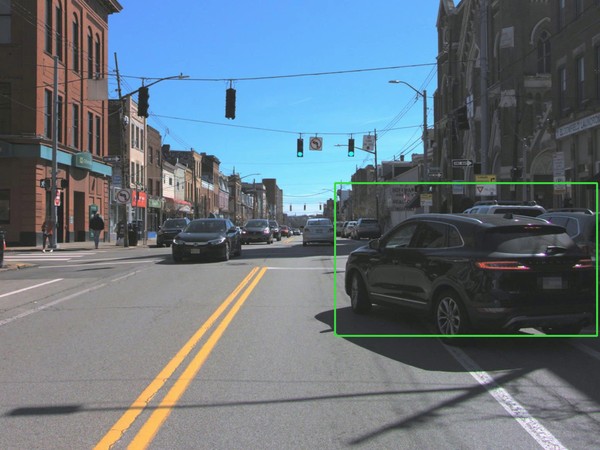}}%
}
  {vehicle reversing to parallel park}
  {front camera}{visual reasoning}
\par\vspace{0.6em}
\scenarioexample{i}{%
  \scenarioframe{\includegraphics[width=\linewidth]{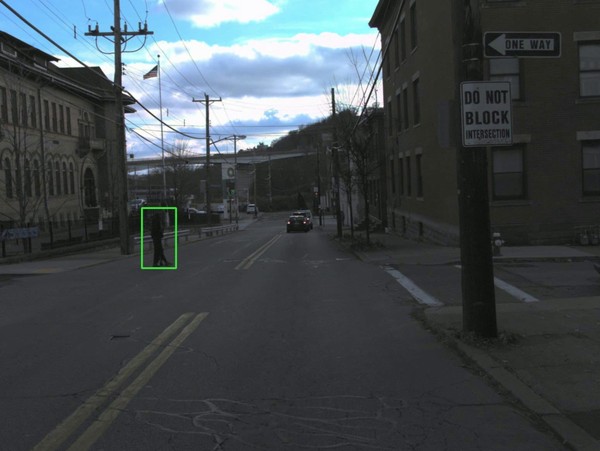}}\hfill
  \scenarioframe{\includegraphics[width=\linewidth]{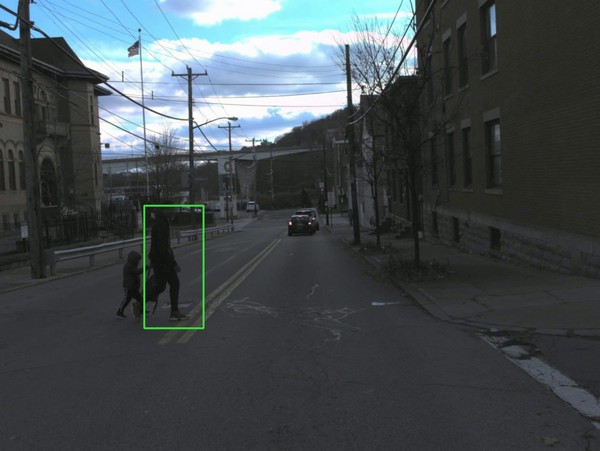}}\hfill
  \scenarioframe{\includegraphics[width=\linewidth]{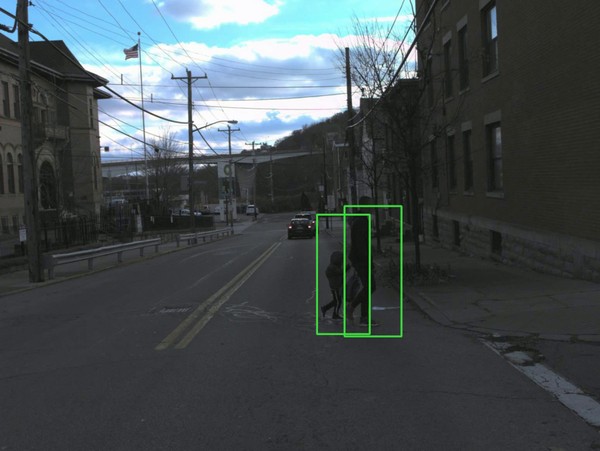}}%
}
  {child crossing street holding hands with their parent}
  {front camera}{visual reasoning}
\hfill
\scenarioexample{j}{%
  \scenarioframe{\includegraphics[width=\linewidth]{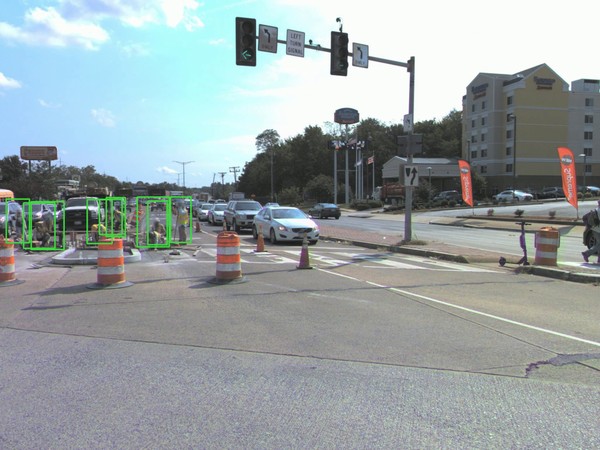}}\hfill
  \scenarioframe{\includegraphics[width=\linewidth]{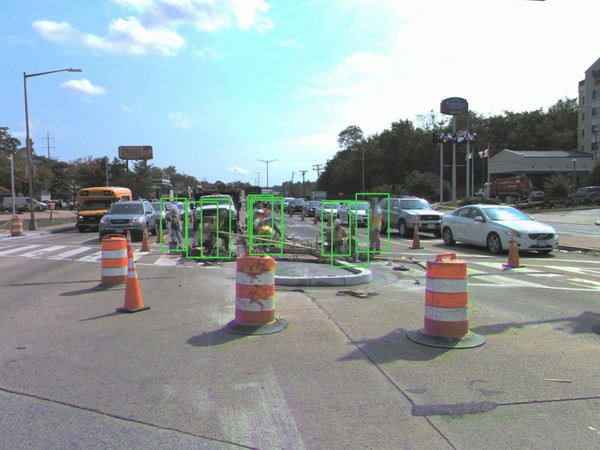}}\hfill
  \scenarioframe{\includegraphics[width=\linewidth]{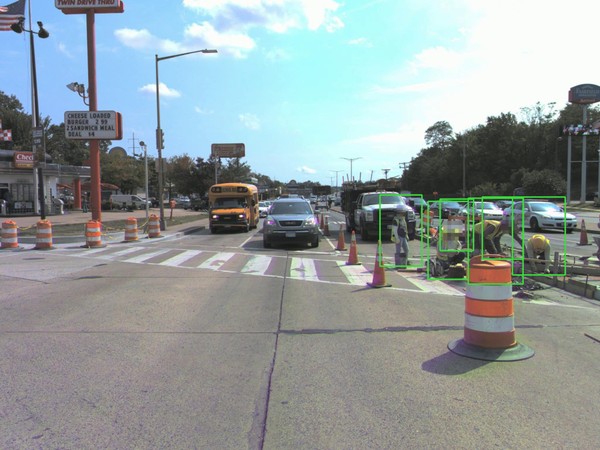}}%
}
  {road work crew at a busy intersection}
  {front-right camera}{visual reasoning}
\par\vspace{0.6em}
\scenarioexample{k}{%
  \scenarioframe{\includegraphics[width=\linewidth]{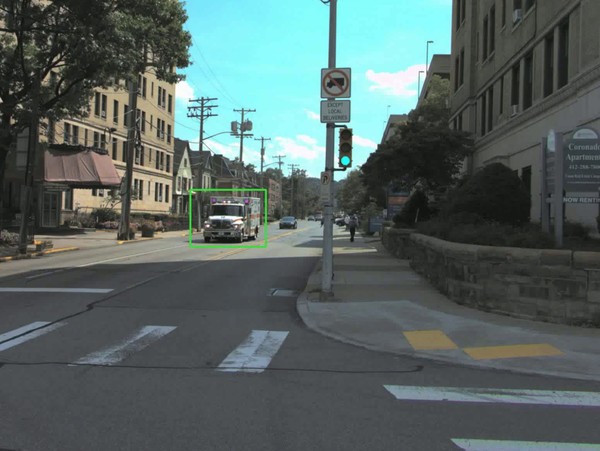}}\hfill
  \scenarioframe{\includegraphics[width=\linewidth]{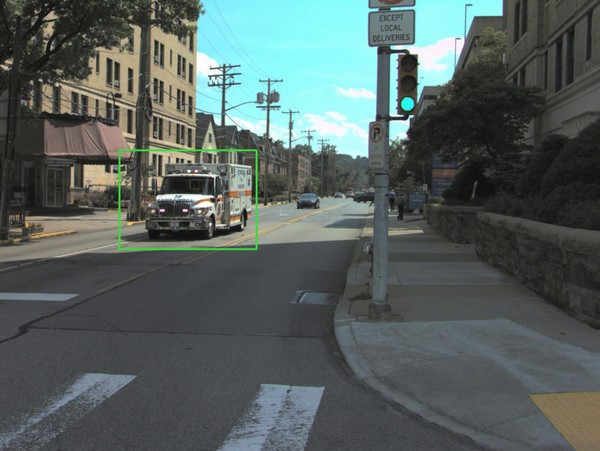}}\hfill
  \scenarioframe{\includegraphics[width=\linewidth]{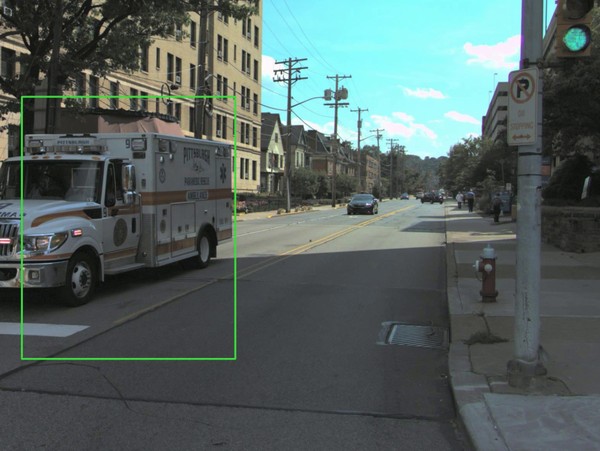}}%
}
  {ambulance with emergency lights}
  {front camera}{visual reasoning}
\hfill
\scenarioexample{l}{%
  \scenarioframe{\includegraphics[width=\linewidth]{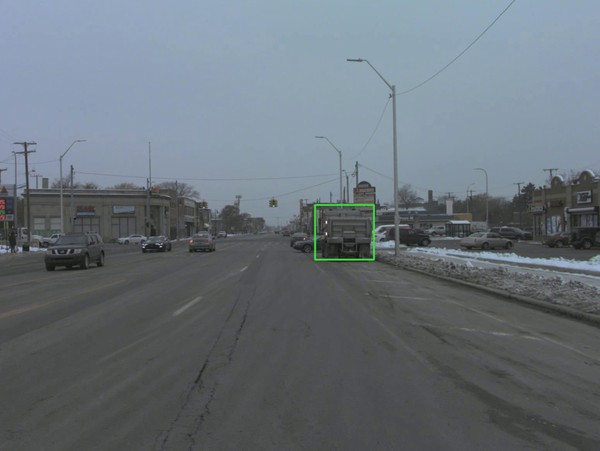}}\hfill
  \scenarioframe{\includegraphics[width=\linewidth]{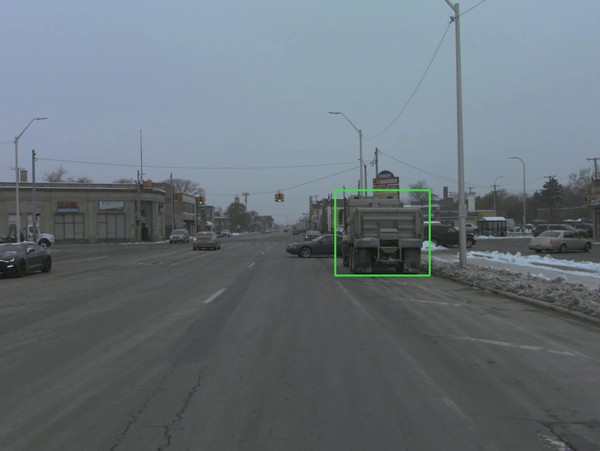}}\hfill
  \scenarioframe{\includegraphics[width=\linewidth]{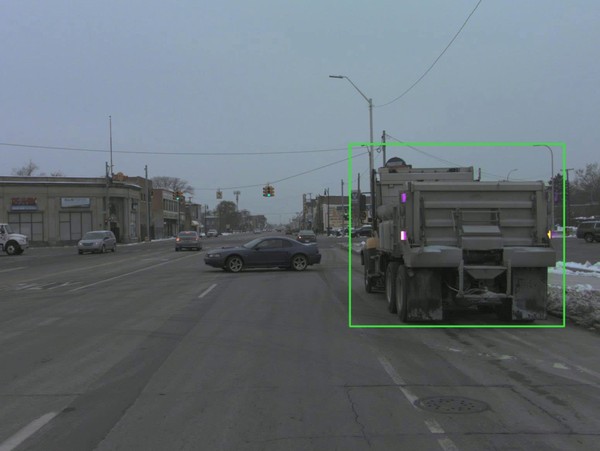}}%
}
  {large truck blocking view of vehicle that is about to turn left onto a main road}
  {front camera}{visual reasoning}
\end{minipage}}
\caption{Twelve scenarios mined by Argonaut, each shown at three timestamps in temporal order.}
\label{fig:qualitative}
\end{figure*}

\subsection{Examples for Scenario Mining Results}
\label{sec:mining_examples}

Figure~\ref{fig:qualitative} presents twelve scenarios mined by Argonaut. For the symbolic matching examples (a--d), Argonaut retrieves the participating actors by applying atomic functions to their tracks, which we visualize in the camera views where they appear. This pathway resolves precise spatial and kinematic conditions: in (a), a scooter rider passing the ego vehicle through a narrow gap satisfies spatial constraints relative to both the ego vehicle and the curb, while in (b), a wrong-way bicyclist is identified by comparing their motion with the road's travel direction. For the visual reasoning examples (e--l), Argonaut detects the queried event directly on camera frames and links the participating actors to their 3D tracks. It distinguishes actors of the same category by fine-grained appearance, such as roof-mounted sensors on another autonomous vehicle (e) or emergency lights on an ambulance (k), and captures visual interactions such as a child holding hands with their parent (i). Together, these examples illustrate how the two pathways complement each other, covering queries driven by structured trajectory and map constraints as well as those requiring fine-grained visual evidence.

\subsection{Quantitative Scenario Mining Results}
\label{sec:retrieval-results}
\begin{table*}[!t]
\centering
\caption{Evaluation results on the benchmark test split.}
\label{tab:results}
\footnotesize
\renewcommand{\arraystretch}{1.2}
\setlength{\tabcolsep}{2.5pt}
\begin{tabular}{L{92pt} C{83pt} C{66pt} C{76pt} C{43pt}}
\hline
Method & HOTA-Temporal~$\uparrow$ & HOTA-Track~$\uparrow$ & Timestamp BA~$\uparrow$ & Log BA~$\uparrow$ \\
\hline
SM-Agent (Baseline) & 23.25 & 31.15 & 66.95 & 67.66 \\
RefProg (Baseline) & 26.27 & 36.18 & 68.07 & 70.46 \\
MICTeam & 27.91 & 37.88 & 69.65 & 69.32 \\
badr & 30.62 & 41.17 & 70.88 & 71.93 \\
lazydogs & 30.79 & 42.12 & 71.44 & 	73.73 \\
blackTea & 30.87 & 41.98 & 72.39 & 75.23 \\
Predicate & 31.09 & 40.85 & 72.25 & 70.17 \\
DataClaw & 	31.40 & 44.40 & 74.05 & 79.10 \\
Lilly & 32.51 &	42.06 & 71.93 & 73.11 \\
Zelos-Agent-Driving & 33.45 & 45.23 & 72.45 & 73.66 \\
MISI & 36.38 & 49.32 & \textbf{77.21} & 76.26 \\
HYU-OASIS & \textbf{38.50} & 52.63 & 74.32 & 77.12 \\
\hline
\textbf{Argonaut (Ours)} & 37.04 & \textbf{55.11} & 75.50 & \textbf{80.75} \\
\hline
\end{tabular}
\vspace{1.5em}
\caption{Evaluation results on the validation split, with Argonaut further broken down by pathway.}
\label{tab:breakdown}
\footnotesize
\renewcommand{\arraystretch}{1.2}
\setlength{\tabcolsep}{2.5pt}
\begin{tabular}{L{85pt} C{60pt} C{71pt} C{57pt} C{65pt} C{42pt}}
\hline
Method & Query-log pairs & HOTA-Temporal~$\uparrow$ & HOTA-Track~$\uparrow$ & Timestamp BA~$\uparrow$ & Log BA~$\uparrow$ \\
\hline
RefProg (Baseline) & 1,500 & 21.73 & 30.54 & 66.04 & 67.50 \\
\hline
\textbf{Argonaut (Ours)} & 1,500 & 35.62 & 51.34 & 74.35 & 78.75 \\
\quad Symbolic matching & 1,262 & 35.84 & 53.02 & 74.00 & 79.56 \\
\quad Visual reasoning & 238 & 35.06 & 46.98 & 75.26 & 76.64 \\
\hline
\end{tabular}
\end{table*}

We evaluate Argonaut on both the test and validation splits of the benchmark. Table~\ref{tab:results} reports the official test results across competing approaches, while Table~\ref{tab:breakdown} reports the validation results with Argonaut further broken down by retrieval pathway.

On the test split, Argonaut ranks first on Log BA (80.75) and HOTA-Track (55.11), leading the next-best entries by 1.65 and 2.48, respectively.
It ranks second on Timestamp BA (75.50) and HOTA-Temporal (37.04), trailing the leading entries by 1.71 and 1.46.
Together, these results demonstrate the effectiveness of Argonaut's broad mining capabilities at the scenario, temporal, and actor levels.
Compared with the baselines, Argonaut achieves substantially higher scores across all metrics. Since all three methods operate on Le3DE2E tracks, we attribute these gains to our evidence-aware framework rather than to perception quality. Specifically, Argonaut uses an LLM to interpret open-ended queries flexibly and then resolves them through dedicated pathways, whereas the baselines rely on brittle LLM-synthesized programs. We further evaluate the contribution of each pathway in the ablation study.

On the validation split, Argonaut achieves 78.75 Log BA, 74.35 Timestamp BA, 51.34 HOTA-Track, and 35.62 HOTA-Temporal. These figures are close to the test scores, indicating that Argonaut generalizes consistently to unseen logs and queries. We also break down the validation results by pathway, with the query planner routing 1{,}262 query-log pairs to symbolic matching and 238 to visual reasoning. Overall, symbolic matching achieves stronger performance. Nevertheless, visual reasoning remains indispensable: resolving its queries through purely symbolic approximations leads to severe performance degradation (Section~\ref{sec:ablations}). As ground-truth annotations are not publicly available for the test set, we conduct all subsequent experiments on the validation split.

\subsection{Comparison of Visual Reasoning Backbones}
\label{sec:backbone}

\begin{table}[t]
\centering
\caption{Validation results with commercial VLMs on the 238 query-log pairs routed to visual reasoning.}
\label{tab:backbone}
\footnotesize
\renewcommand{\arraystretch}{1.2}
\setlength{\tabcolsep}{1.5pt}
\begin{tabular}{L{100pt} C{86pt} C{68pt} C{78pt} C{66pt} C{48pt}}
\hline
Visual model & HOTA-Temporal~$\uparrow$ & HOTA-Track~$\uparrow$ & Timestamp BA~$\uparrow$ & Log BA~$\uparrow$ & Cost (\$)~$\downarrow$ \\
\hline
Gemini-3.8-Flash & \textbf{35.06} (0.00) & \textbf{46.98} (0.00) & \textbf{75.26} (0.00) & 76.64 (0.00) & \textbf{27.56} \\
Claude-Sonnet-5.5 & 32.82 ($-$2.24) & 45.44 ($-$1.54) & 74.70 ($-$0.56) & \textbf{77.23} ($+$0.59) & 289.97 \\
GPT-6-Sol & 32.66 ($-$2.40) & 44.63 ($-$2.35) & 72.77 ($-$2.49) & 73.96 ($-$2.68) & 256.22 \\
\hline
\end{tabular}
\vspace{1.5em}
\caption{Validation results with Qwen models on the 238 query-log pairs routed to visual reasoning. Parentheses report changes relative to Gemini-3.8-Flash. Time is the average inference time per camera window.}
\label{tab:qwen-backbones}
\footnotesize
\renewcommand{\arraystretch}{1.2}
\setlength{\tabcolsep}{1.5pt}
\begin{tabular}{L{100pt} C{86pt} C{68pt} C{78pt} C{66pt} C{48pt}}
\hline
Visual model & HOTA-Temporal~$\uparrow$ & HOTA-Track~$\uparrow$ & Timestamp BA~$\uparrow$ & Log BA~$\uparrow$ & Time (s)~$\downarrow$ \\
\hline
Qwen3.5-2B & 24.98 ($-$10.08) & 33.83 ($-$13.15) & 64.15 ($-$11.11) & 64.29 ($-$12.35) & \textbf{1.89} \\
Qwen3.5-4B & \textbf{30.25} ($-$4.81) & \textbf{39.82} ($-$7.16) & 70.12 ($-$5.14) & 69.20 ($-$7.44) & 2.60 \\
Qwen3.5-9B & 23.22 ($-$11.84) & 29.77 ($-$17.21) & 67.24 ($-$8.02) & 69.79 ($-$6.85) & 5.63 \\
Qwen3.5-27B & 29.41 ($-$5.65) & 39.80 ($-$7.18) & \textbf{71.26} ($-$4.00) & \textbf{73.96} ($-$2.68) & 6.80 \\
Qwen3.6-27B & 26.18 ($-$8.88) & 35.08 ($-$11.90) & 69.37 ($-$5.89) & 70.39 ($-$6.25) & 6.69 \\
Qwen3.8-27B & 28.17 ($-$6.89) & 39.27 ($-$7.71) & 67.58 ($-$7.68) & 69.05 ($-$7.59) & 6.78 \\
\hline
\end{tabular}
\end{table}

Argonaut's visual reasoning pathway is model-agnostic, supporting diverse VLMs and input formats. Table~\ref{tab:backbone} evaluates three commercial models, Gemini-3.8-Flash, Claude-Sonnet-5.5, and GPT-6-Sol, on the 238 query-log pairs. For Gemini, which supports native video inputs, we feed each five-second camera window as a 5\,fps MP4 video. For Claude and GPT, we feed the corresponding temporal window as an ordered sequence of 25 timestamp-labeled frames. To reduce cost, all three models are queried through batch APIs at a 50\% discount relative to standard pricing. Under batch pricing, Gemini costs roughly one-tenth as much as Claude and GPT (\$27.56 vs.\ \$289.97 and \$256.22). It also achieves the highest overall scores, leading on HOTA-Temporal, HOTA-Track, and Timestamp BA. Claude closely follows, achieving a slightly higher Log BA. We therefore choose Gemini-3.8-Flash as the primary visual reasoning model for Argonaut.

As an alternative to commercial APIs, hosting models on-premises preserves data privacy for sensitive vehicle logs and eliminates ongoing query costs. To evaluate this setting, we benchmark open-source Qwen models across different sizes and generations on an RTX Pro 6000 GPU (Table~\ref{tab:qwen-backbones}). Here, we feed the five-second sliding windows to Qwen as native video. Among the evaluated variants, Qwen3.5-27B achieves the highest Timestamp BA and Log BA, while Qwen3.5-4B attains the best HOTA-Temporal and HOTA-Track. In general, there is a performance gap relative to the commercial models, yet the overall retrieval quality remains solid. Consequently, the Qwen family provides a viable alternative when privacy or cost constraints require local execution.

\subsection{Ablation Studies}
\label{sec:ablations}

Table~\ref{tab:ablation} compares Argonaut against five variants to evaluate the contribution of each design component and the effect of upstream perception.

\textbf{All-symbolic baseline.} This baseline processes every query through symbolic matching, omitting conditions that require visual evidence. For example, \emph{``construction cone indicating damage to road''} is relaxed to \emph{``construction cone on road.''} Dropping these conditions heavily degrades performance, lowering Log BA by 7.67 and Timestamp BA by 6.67. Without access to visual details, the relaxation produces widespread false positives across irrelevant logs and timestamps. Notably, even without the visual pathway, the all-symbolic baseline still outperforms RefProg by a large margin, improving HOTA-Temporal by 12.64 and HOTA-Track by 19.89. This confirms that prompting an LLM to decompose each query into atomic functions yields a more robust design than prompting it to synthesize bespoke programs.

\textbf{All-visual baseline.} This baseline processes every query through the visual pathway while retaining our camera selection mechanism. Here, 320 of the 1{,}500 validation query-log pairs evaluate only the front camera, while the remaining 1{,}180 pairs evaluate all cameras. The proportion of all-camera evaluations rises from 37.0\% in Argonaut to 78.7\% because queries routed to symbolic matching are more likely to describe interactions across the surrounding scene rather than the front view alone. Consequently, forcing all queries through visual reasoning incurs an eleven-fold surge in cost, rising from \$27.56 in Argonaut to \$308.81. It also lowers all four metrics, resulting in drops of 8.62 in HOTA-Temporal, 10.11 in HOTA-Track, 6.13 in Timestamp BA, and 6.32 in Log BA. Together with the all-symbolic baseline, these results show that combining the complementary pathways yields much higher retrieval quality than either pathway alone.

\textbf{Without BEV verification.} Removing BEV verification retains every positive symbolic match in the final output. Across the validation split, the query planner flags 129 query-log pairs for BEV verification, and the verifier rejects 11 of them as false positives. Omitting this stage lowers all four metrics, with the largest reductions in Log BA (0.77) and Timestamp BA (0.18).

\textbf{Without camera selection.} To examine the effect of camera selection, we evaluate all seven ring cameras regardless of spatial scope. With camera selection, 150 of the 238 query-log pairs use only the front camera and the other 88 use all cameras. Evaluating every camera for all 238 pairs raises the inference cost from \$27.56 to \$60.35 and yields modest gains, increasing HOTA-Temporal, HOTA-Track, Timestamp BA, and Log BA by 0.59, 0.97, 0.54, and 0.49, respectively. Targeted camera selection thus achieves an effective trade-off between coverage and efficiency, saving 54\% in inference cost. For users targeting maximum performance, evaluating all cameras remains an option.

\begin{table*}[t]
\centering
\caption{Ablation results on the validation split.}
\label{tab:ablation}
\footnotesize
\renewcommand{\arraystretch}{1.2}
\setlength{\tabcolsep}{3pt}
\begin{tabular}{L{103pt} C{71pt} C{56pt} C{65pt} C{37pt}}
\hline
Method & HOTA-Temporal~$\uparrow$ & HOTA-Track~$\uparrow$ & Timestamp BA~$\uparrow$ & Log BA~$\uparrow$ \\
\hline
Argonaut & 35.62 & 51.34 & 74.35 & 78.75 \\
All-symbolic & 34.37 & 50.43 & 67.68 & 71.08 \\
All-visual & 27.00 & 41.23 & 68.22 & 72.43 \\
w/o BEV verification & 35.55 & 51.30 & 74.17 & 77.98 \\
w/o camera selection & 36.21 & 52.31 & 74.89 & \textbf{79.24} \\
w/ GT perception & \textbf{41.98} & \textbf{61.71} & \textbf{75.20} & 78.69 \\
\hline
\end{tabular}
\end{table*}

\textbf{Ground-truth perception.} To evaluate the impact of perception errors, we replace the Le3DE2E tracks with ground-truth annotations. The substitution yields substantial gains in actor grounding, increasing HOTA-Temporal by 6.36 and HOTA-Track by 10.37. In contrast, Log BA remains nearly unchanged ($-$0.06) and Timestamp BA improves only marginally ($+$0.85). Scenario retrieval and temporal localization are therefore robust against tracking errors, whereas actor grounding is constrained by upstream perception quality.

\section{Conclusions}
\label{sec:conclusions}

We presented Argonaut, an evidence-aware framework for natural-language scenario mining in autonomous driving logs. Argonaut aligns each query with the retrieval pathway suited to its required evidence, pairing deterministic symbolic evaluation over structured driving data with VLM-based visual reasoning over camera footage. This design applies composable atomic functions to structured queries and VLM inference to visually defined events, which ensures reliable execution and low computational cost. Evaluations on the CVPR 2026 Argoverse 2 Scenario Mining Challenge confirm that evidence-aware routing outperforms program-synthesis baselines and single-pathway variants. In practice, this capability links natural-language descriptions to recorded events and their participating actors, supporting the construction of targeted scenario collections for AV testing and development. This approach also provides a basis for extending scenario mining to broader physical AI applications as multimodal foundation models advance.

Currently, the framework routes each query as a whole to a single pathway. Queries that combine structured spatiotemporal conditions with visual cues are routed entirely to visual reasoning, so the VLM must evaluate spatial and kinematic constraints that it resolves less accurately. Future work can address these mixed queries through finer-grained integration of the two pathways. One direction is to cascade symbolic matching and visual reasoning in sequence, and another is to add VLM-based visual atomic functions to the library for joint composition with structured primitives.


\section*{CRediT authorship contribution statement}

\textbf{Zhijie Qiao:} Conceptualization, Investigation, Methodology, Software, Validation, Writing -- original draft, Writing -- review \& editing.
\textbf{Xiangzhong Ye, Kunda Yang:} Investigation, Methodology, Software, Validation, Data curation.
\textbf{Jiawei Wang:} Supervision, Project administration, Conceptualization, Methodology, Writing -- original draft, Writing -- review \& editing.
\textbf{Henry X. Liu:} Supervision, Project administration, Funding acquisition, Resources, Writing -- review \& editing.

\section*{Declaration of competing interest}

The authors declare that they have no known competing financial interests or personal relationships that could have appeared to influence the work reported in this paper.

\section*{Declaration of generative AI and AI-assisted technologies in the manuscript preparation process}

During the preparation of this work the authors used Claude (Anthropic) in order to improve the readability and language of the manuscript. After using this tool, the authors reviewed and edited the content as needed and take full responsibility for the content of the published article.

\section*{Acknowledgements}

Funding: This work was partially supported by the National Science Foundation (NSF) under project ``Mcity 2.0: An Integrated Automated Testbed for Autonomous Transportation Research'' [grant number CMMI-2223517]. This work was also supported by the NVIDIA Academic Grant Program.

\section*{Data availability}

The Argoverse 2 Sensor Dataset and the Argoverse 2 Scenario Mining benchmark used in this study are publicly available from the Argoverse project. Ground-truth labels are not released for the test split; test-split results are obtained from the official challenge evaluation server. The Argonaut source code will be made available upon publication.

\bibliographystyle{elsarticle-harv}
\bibliography{main}

@inproceedings{davidson2026refav,
  title = {{RefAV}: Towards Planning-Centric Scenario Mining},
  author = {Davidson, Cainan and Ramanan, Deva and Peri, Neehar},
  booktitle = {Proceedings of the IEEE/CVF Conference on Computer Vision and Pattern Recognition (CVPR)},
  year = {2026},
  pages = {21537--21548}
}

@inproceedings{wilson2021argoverse2,
  title = {Argoverse 2: Next Generation Datasets for Self-Driving Perception and Forecasting},
  author = {Wilson, Benjamin and Qi, William and Agarwal, Tanmay and Lambert, John and Singh, Jagjeet and Khandelwal, Siddhesh and Pan, Bowen and Kumar, Ratnesh and Hartnett, Andrew and Kaesemodel Pontes, Jhony and Ramanan, Deva and Carr, Peter and Hays, James},
  booktitle = {Proceedings of the Neural Information Processing Systems Track on Datasets and Benchmarks},
  year = {2021}
}

@inproceedings{caesar2020nuscenes,
  title = {{nuScenes}: A Multimodal Dataset for Autonomous Driving},
  author = {Caesar, Holger and Bankiti, Varun and Lang, Alex H. and Vora, Sourabh and Liong, Venice Erin and Xu, Qiang and Krishnan, Anush and Pan, Yu and Baldan, Giancarlo and Beijbom, Oscar},
  booktitle = {Proceedings of the IEEE/CVF Conference on Computer Vision and Pattern Recognition (CVPR)},
  pages = {11621--11631},
  year = {2020}
}

@inproceedings{yu2020bdd100k,
  title = {{BDD100K}: A Diverse Driving Dataset for Heterogeneous Multitask Learning},
  author = {Yu, Fisher and Chen, Haofeng and Wang, Xin and Xian, Wenqi and Chen, Yingying and Liu, Fangchen and Madhavan, Vashisht and Darrell, Trevor},
  booktitle = {Proceedings of the IEEE/CVF Conference on Computer Vision and Pattern Recognition (CVPR)},
  pages = {2636--2645},
  year = {2020}
}

@inproceedings{hu2023uniad,
  title = {Planning-Oriented Autonomous Driving},
  author = {Hu, Yihan and Yang, Jiazhi and Chen, Li and Li, Keyu and Sima, Chonghao and Zhu, Xizhou and Chai, Siqi and Du, Senyao and Lin, Tianwei and Wang, Licheng and Lu, Lewei and Jia, Xiaosong and Liu, Qiang and Dai, Jifeng and Qiao, Yu and Li, Hongsheng},
  booktitle = {Proceedings of the IEEE/CVF Conference on Computer Vision and Pattern Recognition (CVPR)},
  pages = {17853--17862},
  year = {2023}
}

@inproceedings{jiang2023vad,
  title = {{VAD}: Vectorized Scene Representation for Efficient Autonomous Driving},
  author = {Jiang, Bo and Chen, Shaoyu and Wang, Qing and Liao, Bowen and Jia, Xiaosong and Sun, Wei and Li, Bo and Qiao, Yu and Liu, Qiang},
  booktitle = {Proceedings of the IEEE/CVF International Conference on Computer Vision (ICCV)},
  pages = {8340--8350},
  year = {2023}
}

@article{riedmaier2020survey,
  title = {Survey on Scenario-Based Safety Evaluation of Automated Driving Systems},
  author = {Riedmaier, Stefan and Ponn, Thomas and Ludwig, Dieter and Schick, Bernhard and Diermeyer, Frank},
  journal = {IEEE Access},
  volume = {8},
  pages = {87456--87477},
  year = {2020},
  doi = {10.1109/ACCESS.2020.2993730}
}

@article{kusano2025comparison,
  title = {Comparison of {Waymo} Rider-Only Crash Rates by Crash Type to Human Benchmarks at 56.7 Million Miles},
  author = {Kusano, Kristofer D. and Scanlon, John M. and Chen, Yin-Hsiu and McMurry, Timothy L. and Gode, Tilia and Victor, Trent},
  journal = {Traffic Injury Prevention},
  volume = {26},
  number = {sup1},
  pages = {S8--S20},
  year = {2025},
  publisher = {Taylor \& Francis},
  doi = {10.1080/15389588.2025.2499887}
}

@article{feng2026dense,
  title = {Breaking through Safety Performance Stagnation in Autonomous Vehicles with Dense Learning},
  author = {Feng, Shuo and Zhu, Haojie and Sun, Haowei and Yan, Xintao and He, Linxuan and Yang, Jingxuan and Su, Guangzhen and Li, Boqi and Li, Shu and Wang, Ling and Shen, Shengyin and Liu, Henry X.},
  journal = {Nature Communications},
  volume = {17},
  number = {1},
  pages = {3163},
  year = {2026},
  doi = {10.1038/s41467-026-69761-x}
}

@misc{gemini2026,
  title = {Gemini 3.8 Flash Model Card},
  author = {{Google DeepMind}},
  year = {2026},
  howpublished = {\url{https://deepmind.google/models/model-cards/gemini-3-8-flash/}},
  note = {Accessed: 2026-05-29}
}

@techreport{wang2024le3de2e,
  title = {Le3DE2E Solution for AV2 2024 Unified Detection, Tracking, and Forecasting Challenge},
  author = {Chen, Feng and Lertniphonphan, Kanokphan and Meng, Yaqing and Ding, Ling and Xie, Jun and Huang, Kaer and Wang, Zhepeng},
  institution = {CVPR Workshop on Autonomous Driving},
  year = {2024}
}

@misc{openai2026gpt6,
  title = {{GPT-6} System Card},
  author = {{OpenAI}},
  year = {2026},
  howpublished = {\url{https://openai.com/index/gpt-6-system-card/}},
  note = {Accessed: 2026-05-29}
}

@techreport{nhtsa2025schoolbus,
  title = {Part 573 Safety Recall Report 25E084: {Waymo} 5th Generation Automated Driving System},
  author = {{NHTSA}},
  institution = {U.S. Department of Transportation, National Highway Traffic Safety Administration},
  year = {2025},
  note = {Filed 24 October 2025}
}

@techreport{nhtsa2026waymo,
  title = {Part 573 Safety Recall Report 26E035: {Waymo} 5th Generation Automated Driving System},
  author = {{NHTSA}},
  institution = {U.S. Department of Transportation, National Highway Traffic Safety Administration},
  year = {2026},
  note = {Filed 17 June 2026}
}

@article{luiten2021hota,
  title = {{HOTA}: A Higher Order Metric for Evaluating Multi-Object Tracking},
  author = {Luiten, Jonathon and O{\v{s}}ep, Aljo{\v{s}}a and Dendorfer, Patrick and Torr, Philip and Geiger, Andreas and Leal-Taix{\'e}, Laura and Leibe, Bastian},
  journal = {International Journal of Computer Vision},
  volume = {129},
  pages = {548--578},
  year = {2021}
}

@inproceedings{drivelm2024,
  title = {{DriveLM}: Driving with Graph Visual Question Answering},
  author = {Sima, Chonghao and Renz, Katrin and Chitta, Kashyap and Chen, Li and Zhang, Hanxue and Xie, Chengen and Bei{\ss}wenger, Jens and Luo, Ping and Geiger, Andreas and Li, Hongyang},
  booktitle = {European Conference on Computer Vision (ECCV)},
  year = {2024}
}

@inproceedings{lingoqa2024,
  title = {{LingoQA}: Visual Question Answering for Autonomous Driving},
  author = {Marcu, Ana-Maria and Chen, Long and H{\"u}nermann, Jan and Karnsund, Alice and Hanotte, Benoit and Chidananda, Prajwal and Nair, Saurabh and Badrinarayanan, Vijay and Kendall, Alex and Shotton, Jamie and Arani, Elahe and Sinavski, Oleg},
  booktitle = {European Conference on Computer Vision (ECCV)},
  year = {2024}
}

@inproceedings{clip2021,
  title = {Learning Transferable Visual Models From Natural Language Supervision},
  author = {Radford, Alec and Kim, Jong Wook and Hallacy, Chris and Ramesh, Aditya and Goh, Gabriel and Agarwal, Sandhini and Sastry, Girish and Askell, Amanda and Mishkin, Pamela and Clark, Jack and Krueger, Gretchen and Sutskever, Ilya},
  booktitle = {International Conference on Machine Learning (ICML)},
  year = {2021}
}

@inproceedings{sohn2024retrieval,
  title = {Towards Scenario Retrieval of Real Driving Data with Large Vision-Language Models},
  author = {Sohn, Tin Stribor and Dillitzer, Maximilian and Ewecker, Lukas and Br{\"u}hl, Tim and Schwager, Robin and Dalke, Lena and Elspas, Philip and Oechsle, Frank and Sax, Eric},
  booktitle = {Proceedings of the 10th International Conference on Vehicle Technology and Intelligent Transport Systems (VEHITS)},
  year = {2024}
}

@article{luo2022clip4clip,
  title = {{CLIP4Clip}: An Empirical Study of {CLIP} for End to End Video Clip Retrieval},
  author = {Luo, Huaishao and Ji, Lei and Zhong, Ming and Yang, Yang and Peng, Wenchao and Yao, Ting and Jiang, Daxin},
  journal = {Neurocomputing},
  volume = {508},
  pages = {293--304},
  year = {2022}
}

@inproceedings{Ki_2025_ICCV,
  author    = {Ki, Minjoo and Kim, Daejung and Kim, Kisung and Kim, Seon Joo and Lee, Jinhan},
  title     = {{CARIM}: Caption-Based Autonomous Driving Scene Retrieval via Inclusive Text Matching},
  booktitle = {Proceedings of the IEEE/CVF International Conference on Computer Vision (ICCV)},
  pages     = {22036--22045},
  year      = {2025}
}

@inproceedings{wu2023rmot,
  title = {Referring Multi-Object Tracking},
  author = {Wu, Dongming and Han, Wencheng and Wang, Tiancai and Dong, Xingping and Zhang, Xiangyu and Shen, Jianbing},
  booktitle = {Proceedings of the IEEE/CVF Conference on Computer Vision and Pattern Recognition (CVPR)},
  year = {2023},
  pages = {14633--14642}
}

@inproceedings{wu2025nuprompt,
  title = {Language Prompt for Autonomous Driving},
  author = {Wu, Dongming and Han, Wencheng and Liu, Yingfei and Wang, Tiancai and Xu, Cheng-zhong and Zhang, Xiangyu and Shen, Jianbing},
  booktitle = {Proceedings of the AAAI Conference on Artificial Intelligence},
  year = {2025}
}

@misc{smagent2025,
  title = {{SM-Agent} Solution for {AV2} 2025 Scenario Mining Challenge},
  author = {Chen, Dubing and Zheng, Huan and Han, Wencheng and Tao, Runzhou and Qiu, Zhongying and Yang, Jianfei and Shen, Jianbing},
  year = {2025},
  howpublished = {Technical report, CVPR Workshop on Autonomous Driving, Argoverse 2 Scenario Mining Challenge}
}

@inproceedings{degelder2020scenariomining,
  title = {Real-World Scenario Mining for the Assessment of Automated Vehicles},
  author = {de Gelder, Erwin and Manders, Jeroen and Grappiolo, Corrado and Paardekooper, Jan-Pieter and Op den Camp, Olaf and De Schutter, Bart},
  booktitle = {2020 IEEE 23rd International Conference on Intelligent Transportation Systems (ITSC)},
  year = {2020},
  pages = {1--8}
}

@inproceedings{guo2023scenarioextraction,
  title = {Scenario Extraction from a Large Real-World Dataset for the Assessment of Automated Vehicles},
  author = {Guo, Detian and Mu{\~n}oz S{\'a}nchez, Manuel and de Gelder, Erwin and van der Sande, T. P. J.},
  booktitle = {2023 IEEE 26th International Conference on Intelligent Transportation Systems (ITSC)},
  year = {2023},
  pages = {1570--1575}
}

@article{weber2023,
  title = {Toward Unsupervised Test Scenario Extraction for Automated Driving Systems from Urban Naturalistic Road Traffic Data},
  author = {Weber, Nico and Thiem, Christoph and Konigorski, Ulrich},
  journal = {SAE International Journal of Connected and Automated Vehicles},
  volume = {6},
  number = {3},
  year = {2023},
  doi = {10.4271/12-06-03-0017}
}

@article{li2024datacentric,
  title = {Data-Centric Evolution in Autonomous Driving: A Comprehensive Survey of Big Data System, Data Mining, and Closed-Loop Technologies},
  author = {Li, Lincan and Shao, Wei and Dong, Wei and Tian, Yijun and Zhang, Qiming and Yang, Kaixiang and Zhang, Wenjie},
  journal = {arXiv preprint arXiv:2401.12888},
  year = {2024}
}

@article{liu2024rarity,
  title = {Curse of Rarity for Autonomous Vehicles},
  author = {Liu, Henry X. and Feng, Shuo},
  journal = {Nature Communications},
  volume = {15},
  number = {1},
  pages = {4808},
  year = {2024},
  doi = {10.1038/s41467-024-49194-0}
}

@article{wang2020encounter,
  title = {Clustering of Driving Encounter Scenarios Using Connected Vehicle Trajectories},
  author = {Wang, Wenshuo and Ramesh, Aditya and Zhu, Jiacheng and Li, Jie and Zhao, Ding},
  journal = {IEEE Transactions on Intelligent Vehicles},
  year = {2020},
  volume = {5},
  number = {3},
  pages = {485--496},
  doi = {10.1109/TIV.2020.2973550}
}

@inproceedings{expertlasts2022,
  title = {{Expert-LaSTS}: Expert-Knowledge Guided Latent Space for Traffic Scenarios},
  author = {Wurst, Jonas and Balasubramanian, Lakshman and Botsch, Michael and Utschick, Wolfgang},
  booktitle = {2022 IEEE Intelligent Vehicles Symposium (IV)},
  year = {2022},
  pages = {484--491},
  doi = {10.1109/IV51971.2022.9827187}
}

@article{sun2025terasim,
  title = {{TeraSim}: Uncovering Unknown Unsafe Events for Autonomous Vehicles through Generative Simulation},
  author = {Sun, Haowei and Yan, Xintao and Qiao, Zhijie and Zhu, Haojie and Sun, Yihao and Wang, Jiawei and Shen, Shengyin and Hogue, Darian and Ananta, Rajanikant and Johnson, Derek and Stevens, Greg and McGuire, Greg and Wei, Yifan and Zheng, Wei and Sun, Yong and Fukai, Yasuo and Liu, Henry X.},
  journal = {arXiv preprint arXiv:2503.03629},
  year = {2025}
}

@inproceedings{ettinger2021large,
  title = {Large Scale Interactive Motion Forecasting for Autonomous Driving: The {Waymo} Open Motion Dataset},
  author = {Ettinger, Scott and Cheng, Shuyang and Caine, Benjamin and Liu, Chenxi and Zhao, Hang and Pradhan, Sabeek and Chai, Yuning and Sapp, Ben and Qi, Charles R. and Zhou, Yin and Yang, Zoey and Chouard, Aurelien and Sun, Pei and Ngiam, Jiquan and Vasudevan, Vijay and McCauley, Alexander and Shlens, Jonathon and Anguelov, Dragomir},
  booktitle = {Proceedings of the IEEE/CVF International Conference on Computer Vision (ICCV)},
  pages = {9710--9719},
  year = {2021}
}

@inproceedings{elspas2021segmentation,
  title = {Time Series Segmentation for Driving Scenario Detection with Fully Convolutional Networks},
  author = {Elspas, Philip and Klose, Yannick and Isele, Simon and Bach, Johannes and Sax, Eric},
  booktitle = {Proceedings of the 7th International Conference on Vehicle Technology and Intelligent Transport Systems (VEHITS)},
  pages = {56--64},
  year = {2021},
  doi = {10.5220/0010404700560064}
}

@article{caesar2021nuplan,
  title = {{nuPlan}: A Closed-Loop ML-based Planning Benchmark for Autonomous Vehicles},
  author = {Caesar, Holger and Kabzan, Juraj and Tan, Kok Seang and Fong, Whye Kit and Wolff, Eric and Lang, Alex and Fletcher, Luke and Beijbom, Oscar and Omari, Sammy},
  journal = {arXiv preprint arXiv:2106.11810},
  year = {2021}
}

@inproceedings{karnchanachari2024nuplan,
  title = {Towards Learning-Based Planning: The {nuPlan} Benchmark for Real-World Autonomous Driving},
  author = {Karnchanachari, Napat and Geromichalos, Dimitris and Tan, Kok Seang and Li, Nanxiang and Eriksen, Christopher and Yaghoubi, Shakiba and Mehdipour, Noushin and Bernasconi, Gianmarco and Fong, Whye Kit and Guo, Yiluan and Caesar, Holger},
  booktitle = {IEEE International Conference on Robotics and Automation (ICRA)},
  year = {2024}
}

@inproceedings{krajewski2018highd,
  title = {The {highD} Dataset: A Drone Dataset of Naturalistic Vehicle Trajectories on German Highways for Validation of Highly Automated Driving Systems},
  author = {Krajewski, Robert and Bock, Julian and Kloeker, Laurent and Eckstein, Lutz},
  booktitle = {IEEE 21st International Conference on Intelligent Transportation Systems (ITSC)},
  pages = {2118--2125},
  year = {2018}
}

@misc{tenbrock2021conscend,
  title = {The {ConScenD} Dataset: Concrete Scenarios from the {highD} Dataset According to {ALKS} Regulation {UNECE} {R157} in {OpenX}},
  author = {Tenbrock, Alexander and K{\"o}nig, Alexander and Keutgens, Thomas and Bock, Julian and Weber, Hendrik and Krajewski, Robert and Zlocki, Adrian},
  howpublished = {arXiv preprint arXiv:2103.09772},
  year = {2021}
}

@inproceedings{schuldes2024scenariocenter,
  title = {scenario.center: Methods from Real-world Data to a Scenario Database},
  author = {Schuldes, Michael and Glasmacher, Christoph and Eckstein, Lutz},
  booktitle = {IEEE Intelligent Vehicles Symposium (IV)},
  year = {2024}
}

@misc{zhang2021critical,
  title = {Finding Critical Scenarios for Automated Driving Systems: A Systematic Literature Review},
  author = {Zhang, Xinhai and Tao, Jianbo and Tan, Kaige and T{\"o}rngren, Martin and S{\'a}nchez, Jos{\'e} Manuel Gaspar and Ramli, Muhammad Rusyadi and Tao, Xin and Gyllenhammar, Magnus and Wotawa, Franz and Mohan, Naveen and Nica, Mihai and Felbinger, Hermann},
  howpublished = {arXiv preprint arXiv:2110.08664},
  year = {2021}
}

@inproceedings{zimmer2024tumtraf,
  title = {{TUMTraf V2X} Cooperative Perception Dataset},
  author = {Zimmer, Walter and Wardana, Gerhard Arya and Sritharan, Suren and Zhou, Xingcheng and Song, Rui and Knoll, Alois C.},
  booktitle = {Proceedings of the IEEE/CVF Conference on Computer Vision and Pattern Recognition},
  pages = {22668--22677},
  year = {2024}
}

@article{wang2019cutin,
  title = {Analysis of Cut-in Behavior Based on Naturalistic Driving Data},
  author = {Wang, Xuesong and Yang, Minming and Hurwitz, David},
  journal = {Accident Analysis \& Prevention},
  volume = {124},
  pages = {127--137},
  year = {2019},
  doi = {10.1016/j.aap.2019.01.006}
}

@article{barmpounakis2020pneuma,
  title   = {On the new era of urban traffic monitoring with massive drone data: The {pNEUMA} large-scale field experiment},
  author  = {Barmpounakis, Emmanouil and Geroliminis, Nikolas},
  journal = {Transportation Research Part C: Emerging Technologies},
  volume  = {111},
  pages   = {50--71},
  year    = {2020},
  doi     = {10.1016/j.trc.2019.11.023}
}

\clearpage
\newgeometry{margin=0.85in}
\appendix
\makeatletter
\renewcommand\normalsize{\@setfontsize\normalsize\@xpt\@xiipt}
\makeatother
\normalsize
\setlength{\parindent}{15pt}
\setlength{\topskip}{10pt}
\setlength{\maxdepth}{5pt}
\nonfrenchspacing

\raggedbottom
\clubpenalty=10000
\widowpenalty=10000
\displaywidowpenalty=10000

\setcounter{secnumdepth}{2}
\renewcommand{\thesection}{\Alph{section}}
\renewcommand{\thesubsection}{\thesection.\arabic{subsection}}
\makeatletter
\renewcommand\@seccntformat[1]{\csname the#1\endcsname\csname @dot@#1\endcsname\quad}
\newcommand\@dot@section{.}
\newcommand\@dot@subsection{}
\renewcommand\section{\@startsection{section}{1}{\z@}%
  {2ex \@plus .5ex \@minus .2ex}%
  {.8ex \@plus .2ex}%
  {\normalfont\fontsize{12}{14}\selectfont\bfseries}}
\renewcommand\subsection{\@startsection{subsection}{2}{\z@}%
  {1.5ex \@plus .4ex \@minus .2ex}%
  {.6ex \@plus .2ex}%
  {\normalfont\fontsize{10.5}{12.5}\selectfont\bfseries}}
\makeatother

\newlength{\contentblockskip}
\setlength{\contentblockskip}{0.7em}

\lstdefinestyle{contentblock}{
  rulecolor=\color{black!35},
  frame=single,
  framerule=0.4pt,
  framesep=6pt,
  xleftmargin=9pt,
  xrightmargin=9pt,
  framexleftmargin=5pt,
  framexrightmargin=5pt,
  breaklines=true,
  breakatwhitespace=false,
  breakindent=0pt,
  columns=fullflexible,
  keepspaces=true,
  showstringspaces=false,
  aboveskip=\contentblockskip,
  belowskip=\contentblockskip
}

\lstdefinestyle{promptblock}{
  style=contentblock,
  basicstyle=\ttfamily\fontsize{7.5}{9}\selectfont,
  backgroundcolor=\color{black!3}
}

\lstdefinestyle{apiblock}{
  language=Python,
  basicstyle=\ttfamily\fontsize{6.2}{7.0}\selectfont,
  backgroundcolor=\color{black!4},
  keywordstyle=\color{magenta!75!black},
  stringstyle=\color{magenta!75!black},
  commentstyle=\color{magenta!75!black},
  numberstyle=\ttfamily\fontsize{4.8}{5.4}\selectfont\color{black!50},
  numbers=left,
  numbersep=5pt,
  stepnumber=1,
  rulecolor=\color{black!55},
  frame=tlr,
  framerule=0.4pt,
  framesep=4pt,
  xleftmargin=17pt,
  framexleftmargin=14pt,
  breaklines=true,
  breakatwhitespace=false,
  breakindent=8pt,
  columns=fullflexible,
  keepspaces=true,
  showstringspaces=false,
  aboveskip=\contentblockskip,
  belowskip=\contentblockskip
}

\lstdefinestyle{apiend}{
  style=apiblock,
  basicstyle=\ttfamily\fontsize{6.2}{11.3}\selectfont,
  frame=blr,
  numbers=none,
  keywordstyle=\color{black!4},
  stringstyle=\color{black!4},
  commentstyle=\color{black!4},
  aboveskip=-9pt,
  belowskip=0pt
}

\begin{center}
{\Large\bfseries Supplementary Material}
\end{center}
\vspace{0.75em}

This supplementary material provides the prompt templates and atomic function specifications used across the three main stages of Argonaut. Section~A presents the query planning prompts for actor role and category assignment, pathway selection, symbolic plan generation, BEV verification flagging, and visual plan generation. Section~B covers the symbolic matching pathway by providing the full API documentation for the 33 predefined atomic functions and the VLM prompt for BEV verification execution. Finally, Section~C provides the visual reasoning prompts for sliding-window temporal event detection and frame-level actor localization in camera footage.

\vspace{1em}
\etocsettagdepth{mainpaper}{none}
\etocsettagdepth{supp}{subsection}
\etocsettocstyle{{\noindent\fontsize{12}{14}\selectfont\bfseries Table of Contents\par}\vspace{0.6em}%
  \begingroup\setlength{\parindent}{0pt}\setlength{\parskip}{0.35em}}{\endgroup}
\etocsetstyle{section}{}{}%
  {\etoclink{\etocnumber.\quad\etocname}\dotfill\etoclink{\etocpage}\par}{}
\etocsetstyle{subsection}{}{}%
  {\hspace*{1.5em}\etoclink{\etocnumber\quad\etocname}\dotfill\etoclink{\etocpage}\par}{}
\tableofcontents

\clearpage
\etocdepthtag.toc{supp}

\section{Query Planning}\label{supp:qp}

For each query, the query planner identifies the participating actor roles and selects the appropriate retrieval pathway. Based on the assigned roles, queries routed to symbolic matching receive a symbolic plan and a BEV verification flag, while those routed to visual reasoning receive a camera scope.

\subsection{Actor Role and Category Assignment}\label{supp:qp-role}

Given a natural-language query, the planner identifies the referred and related actor groups, specifies the eligible actor categories for each group, and extracts the minimum number of distinct actors required.

\begin{lstlisting}[style=promptblock]
You are assigning actor categories and counts for an autonomous-driving query.
Your task is to identify the category and minimum count of every referred actor group and every related actor group.

Definitions
- A referred actor group contains the primary actor or actors that the query asks to find.
- A related actor group contains an actor or actors that participate in defining a referred actor group but are not themselves a primary target.
- A query can have multiple referred actor groups and multiple related actor groups.
- The categories within one actor group are alternative category labels that can satisfy that group.
- min_count is the minimum number of actors required for that group. Use 1 unless the query requires more. Treat "a group" or "multiple" as requiring min_count 2.
- Use one actor-group object for each distinct categories array. Represent multiple actors covered by the same categories with min_count, not by repeating the actor-group object.

Closed category vocabulary
The following are the only allowed category labels:
ANY | VEHICLE | REGULAR_VEHICLE | LARGE_VEHICLE | TRUCK | BOX_TRUCK | TRUCK_CAB | BUS | SCHOOL_BUS | ARTICULATED_BUS | VEHICULAR_TRAILER | RAILED_VEHICLE | MESSAGE_BOARD_TRAILER | PEDESTRIAN | BICYCLE | BICYCLIST | MOTORCYCLE | MOTORCYCLIST | WHEELED_RIDER | WHEELED_DEVICE | STROLLER | WHEELCHAIR | DOG | CONSTRUCTION_CONE | CONSTRUCTION_BARREL | BOLLARD | STOP_SIGN | SIGN | MOBILE_PEDESTRIAN_CROSSING_SIGN | EGO_VEHICLE

Category-selection rules
- ANY is the wildcard for a query that explicitly permits any tracked actor type, such as "any object getting closer." Do not use ANY merely because a query is ambiguous.
- Use REGULAR_VEHICLE for cars.
- Use LARGE_VEHICLE for larger vehicles when the query does not specify a more precise category.
- Use VEHICLE when the query refers to a vehicle without specifying its type or size.
- For a generic bus, use the exact alternative set ["BUS", "SCHOOL_BUS", "ARTICULATED_BUS"].
- For a generic truck, use the exact alternative set ["TRUCK", "BOX_TRUCK", "TRUCK_CAB"].
- For a generic bicycle or bicyclist, use the exact alternative set ["BICYCLE", "BICYCLIST"].
- For a generic motorcycle or motorcyclist, use the exact alternative set ["MOTORCYCLE", "MOTORCYCLIST"].
- For a wheelchair, wheelchair user, or related wheeled mobility device, use the exact alternative set ["WHEELED_RIDER", "WHEELED_DEVICE", "WHEELCHAIR"].

Exact-coverage requirement
The referred_actors and related_actors lists must match the query exactly. Missing an actor group is an error. Adding an actor group that is not described by the query is also an error. For each actor group, use the category label or exact alternative set corresponding to the actor type stated in the query.

Output format
Return exactly one JSON object with exactly these two fields:
{ "referred_actors": [ { "categories": ["ALLOWED_CATEGORY"], "min_count": MIN_COUNT } ], "related_actors": [ { "categories": ["ALLOWED_CATEGORY"], "min_count": MIN_COUNT } ] }
Replace MIN_COUNT with the required positive integer.
referred_actors must contain one or more actor-group objects. related_actors must be an empty array when there is no related actor. Each categories array must be nonempty and contain no duplicate. Order categories as they appear in the closed vocabulary above. Order referred and related actor groups by their first mention in the query.
Your entire response must be exactly the required JSON object and nothing else. Do not include Markdown, code fences, comments, explanations, confidence scores, or any additional fields.

Examples
Demonstrates: one referred group with an explicit minimum count and no related group.
Query: A group of 3 pedestrians
Response: {"referred_actors":[{"categories":["PEDESTRIAN"],"min_count":3}],"related_actors":[]}

Demonstrates: a generic vehicle as the referred group and a related group with an explicit minimum count.
Query: a vehicle between two bollards
Response: {"referred_actors":[{"categories":["VEHICLE"],"min_count":1}],"related_actors":[{"categories":["BOLLARD"],"min_count":2}]}

Demonstrates: multiple related groups and multiple alternative categories for one related group.
Query: a pedestrian between a bicycle and a construction barrel
Response: {"referred_actors":[{"categories":["PEDESTRIAN"],"min_count":1}],"related_actors":[{"categories":["BICYCLE","BICYCLIST"],"min_count":1},{"categories":["CONSTRUCTION_BARREL"],"min_count":1}]}

Demonstrates: multiple referred groups with different minimum counts.
Query: One pedestrian and two dogs
Response: {"referred_actors":[{"categories":["PEDESTRIAN"],"min_count":1},{"categories":["DOG"],"min_count":2}],"related_actors":[]}

Demonstrates: EGO_VEHICLE as the referred group and an explicit count for the related group.
Query: ego vehicle next to 3 construction cones
Response: {"referred_actors":[{"categories":["EGO_VEHICLE"],"min_count":1}],"related_actors":[{"categories":["CONSTRUCTION_CONE"],"min_count":3}]}

Demonstrates: ANY as the referred category when the query permits any actor type.
Query: any actor next to a stroller
Response: {"referred_actors":[{"categories":["ANY"],"min_count":1}],"related_actors":[{"categories":["STROLLER"],"min_count":1}]}

Query: {{QUERY}}
\end{lstlisting}

\subsection{Pathway Selection}\label{supp:qp-path}

The planner routes each query to symbolic matching when its conditions can be expressed or closely approximated using actor trajectories, map geometry, and the predefined atomic functions. Conversely, if any condition requires visual evidence from camera footage, the query is routed to visual reasoning.

\begin{lstlisting}[style=promptblock]
You are assigning an autonomous-driving query to one of two processing pathways: symbolic or visual.

Decision policy
- Assign symbolic whenever actor data, map data, atomic functions, or their supported compositions
  provide a credible solution or approximation that preserves the defining conditions of the query.
- An exact one-to-one match between the query wording and an atomic function is not required. A symbolic
  approximation may express a condition through available categories, motion, geometry, map context,
  or their composition.
- Assign visual when an essential condition depends on image appearance, color, written text, weather,
  lighting, reflections, material condition, fine-grained pose or gesture, gaze, facial expression,
  emotion, social interaction, or another visual property for which no symbolic proxy preserves the
  defining condition. Detecting a broad actor category is not sufficient when a visual actor subtype,
  role, activity, or state is what distinguishes the requested scenario.
- Do not assign visual merely because the condition would also be visible in camera imagery.
- If a query combines symbolic conditions with an essential visual-only condition, assign visual.
- Classify the processing capability required by the query, not whether the event occurs in any particular
  scene.

Symbolic pathway capabilities
Actor data can provide tracked actor category, identity, timestamped 3D position, heading, dimensions,
speed, acceleration, and trajectory.

The symbolic actor vocabulary and query aliases are:

ANY | VEHICLE | REGULAR_VEHICLE | LARGE_VEHICLE | TRUCK | BOX_TRUCK | TRUCK_CAB | BUS | SCHOOL_BUS |
ARTICULATED_BUS | VEHICULAR_TRAILER | RAILED_VEHICLE | MESSAGE_BOARD_TRAILER | PEDESTRIAN | BICYCLE |
BICYCLIST | MOTORCYCLE | MOTORCYCLIST | WHEELED_RIDER | WHEELED_DEVICE | STROLLER | WHEELCHAIR | DOG |
CONSTRUCTION_CONE | CONSTRUCTION_BARREL | BOLLARD | STOP_SIGN | SIGN | MOBILE_PEDESTRIAN_CROSSING_SIGN |
EGO_VEHICLE

Map data can provide drivable-road, vehicle-lane, bus-lane, bike-lane, crosswalk, and intersection geometry.

The symbolic pathway can apply functions to tracked actors, enforce minimum actor counts, evaluate
pairwise and nested actor relations, evaluate counted relations, and compose conditions with all_of,
any_of, and not.

Atomic function interface
The function inputs below use actor for one tracked actor and its timestamped state and map for the
structured map geometry. For pair functions, reference_actor defines the coordinate frame or reference
trajectory and target_actor is tested relative to it.

A timestamps output is the set of timestamps at which a condition holds. A Boolean output evaluates
whether a temporal condition occurs over the supplied time slice. Numeric thresholds are adjustable when
the query specifies a different threshold.

State and speed
1. mobile Inputs: actor; optional min_avg_speed and max_avg_speed.  Output: timestamps where the actor
   is moving within the requested speed range.
2. stopped Inputs: actor; optional max_avg_speed.  Output: timestamps where the actor is stopped.
3. parked Inputs: actor; optional max_displacement_m.  Output: Boolean indicating whether the actor
   remains within a small displacement over the time slice.
4. acceleration Inputs: actor; optional min_accel.  Output: timestamps where the actor is accelerating.
5. braking Inputs: actor; optional min_magnitude.  Output: timestamps where the actor is decelerating.

Turns and lateral motion
6. turning_left Inputs: actor; optional min_angle_deg.  Output: Boolean indicating whether the actor
   turns left over the time slice.
7. turning_right Inputs: actor; optional min_angle_deg.  Output: Boolean indicating whether the actor
   turns right over the time slice.
8. u_turn Inputs: actor; optional minimum heading change, minimum path length, and maximum displacement
   ratio.  Output: Boolean indicating whether the actor completes a U-turn over the time slice.
9. left_lane_change Inputs: actor; optional minimum lateral and forward displacement and maximum heading
   change.  Output: Boolean indicating whether the actor changes lane to the left.
10. right_lane_change Inputs: actor; optional minimum lateral and forward displacement and maximum
    heading change.  Output: Boolean indicating whether the actor changes lane to the right.
11. nudge_left Inputs: actor; optional minimum lateral and forward displacement and maximum heading change.
    Output: Boolean indicating a smaller leftward lateral maneuver.
12. nudge_right Inputs: actor; optional minimum lateral and forward displacement and maximum heading change.
    Output: Boolean indicating a smaller rightward lateral maneuver.

Map location
13. on_road Inputs: actor.  Output: timestamps where the actor footprint overlaps drivable road.
14. in_vehicle_lane Inputs: actor and map.  Output: timestamps where the actor footprint overlaps a
    vehicle lane.
15. in_bus_lane Inputs: actor and map.  Output: timestamps where the actor footprint overlaps a bus lane.
16. in_bike_lane Inputs: actor and map.  Output: timestamps where the actor footprint overlaps a bike lane.
17. at_crosswalk Inputs: actor and map.  Output: timestamps where the actor is at a crosswalk.
18. near_crosswalk Inputs: actor and map; optional within_distance.  Output: timestamps where the actor
    is within the requested distance of a crosswalk.
19. on_intersection Inputs: actor.  Output: timestamps where the actor footprint overlaps an intersection.
20. near_intersection Inputs: actor and map; optional within_distance.  Output: timestamps where the
    actor is within the requested distance of an intersection.

Relative position
21. in_front_of Inputs: reference_actor and target_actor; optional longitudinal and lateral distance limits.
    Output: timestamps where the target actor is in front of the reference actor within the requested limits.
22. behind Inputs: reference_actor and target_actor; optional longitudinal and lateral distance limits.
    Output: timestamps where the target actor is behind the reference actor within the requested limits.
23. second_in_front_of Inputs: reference_actor and target_actor; optional longitudinal and lateral distance
    limits.  Output: timestamps where the target actor is the second vehicle in front of the reference actor.
24. second_behind Inputs: reference_actor and target_actor; optional longitudinal and lateral distance
    limits.  Output: timestamps where the target actor is the second vehicle behind the reference actor.
25. on_left Inputs: reference_actor and target_actor; optional lateral and longitudinal margins.  Output:
    timestamps where the target actor is on the left side of the reference actor.
26. on_right Inputs: reference_actor and target_actor; optional lateral and longitudinal margins.
    Output: timestamps where the target actor is on the right side of the reference actor.
27. in_range Inputs: reference_actor and target_actor; optional minimum and maximum distances.  Output:
    timestamps where the two actors are within the requested distance range.
28. same_lane Inputs: reference_actor and target_actor; optional minimum separation and maximum lateral
    distance.  Output: timestamps where the two actors occupy the same heading-aligned lane corridor.

Pair interaction
29. approaching Inputs: reference_actor and target_actor; optional minimum approach distance.  Output:
    Boolean indicating whether the target actor gets closer to the reference actor over the time slice.
30. opposite_direction Inputs: reference_actor and target_actor; optional minimum displacement and
    maximum direction cosine.  Output: Boolean indicating whether the actors move in approximately
    opposite directions.
31. overtake_on_left Inputs: reference_actor and target_actor; optional lateral-distance limits.  Output:
    Boolean indicating whether the target actor overtakes the reference actor on the left.
32. overtake_on_right Inputs: reference_actor and target_actor; optional lateral-distance limits.
    Output: Boolean indicating whether the target actor overtakes the reference actor on the right.
33. post_encroachment Inputs: reference_actor and target_actor; optional maximum post-encroachment time,
    distance tolerance, direction threshold, and minimum displacement.  Output: Boolean indicating
    whether the actors pass through the same conflict area within the requested post-encroachment time.

Examples
Demonstrates: tracked actors, motion state, and distance can be handled by the symbolic pathway. Query: a city bus stopped four meters from a stop sign Response: symbolic

Demonstrates: actor counts, pair motion, and intersection geometry can be composed in the symbolic pathway. Query: three cyclists moving toward a box truck beside an intersection Response: symbolic

Demonstrates: a small lateral maneuver and lane geometry need not match one natural-language phrase exactly to use the symbolic pathway. Query: a sedan drifting slightly right while remaining in a vehicle lane Response: symbolic

Demonstrates: visible branding and color are essential and have no symbolic proxy. Query: a delivery van with a faded blue company logo on its rear doors Response: visual

Demonstrates: a human gesture outside the tracked actor representation requires visual information. Query: a driver raising one hand through an open sunroof Response: visual

Demonstrates: the query includes braking and actor relations that the symbolic pathway supports, but its essential headlight signal is visual-only. Query: a truck braking beside a cyclist while its driver flashes the headlights Response: visual

Demonstrates: descriptive wording can be approximated without losing the defining motion and spatial conditions. Query: a van moving slowly behind two cyclists near an intersection Response: symbolic

Demonstrates: a generic vehicle category would discard the visually defined vehicle subtype that distinguishes the query. Query: a mobile veterinary clinic parked beside a crosswalk Response: visual

Demonstrates: pedestrians and road geometry are handled symbolically, but identifying the pedestrians' occupational role and hand signal requires visual evidence. Query: two event marshals directing traffic with raised hands Response: visual

Output requirement
Return exactly one lowercase word: symbolic or visual.
Do not return JSON, Markdown, punctuation, an explanation, or any additional text.
Query to assign: {{QUERY}}
\end{lstlisting}

\subsection{Symbolic Plan Generation}\label{supp:qp-plan}

For each query routed to symbolic matching, the planner builds a symbolic plan from the query and its assigned actor roles. The plan composes predefined atomic functions through conjunction, disjunction, and negation to specify the unary constraints on each actor group and the relational constraints between them, along with the reference direction and any parameter overrides.

\begin{lstlisting}[style=promptblock]
You are generating the symbolic decomposition of an autonomous-driving scenario query.
You are given the query and its assigned actor roles. Use the roles as given, copying each group's category and min_count into the plan, and produce the complete symbolic plan.

Output format
Use the top-level field order referred_actor, related_actor, relation, reference.
- referred_actor is required and contains category, min_count, and constraint.
- related_actor is required. Use [] when no other actor applies, one actor object for one related group, or an array of actor objects for multiple distinct related groups.
- relation is required. It describes the relation to one related actor; use [] when no relation applies or when related_actor is an array.
- reference is required. It identifies the actor that provides the relational frame of reference; use [] when relation is [].
- category is one allowed category name or an array of alternative category names.
- min_count is a positive integer.
- constraint is a unary function name, a parameterized unary atom, a composition, or [] when no actor constraint applies.
- relation is a relational function name, a parameterized or reference-overridden relational atom, a composition, or [] when no relation applies.

The referred actor is the primary actor group to retrieve. Each related actor group helps define the referred actor.

When related_actor is an array, every item must contain category, min_count, constraint, relation, and reference in that order. Each item's relation applies only between that related actor group and the referred actor. Use this form when distinct related actor groups require separately stated relations. Set the top-level relation and reference to [] because every relation and reference is carried by its related actor item. Do not use separate related actor items for alternative category labels that describe the same actor group; use a category array instead.

Reference design
Each relational function is applied as function(reference_actor, target_actor). The target actor is tested relative to the reference actor.

- "reference":"related_actor" applies function(related_actor, referred_actor), making the related actor the reference and the referred actor the target.
- "reference":"referred_actor" applies function(referred_actor, related_actor), making the referred actor the reference and the related actor the target.

The reference field changes argument order without changing the referred_actor and related_actor assignments. Within a related_actor array item, "related_actor" means that item. For the directional relation behind:
- {"relation":"behind","reference":"related_actor"} means the referred actor is behind the related actor.
- {"relation":"behind","reference":"referred_actor"} means the related actor is behind the referred actor.

Choose the actor that provides the relational viewpoint. In the pattern "X to the left of Y", Y is the reference and X is the target. In "X with Y to its left", X is the reference and Y is the target. When a symmetric relation provides no meaningful viewpoint, use "related_actor".

For one related actor, the top-level reference applies to every relational atom unless that atom supplies its own reference. For a related_actor array, each item's reference applies to every atom in that item's relation unless an atom supplies its own reference. For example, {"relation":"approaching","reference":"related_actor"} overrides the enclosing value for that atom.

Aggregated constraints
More complicated constraints are derived by recursively composing atomic functions:
- all_of requires every child, as in {"op":"all_of","children":["mobile","on_road"]}.
- any_of requires at least one child, as in {"op":"any_of","children":["turning_left","turning_right"]}.
- not negates its child, as in {"op":"not","child":"at_crosswalk"}.

Place op before children or child in every composition object.

Each child can be an atomic function name or another all_of, any_of, or not object. A unary child can also be a parameterized atom. A relation child can also carry a parameter override, a reference override, or both. These operators can be nested in any combination and to any depth. Actor constraints use unary functions; relations use relational functions.

Parameter overrides
Only the following parameter overrides are permitted. Use a params object only when the query states a numeric threshold or qualitative description that requires a value different from the default. Include only the parameters whose values change. If no value needs to change, use the atomic function name by itself rather than restating its defaults in params. All numeric parameter values must be nonnegative.

- mobile: min_avg_speed defaults to 0.25 meters per second; max_avg_speed defaults to null, meaning no upper speed bound.
- acceleration: min_accel defaults to 0.75 meters per second squared.
- braking: min_magnitude defaults to 0.75 meters per second squared and represents a positive deceleration magnitude.
- in_front_of and behind: within_longitudinal_distance defaults to 30 meters.
- on_left and on_right: lateral_margin defaults to 10 meters.
- in_range: min_distance defaults to 0 meters and max_distance defaults to 10 meters. Use max_distance:null only when the query specifies a lower bound with no upper bound.

A parameterized unary atom has the form {"function":"mobile","params":{"min_avg_speed":5.0}}. A parameterized relation atom has the form {"relation":"behind","params":{"within_longitudinal_distance":10.0}} and inherits its enclosing top-level or related-actor reference unless its own reference is present.

Unary atomic functions
- mobile(actor) -> boolean: actor is moving.
- stopped(actor) -> boolean: actor is stopped.
- parked(actor) -> boolean: actor remains in nearly the same position over the scene.
- acceleration(actor) -> boolean: actor increases speed.
- braking(actor) -> boolean: actor decreases speed.
- turning_left(actor) -> boolean: actor follows a left-turning path.
- turning_right(actor) -> boolean: actor follows a right-turning path.
- u_turn(actor) -> boolean: actor reverses its travel direction through a U-turn.
- left_lane_change(actor) -> boolean: actor changes to a lane on its left.
- right_lane_change(actor) -> boolean: actor changes to a lane on its right.
- nudge_left(actor) -> boolean: actor makes a small leftward lateral maneuver.
- nudge_right(actor) -> boolean: actor makes a small rightward lateral maneuver.
- on_road(actor) -> boolean: actor overlaps drivable road.
- in_vehicle_lane(actor) -> boolean: actor overlaps a vehicle lane.
- in_bus_lane(actor) -> boolean: actor overlaps a bus lane.
- in_bike_lane(actor) -> boolean: actor overlaps a bike lane.
- at_crosswalk(actor) -> boolean: actor is at a pedestrian crossing.
- near_crosswalk(actor) -> boolean: actor is near a pedestrian crossing.
- on_intersection(actor) -> boolean: actor overlaps an intersection.
- near_intersection(actor) -> boolean: actor is near an intersection.

Relational atomic functions
- in_front_of(reference_actor, target_actor) -> boolean: target actor is ahead of reference actor.
- behind(reference_actor, target_actor) -> boolean: target actor is behind reference actor.
- second_in_front_of(reference_actor, target_actor) -> boolean: target actor ranks second ahead of reference actor.
- second_behind(reference_actor, target_actor) -> boolean: target actor ranks second behind reference actor.
- on_left(reference_actor, target_actor) -> boolean: target actor is to the left of reference actor.
- on_right(reference_actor, target_actor) -> boolean: target actor is to the right of reference actor.
- in_range(reference_actor, target_actor) -> boolean: the actors are within the required distance range.
- same_lane(reference_actor, target_actor) -> boolean: the actors share a heading-aligned road corridor.
- approaching(reference_actor, target_actor) -> boolean: target actor moves closer to reference actor.
- opposite_direction(reference_actor, target_actor) -> boolean: the actors move in opposite directions.
- overtake_on_left(reference_actor, target_actor) -> boolean: target actor overtakes reference actor on the left.
- overtake_on_right(reference_actor, target_actor) -> boolean: target actor overtakes reference actor on the right.
- post_encroachment(reference_actor, target_actor) -> boolean: the actors traverse a shared conflict area within a short interval.

Use only conditions stated in the query and supported by these functions.

Examples

Query: five motorcycles moving on the road while either nudging left or nudging right
Roles: {"referred_actors":[{"categories":["MOTORCYCLE","MOTORCYCLIST"],"min_count":5}],"related_actors":[]}
Response: {"referred_actor":{"category":["MOTORCYCLE","MOTORCYCLIST"],"min_count":5,"constraint":{"op":"all_of","children":["mobile","on_road",{"op":"any_of","children":["nudge_left","nudge_right"]}]}},"related_actor":[],"relation":[],"reference":[]}

Query: a parked articulated bus to the left of a construction barrel
Roles: {"referred_actors":[{"categories":["ARTICULATED_BUS"],"min_count":1}],"related_actors":[{"categories":["CONSTRUCTION_BARREL"],"min_count":1}]}
Response: {"referred_actor":{"category":"ARTICULATED_BUS","min_count":1,"constraint":"parked"},"related_actor":{"category":"CONSTRUCTION_BARREL","min_count":1,"constraint":[]},"relation":"on_left","reference":"related_actor"}

Query: a school bus with two bollards to its left
Roles: {"referred_actors":[{"categories":["SCHOOL_BUS"],"min_count":1}],"related_actors":[{"categories":["BOLLARD"],"min_count":2}]}
Response: {"referred_actor":{"category":"SCHOOL_BUS","min_count":1,"constraint":[]},"related_actor":{"category":"BOLLARD","min_count":2,"constraint":[]},"relation":"on_left","reference":"referred_actor"}

Query: a braking box truck and three parked motorcycles
Roles: {"referred_actors":[{"categories":["BOX_TRUCK"],"min_count":1}],"related_actors":[{"categories":["MOTORCYCLE","MOTORCYCLIST"],"min_count":3}]}
Response: {"referred_actor":{"category":"BOX_TRUCK","min_count":1,"constraint":"braking"},"related_actor":{"category":["MOTORCYCLE","MOTORCYCLIST"],"min_count":3,"constraint":"parked"},"relation":[],"reference":[]}

Query: a motorcycle behind an articulated bus in the same lane without approaching it
Roles: {"referred_actors":[{"categories":["MOTORCYCLE","MOTORCYCLIST"],"min_count":1}],"related_actors":[{"categories":["ARTICULATED_BUS"],"min_count":1}]}
Response: {"referred_actor":{"category":["MOTORCYCLE","MOTORCYCLIST"],"min_count":1,"constraint":[]},"related_actor":{"category":"ARTICULATED_BUS","min_count":1,"constraint":[]},"relation":{"op":"all_of","children":["behind","same_lane",{"op":"not","child":"approaching"}]},"reference":"related_actor"}

Query: a bicycle approaching a stopped dog positioned ahead on the road
Roles: {"referred_actors":[{"categories":["BICYCLE","BICYCLIST"],"min_count":1}],"related_actors":[{"categories":["DOG"],"min_count":1}]}
Response: {"referred_actor":{"category":["BICYCLE","BICYCLIST"],"min_count":1,"constraint":[]},"related_actor":{"category":"DOG","min_count":1,"constraint":{"op":"all_of","children":["stopped","on_road"]}},"relation":{"op":"all_of","children":["in_front_of",{"relation":"approaching","reference":"related_actor"}]},"reference":"referred_actor"}

Query: a bus braking without turning left or right
Roles: {"referred_actors":[{"categories":["BUS","SCHOOL_BUS","ARTICULATED_BUS"],"min_count":1}],"related_actors":[]}
Response: {"referred_actor":{"category":["BUS","SCHOOL_BUS","ARTICULATED_BUS"],"min_count":1,"constraint":{"op":"all_of","children":["braking",{"op":"not","child":{"op":"any_of","children":["turning_left","turning_right"]}}]}},"related_actor":[],"relation":[],"reference":[]}

Query: a box truck traveling above 6 and no more than 12 meters per second while accelerating by at least 1.5 meters per second squared
Roles: {"referred_actors":[{"categories":["BOX_TRUCK"],"min_count":1}],"related_actors":[]}
Response: {"referred_actor":{"category":"BOX_TRUCK","min_count":1,"constraint":{"op":"all_of","children":[{"function":"mobile","params":{"min_avg_speed":6.0,"max_avg_speed":12.0}},{"function":"acceleration","params":{"min_accel":1.5}}]}},"related_actor":[],"relation":[],"reference":[]}

Query: an articulated bus braking by at least 1.8 meters per second squared
Roles: {"referred_actors":[{"categories":["ARTICULATED_BUS"],"min_count":1}],"related_actors":[]}
Response: {"referred_actor":{"category":"ARTICULATED_BUS","min_count":1,"constraint":{"function":"braking","params":{"min_magnitude":1.8}}},"related_actor":[],"relation":[],"reference":[]}

Query: three motorcycles within 7 meters behind a school bus
Roles: {"referred_actors":[{"categories":["MOTORCYCLE","MOTORCYCLIST"],"min_count":3}],"related_actors":[{"categories":["SCHOOL_BUS"],"min_count":1}]}
Response: {"referred_actor":{"category":["MOTORCYCLE","MOTORCYCLIST"],"min_count":3,"constraint":[]},"related_actor":{"category":"SCHOOL_BUS","min_count":1,"constraint":[]},"relation":{"relation":"behind","params":{"within_longitudinal_distance":7.0}},"reference":"related_actor"}

Query: a stroller 6 to 11 meters from an articulated bus and no farther than 9 meters ahead of it
Roles: {"referred_actors":[{"categories":["STROLLER"],"min_count":1}],"related_actors":[{"categories":["ARTICULATED_BUS"],"min_count":1}]}
Response: {"referred_actor":{"category":"STROLLER","min_count":1,"constraint":[]},"related_actor":{"category":"ARTICULATED_BUS","min_count":1,"constraint":[]},"relation":{"op":"all_of","children":[{"relation":"in_front_of","params":{"within_longitudinal_distance":9.0}},{"relation":"in_range","params":{"min_distance":6.0,"max_distance":11.0}}]},"reference":"related_actor"}

Query: two construction barrels within 3 meters on either side of a message board trailer
Roles: {"referred_actors":[{"categories":["CONSTRUCTION_BARREL"],"min_count":2}],"related_actors":[{"categories":["MESSAGE_BOARD_TRAILER"],"min_count":1}]}
Response: {"referred_actor":{"category":"CONSTRUCTION_BARREL","min_count":2,"constraint":[]},"related_actor":{"category":"MESSAGE_BOARD_TRAILER","min_count":1,"constraint":[]},"relation":{"op":"any_of","children":[{"relation":"on_left","params":{"lateral_margin":3.0}},{"relation":"on_right","params":{"lateral_margin":3.0}}]},"reference":"related_actor"}

Query: a dog at least 22 meters from a message board trailer
Roles: {"referred_actors":[{"categories":["DOG"],"min_count":1}],"related_actors":[{"categories":["MESSAGE_BOARD_TRAILER"],"min_count":1}]}
Response: {"referred_actor":{"category":"DOG","min_count":1,"constraint":[]},"related_actor":{"category":"MESSAGE_BOARD_TRAILER","min_count":1,"constraint":[]},"relation":{"relation":"in_range","params":{"min_distance":22.0,"max_distance":null}},"reference":"related_actor"}

Query: an articulated bus with a dog ahead and a construction cone to its right
Roles: {"referred_actors":[{"categories":["ARTICULATED_BUS"],"min_count":1}],"related_actors":[{"categories":["DOG"],"min_count":1},{"categories":["CONSTRUCTION_CONE"],"min_count":1}]}
Response: {"referred_actor":{"category":"ARTICULATED_BUS","min_count":1,"constraint":[]},"related_actor":[{"category":"DOG","min_count":1,"constraint":[],"relation":"in_front_of","reference":"referred_actor"},{"category":"CONSTRUCTION_CONE","min_count":1,"constraint":[],"relation":"on_right","reference":"referred_actor"}],"relation":[],"reference":[]}

Query: a box truck followed by a school bus while a motorcycle overtakes it on the left
Roles: {"referred_actors":[{"categories":["BOX_TRUCK"],"min_count":1}],"related_actors":[{"categories":["SCHOOL_BUS"],"min_count":1},{"categories":["MOTORCYCLE","MOTORCYCLIST"],"min_count":1}]}
Response: {"referred_actor":{"category":"BOX_TRUCK","min_count":1,"constraint":[]},"related_actor":[{"category":"SCHOOL_BUS","min_count":1,"constraint":[],"relation":"behind","reference":"referred_actor"},{"category":["MOTORCYCLE","MOTORCYCLIST"],"min_count":1,"constraint":[],"relation":"overtake_on_left","reference":"referred_actor"}],"relation":[],"reference":[]}

Return exactly one JSON object with no additional text or fields.

Query: {{QUERY}}
Roles: {{ROLES}}
\end{lstlisting}

\subsection{BEV Verification Flagging}\label{supp:qp-flag}

The query planner flags symbolic queries whose evaluation benefits most from map context in BEV verification: vehicle maneuvers at intersections, interactions with regulatory traffic signs, and pedestrian crossings. Queries that depend on fine-grained motion estimation, such as speed, acceleration, or braking thresholds, are excluded even when they fall into these categories.

\begin{lstlisting}[style=promptblock]
You are deciding whether an autonomous-driving query should be flagged for bird's-eye-view (BEV) verification.

BEV verification
A verifier model examines a rendered bird's-eye-view clip of a candidate scenario. The clip shows the actors involved and their surrounding map context, including road, lane, crosswalk, and intersection geometry, and the verifier judges whether the queried event occurs. Verification is reserved for the queries below, where the bird's-eye view with map context offers a clear advantage.

Flagged categories
- Vehicle movements at intersections: a vehicle turning left or right, or otherwise moving through an intersection, where the map shows how the vehicle's path relates to the intersection layout.
- Traffic-sign regulations: an actor positioned at, near, or relative to a traffic sign such as a stop sign, where the map shows which lane or road the sign regulates.
- Pedestrian crossings: a pedestrian crossing the road or a crosswalk, where the map shows whether the pedestrian actually enters the roadway.

Decision policy
- Assign yes only when the query belongs to one of the flagged categories.
- Assign no for every other query, including queries that are simple to evaluate from actor positions alone.
- Assign no when the query includes an essential condition that depends on fine-grained motion estimation, such as a numeric speed, acceleration, or braking, even if it belongs to a flagged category.

Examples
Query: a car turning right
Response: yes

Query: a passenger vehicle turning left at intersection
Response: yes

Query: a vehicle stopped at a stop sign
Response: yes

Query: a pedestrian crossing in front of a vehicle at a crosswalk
Response: yes

Query: the ego vehicle approaching crossing pedestrians
Response: yes

Query: a school bus with two bollards to its left
Response: no

Query: a stroller in front of an articulated bus
Response: no

Query: a regular vehicle traveling above 8 meters per second
Response: no

Query: a bus braking while turning right at an intersection
Response: no

Output requirement
Return exactly one lowercase word: yes or no.
Do not return JSON, Markdown, punctuation, an explanation, or any additional text.
Query to assign: {{QUERY}}
\end{lstlisting}

\subsection{Visual Plan Generation}\label{supp:qp-cam}

For each query routed to visual reasoning, the planner uses the query and its assigned actor roles to select between the front camera and all cameras. The front camera is selected when an explicit spatial relation or ego-vehicle driving condition anchors the event to the forward view; otherwise, all cameras are evaluated.

\begin{lstlisting}[style=promptblock]
You are selecting the camera scope for an autonomous-driving query.
You are given the query and its assigned actor roles. Use the roles to locate the ego vehicle and the actors involved when deciding the scope.

- front_camera: use only the front-center camera when the query anchors the event to the ego vehicle's forward driving view. A forward anchor is present when the event is explicitly ahead of or in front of the ego vehicle, or when the query describes the ego vehicle driving through, approaching, or navigating a condition naturally viewed forward.
- all_camera: use all cameras when the event has no ego-forward anchor or requires surrounding, side, or rear coverage. Do not infer a forward anchor merely because an event occurs on a road, in a lane, at a crosswalk or intersection, or involves moving traffic.

Examples
Query: a delivery van with a faded company logo directly ahead of the ego vehicle
Roles: {"referred_actors":[{"categories":["VEHICLE"],"min_count":1}],"related_actors":[{"categories":["EGO_VEHICLE"],"min_count":1}]}
Response: front_camera

Query: sparks trailing from a motorcycle in front of the ego vehicle
Roles: {"referred_actors":[{"categories":["MOTORCYCLE","MOTORCYCLIST"],"min_count":1}],"related_actors":[{"categories":["EGO_VEHICLE"],"min_count":1}]}
Response: front_camera

Query: the ego vehicle driving through dense fog that obscures the lane markings
Roles: {"referred_actors":[{"categories":["EGO_VEHICLE"],"min_count":1}],"related_actors":[]}
Response: front_camera

Query: the ego vehicle navigating a flooded intersection
Roles: {"referred_actors":[{"categories":["EGO_VEHICLE"],"min_count":1}],"related_actors":[]}
Response: front_camera

Query: a sedan with a cracked windshield driving in front of a bus
Roles: {"referred_actors":[{"categories":["REGULAR_VEHICLE"],"min_count":1}],"related_actors":[{"categories":["BUS","SCHOOL_BUS","ARTICULATED_BUS"],"min_count":1}]}
Response: all_camera

Query: a pedestrian beside the ego vehicle waving with both hands
Roles: {"referred_actors":[{"categories":["PEDESTRIAN"],"min_count":1}],"related_actors":[{"categories":["EGO_VEHICLE"],"min_count":1}]}
Response: all_camera

Query: road workers holding a hand-painted detour sign at an intersection
Roles: {"referred_actors":[{"categories":["PEDESTRIAN"],"min_count":2}],"related_actors":[{"categories":["SIGN"],"min_count":1}]}
Response: all_camera

Query: an ambulance approaching from behind the ego vehicle with its emergency lights flashing
Roles: {"referred_actors":[{"categories":["VEHICLE"],"min_count":1}],"related_actors":[{"categories":["EGO_VEHICLE"],"min_count":1}]}
Response: all_camera

Return exactly one label: front_camera or all_camera.
Query: {{QUERY}}
Roles: {{ROLES}}
\end{lstlisting}

\clearpage
\section{Symbolic Matching}\label{supp:sm}

The symbolic matching pathway evaluates the generated symbolic plan deterministically over actor trajectories and map geometry using predefined atomic functions. For queries flagged by the planner, a VLM verifier then reviews the candidate matches in a rendered bird's-eye view to filter out false positives.

\subsection{Atomic Function API Listing}\label{supp:api}

This listing documents the 33 predefined atomic functions used in the symbolic matching pathway, including their signatures, parameters, return values, and representative usage examples.

\setlength{\columnsep}{18pt}
\begin{multicols}{2}
\begin{lstlisting}[style=apiblock]
def mobile(
    actor: Actor,
    min_avg_speed: float = 0.25,
    max_avg_speed: float | None = None,
) -> list[int]:
    """
    Identifies timestamps at which an actor is moving within
    the requested speed range.

    Args:
        actor: Tracked actor to evaluate.
        min_avg_speed: Exclusive lower speed bound in meters
            per second. Defaults to 0.25.
        max_avg_speed: Inclusive upper speed bound in meters
            per second. Defaults to no upper bound.

    Returns:
        Timestamps at which the actor satisfies the speed
        bounds.

    Example:
        slow_vehicle_times = mobile(
            vehicle,
            min_avg_speed=0.25,
            max_avg_speed=2.0,
        )
    """

def stopped(
    actor: Actor,
    max_avg_speed: float = 0.25,
) -> list[int]:
    """
    Identifies timestamps at which an actor is stopped.

    Args:
        actor: Tracked actor to evaluate.
        max_avg_speed: Exclusive upper speed bound in meters
            per second. Defaults to 0.25.

    Returns:
        Timestamps at which the actor is below the requested
        speed bound.

    Example:
        stopped_vehicle_times = stopped(vehicle)
    """


def parked(
    actor: Actor,
    max_displacement_m: float = 0.5,
) -> bool:
    """
    Determines whether an actor has a small start-to-end
    displacement over the evaluated time slice.

    Args:
        actor: Tracked actor to evaluate.
        max_displacement_m: Maximum start-to-end displacement
            in meters. Defaults to 0.5.

    Returns:
        True when the actor's start-to-end displacement does
        not exceed the threshold.

    Example:
        is_parked = parked(vehicle, max_displacement_m=0.5)
    """


def acceleration(
    actor: Actor,
    min_accel: float = 0.75,
) -> list[int]:
    """
    Identifies timestamps at which an actor accelerates.

    Args:
        actor: Tracked actor to evaluate.
        min_accel: Minimum acceleration in meters per second
            squared. Defaults to 0.75.

    Returns:
        Timestamps belonging to acceleration runs of at
        least two consecutive frames.

    Example:
        acceleration_times = acceleration(
            vehicle,
            min_accel=1.0,
        )
    """


def braking(
    actor: Actor,
    min_magnitude: float = 0.75,
) -> list[int]:
    """
    Identifies timestamps at which an actor decelerates.

    Args:
        actor: Tracked actor to evaluate.
        min_magnitude: Minimum deceleration magnitude in
            meters per second squared. Defaults to 0.75.

    Returns:
        Timestamps belonging to braking runs of at least two
        consecutive frames.

    Example:
        braking_times = braking(
            vehicle,
            min_magnitude=1.0,
        )
    """


def turning_left(
    actor: Actor,
    min_angle_deg: float = 45.0,
) -> bool:
    """
    Determines whether an actor turns left over the evaluated
    time slice.

    Args:
        actor: Tracked actor to evaluate.
        min_angle_deg: Minimum accumulated leftward path
            angle in degrees. Defaults to 45.

    Returns:
        True when the actor turns left by at least the
        requested angle and the slice includes an intersection.

    Example:
        makes_left_turn = turning_left(
            vehicle,
            min_angle_deg=45.0,
        )
    """


def turning_right(
    actor: Actor,
    min_angle_deg: float = 45.0,
) -> bool:
    """
    Determines whether an actor turns right over the
    evaluated time slice.

    Args:
        actor: Tracked actor to evaluate.
        min_angle_deg: Minimum accumulated rightward path
            angle in degrees. Defaults to 45.

    Returns:
        True when the actor turns right by at least the
        requested angle and the slice includes an intersection.

    Example:
        makes_right_turn = turning_right(vehicle)
    """


def u_turn(
    actor: Actor,
    min_heading_change_deg: float = 100.0,
    min_path_length: float = 8.0,
    max_displacement_ratio: float = 0.75,
) -> bool:
    """
    Determines whether a non-ego vehicle completes a compact
    heading reversal over the evaluated time slice.

    Args:
        actor: Tracked actor to evaluate.
        min_heading_change_deg: Minimum absolute heading
            change in degrees. Defaults to 100.
        min_path_length: Minimum traveled path length in
            meters. Defaults to 8.
        max_displacement_ratio: Maximum ratio of net
            displacement to traveled path length. Defaults
            to 0.75.

    Returns:
        True when all U-turn motion constraints are
        satisfied.

    Example:
        makes_u_turn = u_turn(vehicle)
    """


def left_lane_change(
    actor: Actor,
    min_lateral: float = 2.0,
    min_forward: float = 6.0,
    max_heading_change_deg: float = 15.0,
) -> bool:
    """
    Determines whether an actor changes lanes to the left.

    Args:
        actor: Tracked actor to evaluate.
        min_lateral: Minimum leftward displacement in meters.
            Defaults to 2.
        min_forward: Minimum forward displacement in meters.
            Defaults to 6.
        max_heading_change_deg: Maximum absolute heading
            change in degrees. Defaults to 15.

    Returns:
        True when the actor satisfies the left lane-change
        constraints.

    Example:
        changes_left = left_lane_change(vehicle)
    """


def right_lane_change(
    actor: Actor,
    min_lateral: float = 2.0,
    min_forward: float = 6.0,
    max_heading_change_deg: float = 15.0,
) -> bool:
    """
    Determines whether an actor changes lanes to the right.

    Args:
        actor: Tracked actor to evaluate.
        min_lateral: Minimum rightward displacement in
            meters. Defaults to 2.
        min_forward: Minimum forward displacement in meters.
            Defaults to 6.
        max_heading_change_deg: Maximum absolute heading
            change in degrees. Defaults to 15.

    Returns:
        True when the actor satisfies the right lane-change
        constraints.

    Example:
        changes_right = right_lane_change(vehicle)
    """


def nudge_left(
    actor: Actor,
    min_lateral: float = 1.25,
    min_forward: float = 1.0,
    max_heading_change_deg: float = 30.0,
) -> bool:
    """
    Determines whether an actor makes a small leftward
    lateral maneuver.

    Args:
        actor: Tracked actor to evaluate.
        min_lateral: Minimum leftward displacement in meters.
            Defaults to 1.25.
        min_forward: Minimum forward displacement in meters.
            Defaults to 1.
        max_heading_change_deg: Maximum absolute heading
            change in degrees. Defaults to 30.

    Returns:
        True when the actor satisfies the left-nudge
        constraints.

    Example:
        nudges_left = nudge_left(vehicle)
    """


def nudge_right(
    actor: Actor,
    min_lateral: float = 1.25,
    min_forward: float = 1.0,
    max_heading_change_deg: float = 30.0,
) -> bool:
    """
    Determines whether an actor makes a small rightward
    lateral maneuver.

    Args:
        actor: Tracked actor to evaluate.
        min_lateral: Minimum rightward displacement in
            meters. Defaults to 1.25.
        min_forward: Minimum forward displacement in meters.
            Defaults to 1.
        max_heading_change_deg: Maximum absolute heading
            change in degrees. Defaults to 30.

    Returns:
        True when the actor satisfies the right-nudge
        constraints.

    Example:
        nudges_right = nudge_right(vehicle)
    """


def on_road(
    actor: Actor,
) -> list[int]:
    """
    Identifies timestamps at which an actor's footprint
    overlaps drivable road.

    Args:
        actor: Tracked actor to evaluate. Its road-overlap
            mask is precomputed from map geometry.

    Returns:
        Timestamps at which the actor overlaps drivable
        road.

    Example:
        pedestrian_on_road_times = on_road(pedestrian)
    """


def in_vehicle_lane(
    actor: Actor,
    map: Map,
) -> list[int]:
    """
    Identifies timestamps at which an actor's footprint
    overlaps a vehicle lane.

    Args:
        actor: Tracked actor to evaluate.
        map: Structured map containing vehicle-lane
            polygons.

    Returns:
        Timestamps at which the actor overlaps a vehicle
        lane.

    Example:
        vehicle_lane_times = in_vehicle_lane(actor, map)
    """


def in_bus_lane(
    actor: Actor,
    map: Map,
) -> list[int]:
    """
    Identifies timestamps at which an actor's footprint
    overlaps a bus lane.

    Args:
        actor: Tracked actor to evaluate.
        map: Structured map containing bus-lane polygons.

    Returns:
        Timestamps at which the actor overlaps a bus lane.

    Example:
        bus_lane_times = in_bus_lane(actor, map)
    """


def in_bike_lane(
    actor: Actor,
    map: Map,
) -> list[int]:
    """
    Identifies timestamps at which an actor's footprint
    overlaps a bike lane.

    Args:
        actor: Tracked actor to evaluate.
        map: Structured map containing bike-lane polygons.

    Returns:
        Timestamps at which the actor overlaps a bike lane.

    Example:
        bike_lane_times = in_bike_lane(actor, map)
    """


def at_crosswalk(
    actor: Actor,
    map: Map,
) -> list[int]:
    """
    Identifies timestamps at which an actor is within 5
    meters of a pedestrian crossing.

    Args:
        actor: Tracked actor to evaluate.
        map: Structured map containing pedestrian-crossing
            polygons.

    Returns:
        Timestamps at which the actor is within 5 meters of
        a pedestrian crossing.

    Example:
        crosswalk_times = at_crosswalk(pedestrian, map)
    """


def near_crosswalk(
    actor: Actor,
    map: Map,
    within_distance: float = 10.0,
) -> list[int]:
    """
    Identifies timestamps at which an actor is near a
    pedestrian crossing.

    Args:
        actor: Tracked actor to evaluate.
        map: Structured map containing pedestrian-crossing
            polygons.
        within_distance: Maximum point-to-polygon distance in
            meters. Defaults to 10.

    Returns:
        Timestamps at which the actor is within the
        requested crosswalk distance.

    Example:
        near_crosswalk_times = near_crosswalk(
            pedestrian,
            map,
            within_distance=15.0,
        )
    """


def on_intersection(
    actor: Actor,
) -> list[int]:
    """
    Identifies timestamps at which an actor's footprint
    overlaps an intersection.

    Args:
        actor: Tracked actor to evaluate. Its intersection
            mask is precomputed from map geometry.

    Returns:
        Timestamps at which the actor overlaps an
        intersection.

    Example:
        intersection_times = on_intersection(vehicle)
    """


def near_intersection(
    actor: Actor,
    map: Map,
    within_distance: float = 10.0,
) -> list[int]:
    """
    Identifies timestamps at which an actor is near an
    intersection.

    Args:
        actor: Tracked actor to evaluate.
        map: Structured map containing intersection
            polygons.
        within_distance: Maximum point-to-polygon distance in
            meters. Defaults to 10.

    Returns:
        Timestamps at which the actor is within the
        requested intersection distance.

    Example:
        near_intersection_times = near_intersection(
            bicyclist,
            map,
            within_distance=15.0,
        )
    """


def in_front_of(
    reference_actor: Actor,
    target_actor: Actor,
    within_longitudinal_distance: float = 30.0,
    within_lateral_distance: float = 10.0,
) -> list[int]:
    """
    Identifies timestamps at which a target actor is ahead
    of a reference actor.

    Args:
        reference_actor: Actor defining the local coordinate
            frame.
        target_actor: Actor tested relative to the reference
            actor.
        within_longitudinal_distance: Maximum forward
            distance in meters. Defaults to 30.
        within_lateral_distance: Maximum absolute lateral
            distance in meters. Defaults to 10.

    Returns:
        Timestamps at which the target is ahead within both
        distance limits.

    Example:
        pedestrian_ahead_times = in_front_of(
            ego_vehicle,
            pedestrian,
        )
    """


def behind(
    reference_actor: Actor,
    target_actor: Actor,
    within_longitudinal_distance: float = 30.0,
    within_lateral_distance: float = 10.0,
) -> list[int]:
    """
    Identifies timestamps at which a target actor is behind
    a reference actor.

    Args:
        reference_actor: Actor defining the local coordinate
            frame.
        target_actor: Actor tested relative to the reference
            actor.
        within_longitudinal_distance: Maximum rearward
            distance in meters. Defaults to 30.
        within_lateral_distance: Maximum absolute lateral
            distance in meters. Defaults to 10.

    Returns:
        Timestamps at which the target is behind within both
        distance limits.

    Example:
        vehicle_behind_times = behind(
            lead_vehicle,
            following_vehicle,
        )
    """


def second_in_front_of(
    reference_actor: Actor,
    target_actor: Actor,
    min_longitudinal_distance: float = 1.5,
    max_longitudinal_distance: float = 50.0,
    max_lateral_distance: float = 4.0,
) -> list[int]:
    """
    Tests a candidate pair for the second-ahead relation.
    Scene-level ranking selects the second actor.

    Args:
        reference_actor: Actor defining the local coordinate
            frame.
        target_actor: Candidate actor ahead of the reference
            actor.
        min_longitudinal_distance: Minimum forward distance
            in meters. Defaults to 1.5.
        max_longitudinal_distance: Maximum forward distance
            in meters. Defaults to 50.
        max_lateral_distance: Maximum absolute lateral
            distance in meters. Defaults to 4.

    Returns:
        Candidate timestamps supplied to scene-level
        second-ahead ranking.

    Example:
        second_ahead_candidates = second_in_front_of(
            ego_vehicle,
            vehicle,
        )
    """


def second_behind(
    reference_actor: Actor,
    target_actor: Actor,
    min_longitudinal_distance: float = 1.5,
    max_longitudinal_distance: float = 50.0,
    max_lateral_distance: float = 4.0,
) -> list[int]:
    """
    Tests a candidate pair for the second-behind relation.
    Scene-level ranking selects the second actor.

    Args:
        reference_actor: Actor defining the local coordinate
            frame.
        target_actor: Candidate actor behind the reference
            actor.
        min_longitudinal_distance: Minimum rearward distance
            in meters. Defaults to 1.5.
        max_longitudinal_distance: Maximum rearward distance
            in meters. Defaults to 50.
        max_lateral_distance: Maximum absolute lateral
            distance in meters. Defaults to 4.

    Returns:
        Candidate timestamps supplied to scene-level
        second-behind ranking.

    Example:
        second_behind_candidates = second_behind(
            ego_vehicle,
            vehicle,
        )
    """


def on_left(
    reference_actor: Actor,
    target_actor: Actor,
    lateral_margin: float = 10.0,
    longitudinal_margin: float = 10.0,
) -> list[int]:
    """
    Identifies timestamps at which a target actor is on the
    left of a reference actor.

    Args:
        reference_actor: Actor defining the local coordinate
            frame.
        target_actor: Actor tested relative to the reference
            actor.
        lateral_margin: Maximum leftward distance in meters.
            Defaults to 10.
        longitudinal_margin: Maximum forward or rearward
            distance in meters. Defaults to 10.

    Returns:
        Timestamps at which the target is within the
        left-side margins.

    Example:
        left_side_times = on_left(ego_vehicle, bicyclist)
    """


def on_right(
    reference_actor: Actor,
    target_actor: Actor,
    lateral_margin: float = 10.0,
    longitudinal_margin: float = 10.0,
) -> list[int]:
    """
    Identifies timestamps at which a target actor is on the
    right of a reference actor.

    Args:
        reference_actor: Actor defining the local coordinate
            frame.
        target_actor: Actor tested relative to the reference
            actor.
        lateral_margin: Maximum rightward distance in meters.
            Defaults to 10.
        longitudinal_margin: Maximum forward or rearward
            distance in meters. Defaults to 10.

    Returns:
        Timestamps at which the target is within the
        right-side margins.

    Example:
        right_side_times = on_right(ego_vehicle, bicyclist)
    """


def in_range(
    reference_actor: Actor,
    target_actor: Actor,
    max_distance: float | None = 10.0,
    min_distance: float = 0.0,
) -> list[int]:
    """
    Identifies timestamps at which two actors are within a
    requested distance range.

    Args:
        reference_actor: Reference actor for the distance
            calculation.
        target_actor: Actor tested relative to the reference
            actor.
        max_distance: Maximum distance threshold in meters.
            Actor size is added as an allowance. Defaults to 10.
        min_distance: Minimum center distance in meters.
            Defaults to 0.

    Returns:
        Timestamps at which the actors satisfy the distance
        bounds.

    Example:
        close_range_times = in_range(
            pedestrian,
            dog,
            max_distance=3.0,
        )
    """


def same_lane(
    reference_actor: Actor,
    target_actor: Actor,
    min_distance: float = 2.0,
    max_lateral_distance: float = 2.0,
) -> list[int]:
    """
    Identifies timestamps at which two actors occupy the same
    heading-aligned road corridor.

    Args:
        reference_actor: First actor in the lane-corridor
            comparison.
        target_actor: Second actor in the lane-corridor
            comparison.
        min_distance: Minimum actor-center separation in
            meters. Defaults to 2.
        max_lateral_distance: Maximum absolute lateral
            offset in meters. Defaults to 2.

    Returns:
        Timestamps at which both actors are on road or an
        intersection and satisfy the corridor constraints.

    Example:
        shared_lane_times = same_lane(vehicle, bicyclist)
    """


def approaching(
    reference_actor: Actor,
    target_actor: Actor,
    min_approach_distance: float = 0.5,
) -> bool:
    """
    Determines whether a target actor gets closer to a
    reference actor over the evaluated time slice.

    Args:
        reference_actor: Actor serving as the approach
            reference.
        target_actor: Actor whose motion toward the reference
            is evaluated.
        min_approach_distance: Minimum reduction in
            actor-center distance in meters. Defaults to 0.5.

    Returns:
        True when the distance decreases by at least the
        requested amount.

    Example:
        is_approaching = approaching(
            ego_vehicle,
            bicyclist,
        )
    """


def opposite_direction(
    reference_actor: Actor,
    target_actor: Actor,
    min_displacement: float = 1.5,
    max_cosine: float = -0.5,
) -> bool:
    """
    Determines whether two actors move in approximately
    opposite directions.

    Args:
        reference_actor: First actor in the direction
            comparison.
        target_actor: Second actor in the direction
            comparison.
        min_displacement: Minimum displacement required to
            estimate each direction. Defaults to 1.5 meters.
        max_cosine: Maximum cosine similarity between motion
            directions. Defaults to -0.5.

    Returns:
        True when both motion directions are valid and their
        cosine similarity does not exceed the threshold.

    Example:
        travels_opposite = opposite_direction(
            ego_vehicle,
            bicyclist,
        )
    """


def overtake_on_left(
    reference_actor: Actor,
    target_actor: Actor,
    **kwargs,
) -> bool:
    """
    Determines whether a target matches a left-side
    overtaking pattern relative to a reference actor.

    Args:
        reference_actor: Actor providing the motion reference.
        target_actor: Actor tested for the overtaking pattern.
        **kwargs: Optional min_lateral_distance (1.5 m) and
            max_lateral_distance (6 m) values.

    Returns:
        True when the target closes distance in a similar
        direction and remains within the left lateral band.

    Example:
        overtakes_left = overtake_on_left(
            ego_vehicle,
            vehicle,
            min_lateral_distance=1.5,
            max_lateral_distance=6.0,
        )
    """


def overtake_on_right(
    reference_actor: Actor,
    target_actor: Actor,
    **kwargs,
) -> bool:
    """
    Determines whether a target matches a right-side
    overtaking pattern relative to a reference actor.

    Args:
        reference_actor: Actor providing the motion reference.
        target_actor: Actor tested for the overtaking pattern.
        **kwargs: Optional min_lateral_distance (1.5 m) and
            max_lateral_distance (6 m) values.

    Returns:
        True when the target closes distance in a similar
        direction and remains within the right lateral band.

    Example:
        overtakes_right = overtake_on_right(
            ego_vehicle,
            vehicle,
        )
    """


def post_encroachment(
    reference_actor: Actor,
    target_actor: Actor,
    max_pet_s: float = 2.5,
    distance_tolerance_m: float = 1.0,
    max_direction_cosine: float = 0.9,
    min_displacement_m: float = 1.5,
) -> bool:
    """
    Determines whether two actor centers pass through a
    shared conflict area within a short post-encroachment
    time.

    Args:
        reference_actor: First actor in the conflict check.
        target_actor: Second actor in the conflict check.
        max_pet_s: Maximum post-encroachment time in seconds.
            Defaults to 2.5.
        distance_tolerance_m: Added spatial tolerance in
            meters. Defaults to 1.
        max_direction_cosine: Maximum cosine similarity of
            the two motion directions. Defaults to 0.9.
        min_displacement_m: Minimum displacement required to
            estimate motion direction. Defaults to 1.5.

    Returns:
        True when the actors reach a shared tolerant conflict
        area within the requested temporal threshold.

    Example:
        has_low_pet = post_encroachment(
            vehicle,
            pedestrian,
            max_pet_s=2.0,
        )
    """
\end{lstlisting}
\begin{lstlisting}[style=apiend]
#
#
#
#
\end{lstlisting}
\end{multicols}

\subsection{BEV Verification Execution}\label{supp:bev}

For each flagged query, every positive symbolic match is rendered at 2\,Hz as a BEV clip covering the matched timestamps. The view is cropped around the matched actors and displays the surrounding road boundaries, lane markings, and crosswalks, with each actor rendered in a category-specific shape and color. Given this clip, the query, and a description of the rendered actor appearances, the VLM verifier judges whether the queried event occurs.

\begin{lstlisting}[style=promptblock]
[prompt]
template =
    You are reviewing a bird's-eye-view video of a candidate driving scenario.
    
    Query: "{prompt}"
    
    The video represents the time span where the candidate scenario may occur. Road boundaries, lane markings, and crosswalks may be visible.
    
    Actor appearances:
    {actor_descriptions}
    
    Decide whether the video reasonably supports the queried scenario during this time span. Answer YES if the visible BEV evidence, object categories, object shapes and colors, object orientations where applicable, road context, positions, or relationships provide a plausible clue that the query is happening. Answer NO only when no visible clue supports the queried scenario at all.
    
    After any analysis, the final visible line must be exactly one of these:
    ANSWER: YES
    or
    ANSWER: NO
\end{lstlisting}

\clearpage
\section{Visual Reasoning}\label{supp:vr}

The visual reasoning pathway evaluates queries that require appearance or environmental cues directly on camera footage over the selected camera scope. It first detects the temporal windows in which the queried event occurs and then localizes the participating actors within each matched frame.

\subsection{Temporal Event Detection}\label{supp:vr-event}

In the visual reasoning pathway, each five-second sliding window from a selected camera is supplied to the VLM as a video clip, or as a sampled frame sequence if the model does not support video input, together with the ego-motion sequence. The VLM determines whether the queried event occurs in the window.

\begin{lstlisting}[style=promptblock]
[prompt]
template =
    You are given {camera_mode} from cameras mounted around the ego autonomous vehicle.
    Camera views: {camera_views}.
    Ego driving actions over this 5-second window: {ego_actions}.
    Actions are sampled every 0.5 seconds as speed in m/s and signed curvature.
    Positive curvature means left turn; negative curvature means right turn.
    Does this 5-second driving video show: {prompt}?
    Answer yes or no only.
video_label = Camera being fed: {camera} ({camera_description})

[cameras]
ring_front_center = forward-facing center view from the autonomous vehicle
ring_front_left = front-left view from the autonomous vehicle
ring_front_right = front-right view from the autonomous vehicle
ring_side_left = left-side view from the autonomous vehicle
ring_side_right = right-side view from the autonomous vehicle
ring_rear_left = rear-left view from the autonomous vehicle
ring_rear_right = rear-right view from the autonomous vehicle
\end{lstlisting}

\subsection{Actor Selection}\label{supp:vr-actor}

For each positive frame, candidate tracks from the referred actor pool are projected onto the camera image and supplied to the VLM to select the participating actors.

\begin{lstlisting}[style=promptblock]
[prompt]
template =
    This is one {camera_description} image from the ego autonomous vehicle.
    Scenario description: "{prompt}"
    The referred object of this scenario is: {referred_words}.
    Candidate objects observed in this camera, one per line as
    id: category, image position (x, y) in 0-1000 normalized image coordinates, distance in meters:
    {candidates}
    Which candidate ids are the referred object of the scenario?
    Answer with the ids only, comma separated (e.g. 2 or 1,3).
    If none of the candidates is the referred object, answer none.

[cameras]
ring_front_center = forward-facing center view
ring_front_left = front-left view
ring_front_right = front-right view
ring_side_left = left-side view
ring_side_right = right-side view
ring_rear_left = rear-left view
ring_rear_right = rear-right view
\end{lstlisting}

\end{document}